\RequirePackage{fix-cm}
\documentclass{article}
\pdfoutput=1
\usepackage{microtype}
\usepackage{graphicx}
\usepackage{hyperref}

\usepackage[preprint]{icml2027}
\usepackage{algorithm}
\usepackage{algorithmic}
\usepackage{personal}
\newif\ifrestating
\newcommand{\eqlabel}[1]{\ifrestating\tag{\ref*{#1}}\else\label{#1}\fi}
\theoremstyle{plain}
\newcommand{\restatementname}{}
\newtheorem*{restatement}{\restatementname}
\newenvironment{restate}[1]{\renewcommand{\restatementname}{\zcref*[S]{#1}}\restatingtrue\begin{restatement}}{\end{restatement}}
\usepackage{tikz}
\usetikzlibrary{arrows.meta,calc,backgrounds}
\definecolor{walk}{HTML}{1F5FA8}
\definecolor{kill}{HTML}{B2182B}
\definecolor{proj}{HTML}{D55E00}

\icmltitlerunning{Kill Matching}

\begin{document}

\twocolumn[
    \icmltitle{Kill Matching: learning to generate structured data with killed Markov chains}

    \begin{icmlauthorlist}
        \icmlauthor{Kacper Wyrwal}{ox}
        \icmlauthor{İsmail İlkan Ceylan}{tuw,aith,ox}
        \icmlauthor{Krzysztof Choromanski}{col}
    \end{icmlauthorlist}

    \icmlaffiliation{ox}{Department of Computer Science, University of Oxford, United Kingdom}
    \icmlaffiliation{tuw}{Institute for Logic and Computation, TU Wien, Austria}
    \icmlaffiliation{aith}{AITHYRA Research Institute for Biomedical Artificial Intelligence, Austria}
    \icmlaffiliation{col}{Department of Industrial Engineering and Operations Research, Columbia University, USA}

    \icmlcorrespondingauthor{Kacper Wyrwal}{wyrwal.kacper@gmail.com}

    \icmlkeywords{generative models, flow matching, Markov chains, killed random walks, graph generation, molecule generation}

    \vskip 0.3in
]

\printAffiliationsAndNotice{}

\begin{abstract}
Many structured objects can be built one step at a time, e.g.\ a molecule by adding atoms and bonds.
New objects can be generated by a random walk that takes these steps until it is killed, returning its final state.
We introduce Kill Matching, a scalable, simulation-free framework for learning such a walk.
We derive it from first principles: the learning objective is determined by natural requirements, while the model class, killed Markov chains, is the smallest that can always reproduce the data distribution.
Observed construction sequences provide a natural training signal, but Kill Matching also applies when only the final states are observed.
In this case, we design the sequences conditional on their endpoint: as short as possible, which minimises the number of network calls, and otherwise of maximum entropy.
On constrained graph generation, molecule generation and maximum independent set search, Kill Matching matches or outperforms discrete diffusion and flow models in sample quality, with fewer calls and 100\% validity by construction.
\end{abstract}

\section{Introduction}\label{sec:intro}
Many structured objects, such as chemical compounds or molecules, can be seen as built with a sequence of constructive steps.
These steps may have physical significance, e.g.\ a chemical reaction in a chemical synthesis sequence \citep{koziarski2024rgfn,cretu2025synflownet}, or be an abstraction, e.g.\ an atom or bond addition in a sequence building a molecule from nothing \citep{li2018learning,you2018graph}.
In both cases, this view gives a useful graph-theoretic formalism: the objects are the vertices of a directed graph, the \emph{construction graph}, with an edge from one object to another representing a step turning the first into the second.

\begin{figure}[!t]
    \centering
    \input{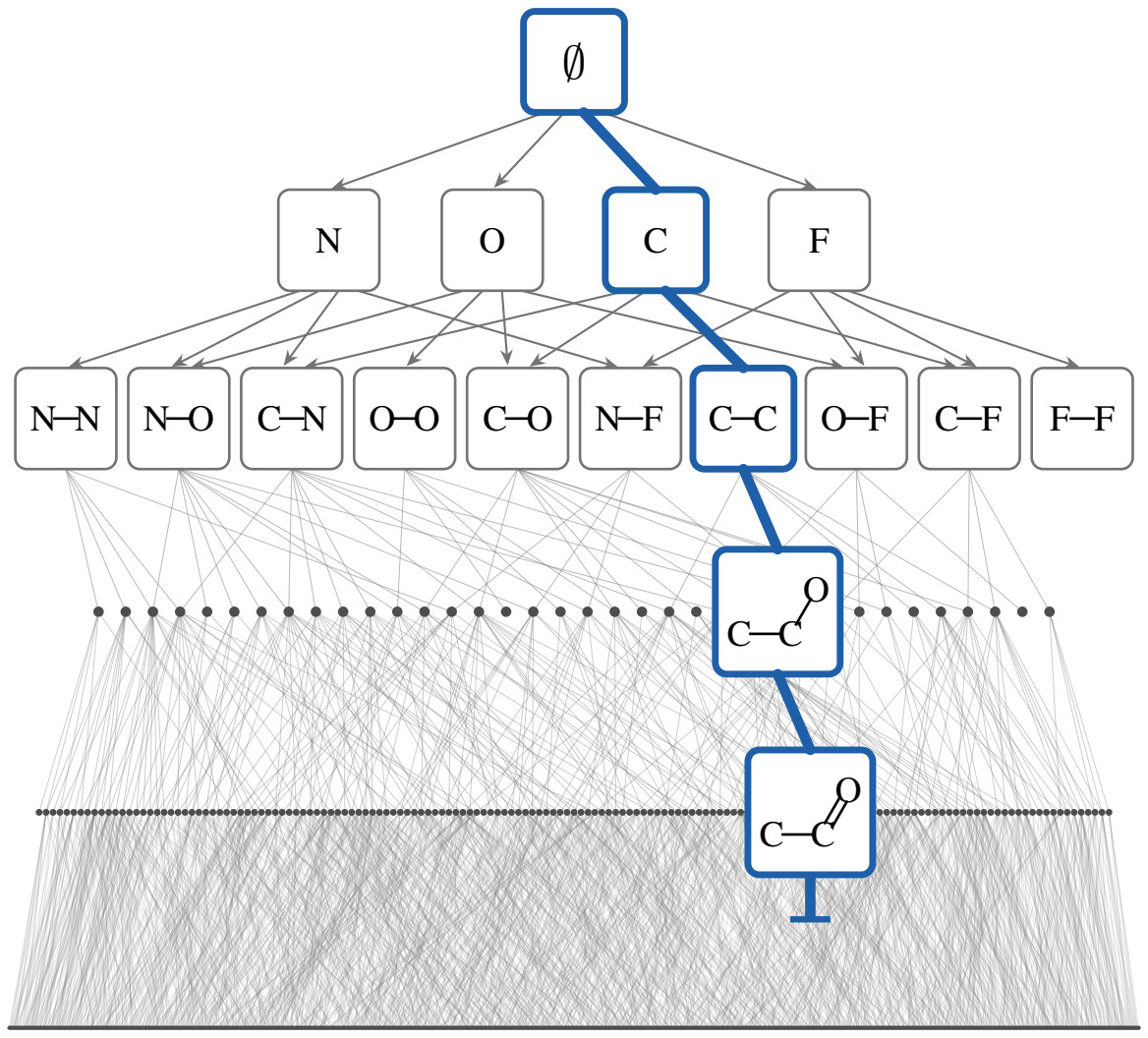}
    \caption{Generation by a killed random walk on a construction graph of molecules, shown to five steps from the empty molecule $\emptyset$. A step adds an atom or raises the order of a bond. The graph grows too fast to enumerate (dots), but each step only chooses among the few edges out of the current molecule, or stops (bar). A sample path is shown in blue.}
    \label{fig:construction_graph}
\end{figure}

On the construction graph, an object can be generated by a random walk that, at each step, either takes one of the few steps available or stops and returns its \emph{final state} (\zcref{fig:construction_graph}).
Generation is then tractable: the set of all objects is usually too large to enumerate, but to simulate the walk we only ever need a distribution over the few steps available from the current object.
This suggests a generative modelling framework that learns a walk whose final states follow the data distribution.

Sometimes the data contain whole construction sequences, e.g.\ recorded synthesis routes, and these are the natural training signal.
For this setting, we derive such a generative modelling framework, determining its learning objective and model class from first principles.
First, under natural assumptions, the learning objective must be the cross-entropy of whole paths (\zcref{ssec:flow_matchin_on_graph}).
Then, for the model class, we ask how little information about its own history a walk may use at each step and still reproduce the distribution of final states of every process generating the sequences, on every graph.
The answer is the current state, so Markov chains are the smallest such class.
Crucially, the Markov chain minimising this objective matches the distribution of the states at which the training sequences stop, or are killed, which is why we call our framework \emph{Kill Matching}.

More often only the final objects are observed, and the paths are ours to design, much as flow matching designs conditional paths between noise and data \citep{lipman2023flow,tong2024improving}.
We propose two design principles.
First, paths should be short: this minimises the average number of network evaluations at generation time, and with it the number of steps over which errors accumulate.
Second, among the shortest paths, the path distribution should commit to nothing else, i.e.\ have maximum entropy.
This selects the uniform distribution over shortest paths, with initial and final objects paired by optimal transport.
This is the graph analogue of the straight paths with an optimal-transport coupling used in flow matching \citep{tong2024improving} and, like them, the small-noise limit of a Schr\"odinger bridge \citep{leonard2012schrodinger} (\zcref{prop:sb_limit}).
As sampling shortest paths uniformly is intractable in general, we also apply the maximum-entropy principle over single steps, rather than over whole paths, yielding tractable alternatives that choose uniformly among the steps that stay on a shortest path.

Our contributions are as follows.
\begin{itemize}
    \item \textbf{Kill Matching.} We derive a framework for learning to generate structured objects by running a killed random walk on a construction graph. We show that the path cross-entropy is the only loss satisfying four natural requirements and that its minimiser among killed Markov chains reproduces the data's distribution of final states. We prove that killed Markov chains are the smallest class of models, by the information used at each step, for which this holds on every problem (\zcref{ssec:flow_matchin_on_graph}).
    \item \textbf{Path design.} We design reference paths from the principles of least length and maximum entropy. Least length fixes the inference cost exactly and bounds the accumulated error, tightly. Maximum entropy, applied to whole paths, pairs initial and final objects by optimal transport and joins each pair by a shortest path chosen uniformly at random; applied to single steps, it yields two cheap approximations (\zcref{ssec:path_design}).
    \item \textbf{Experiments.} In our experiments on constrained graph generation, molecule generation and maximum independent set search, Kill Matching matches or outperforms discrete diffusion and flow models in sample quality, with fewer network calls and 100\% validity by construction. Our experiments also show that a richer set of steps, with more transitions per state, reduces the number of network calls at no detectable cost in fidelity (\zcref{sec:experiments}).
\end{itemize}

\section{Random walks on graphs}\label{sec:background}
Let $G = (V, E)$ be a directed graph on a finite set $V$ of vertices, with edges $E \subseteq V \times V$.
A \emph{path} on $G$ is a finite sequence of vertices $(\omega_0, \dots, \omega_n)$ with $(\omega_k, \omega_{k+1}) \in E$ for all $k < n$.
We write $d(u, v)$ for the number of edges of a shortest path from $u$ to $v$, with $d(u, v) = \infty$ if there is none.

A walk that builds an object must also be able to stop.
We mark stopping by a \emph{cemetery} state $\partial \notin V$, extending $G$ to $G_{\partial} \coloneqq (V_{\partial}, E_{\partial})$ with $V_{\partial} \coloneqq V \cup \{\partial\}$ and $E_{\partial} \coloneqq E \cup \{(v, \partial) : v \in V\}$, so that $\partial$ may follow any vertex and nothing follows $\partial$.
A \emph{killed path} on $G$ is a path $\omega = (\omega_0, \dots, \omega_T)$ on $G_{\partial}$ that starts in $V$ and ends at $\partial$.
Its \emph{termination time} $T(\omega) \geq 1$ is the position of $\partial$, and its \emph{final state} is $\omega_{T(\omega) - 1}$.
For example, the killed path $(u, v, w, \partial)$ has $T = 3$ and final state $w$.
We denote the set of killed paths on $G$ by $\Omega_G$.
On $\Omega_G$, $X_n(\omega) = \omega_n$ denotes the $n$-th vertex, with the convention $X_n(\omega) = \partial$ for $n > T(\omega)$.
We write $X_{0:n} = (X_0, \dots, X_n)$ for the \emph{history} up to step $n$.

A \emph{killed random walk} on $G$ is a probability distribution $\Q$ on $\Omega_G$, i.e.\ an element of $\cP(\Omega_G)$, where $\cP(S)$ denotes the set of probability distributions on a set $S$.
It is described by its \emph{initial distribution} $\Q(X_0 \in \cdot) \in \cP(V)$ and its \emph{transition kernels} $\Q(X_{n+1} \in \cdot \mid X_{0:n}) \in \cP(V_{\partial})$, supported on the edges of $G_{\partial}$ leaving $X_n$, via
\begin{equation}\label{eq:killed_path_probability}
    \begin{aligned}
        \Q(\omega) &= \Q(X_0 = \omega_0) \\
        &\quad \times \prod_{n < T(\omega)} \Q(X_{n+1} = \omega_{n+1} \mid X_{0:n} = \omega_{0:n}).
    \end{aligned}
\end{equation}
It is a \emph{killed Markov chain} if there is a kernel $q$ such that $\Q(X_{n+1} \in \cdot \mid X_{0:n}) = q(\cdot \mid X_n)$ for $n < T$, i.e.\ each step depends on the current vertex only.
We denote the kernel of a Markov chain by the lower-case letter of the chain, e.g.\ $p$ for $\P$.
Conversely, an initial distribution and kernels define a killed random walk by \eqref{eq:killed_path_probability} if the walk they describe stops with probability one.
The \emph{terminal distribution} of $\Q$ is the law $\Q(X_{T-1} \in \cdot) \in \cP(V)$ of its final state.

For distributions $\mu, \nu$ on a countable set, we measure how well $\nu$ describes samples from $\mu$ by the cross-entropy $H(\mu, \nu) = -\sum_{v} \mu(v) \log \nu(v)$, with entropy $H(\mu) = H(\mu, \mu)$, and how far $\nu$ is from $\mu$ by the Kullback--Leibler divergence $\KL{\mu}{\nu} = \sum_{v} \mu(v) \log (\mu(v) / \nu(v))$.
A \emph{coupling} of $\mu$ and $\nu$ is a distribution with marginals $\mu$ and $\nu$.

\section{Kill Matching}\label{sec:methodology}
Let $G = (V, E)$ be a finite directed graph with path termination time $T$.
We think of $V$ as structured objects, such as molecules, and of $E$ as constructive steps, such as adding an atom or raising the order of a bond.
Given a data distribution $\tau \in \cP(V)$, we aim to learn a killed random walk $\P$ on $G$ with $\P(X_{T-1} \in \cdot) = \tau$, so that new objects can be sampled from $\tau$ by running $\P$ until it is killed.

In \zcref{ssec:flow_matchin_on_graph}, we derive a learning framework for the case where sample paths of a killed random walk $\Q$, called the \emph{reference}, with terminal distribution $\tau$ are available as a natural training signal.
We determine its learning objective and model class from first principles.
Together, they yield a generative modelling framework, Kill Matching (\zcref{fig:kill_matching}).
In \zcref{ssec:path_design}, we extend Kill Matching to the setting where only samples of $\tau$, or of pairs of initial and terminal vertices, are available.
In this case, we design the reference $\Q$ by choosing its paths conditional on their endpoints.
\subsection{Learning from sample paths}\label{ssec:flow_matchin_on_graph}
Let $\Q$ be a reference on $G$ with initial distribution $\iota$, terminal distribution $\tau$, and $\E_\Q[T] < \infty$.\footnote{This holds automatically if $G$ is acyclic, as a killed path then visits distinct vertices, so that $T \leq |V|$ and $\Omega_G$ is finite. With a cycle, $\E_\Q[T] = \infty$ can make the path cross-entropy infinite for every killed Markov chain.}
Our goal is a learning framework that, from sample paths of $\Q$, finds a killed random walk on $G$ with terminal distribution $\tau$.
Such a framework consists of a \emph{model class} $\cC$ of killed random walks on $G$ and a loss $\cL_\Q \colon \cC \to \R \cup \{+\infty\}$, minimised over $\cC$.
We call the pair $(\cL, \cC)$ \emph{sound} if, for every graph on the vertex set $V$ and every reference $\Q$ on it, $\cL_\Q$ has minimisers over $\cC$, all with terminal distribution $\Q(X_{T-1} \in \cdot)$.
We derive $\cL$ from four natural requirements, and then find the smallest $\cC$ of a natural form for which $(\cL, \cC)$ is sound.

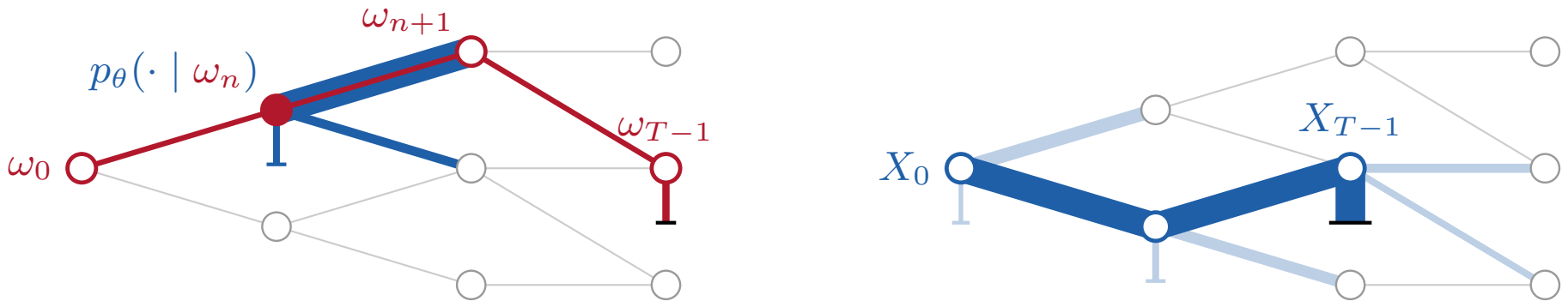
\begin{figure*}[t]
    \small
    \begin{minipage}[t]{0.21\textwidth}
        \raggedright\textbf{Input}
        \begin{itemize}[leftmargin=*, nosep, topsep=2pt]
            \item a reference $\Q$ with initial distribution $\iota$, from which we can sample paths \mbox{$\omega = (\omega_0, \dots, \omega_T)$};
            \item a kernel $p_\theta(\cdot \mid v)$ over the steps available at each vertex $v$ and stopping.
        \end{itemize}
    \end{minipage}\hfill
    \begin{minipage}[t]{0.37\textwidth}
        \begin{minipage}[t][2.3cm][t]{\linewidth}
        \raggedright\textbf{Training}
        \begin{algorithmic}
            \REPEAT
            \STATE draw a path $\omega$ with probability $\propto \Q(\omega)\, T(\omega)$, and a step $n \sim \mathrm{Unif}\{0, \dots, T(\omega) - 1\}$
            \STATE take a gradient step on $-\log p_\theta(\omega_{n+1} \mid \omega_n)$
            \UNTIL{convergence}
        \end{algorithmic}
        \end{minipage}
        \centering
        \definecolor{tgt}{HTML}{B2182B}
\definecolor{mdl}{HTML}{1F5FA8}
\begin{tikzpicture}[
  vx/.style={circle, draw=black!40, fill=white, line width=0.45pt, minimum size=2.2mm, inner sep=0pt},
  vd/.style={circle, draw=black, fill=white, line width=0.6pt, minimum size=2.2mm, inner sep=0pt},
  vp/.style={circle, draw=tgt, fill=white, line width=0.9pt, minimum size=2.2mm, inner sep=0pt},
  vn/.style={circle, draw=tgt, fill=tgt, line width=0.9pt, minimum size=2.2mm, inner sep=0pt},
  vg/.style={circle, draw=mdl, fill=white, line width=0.9pt, minimum size=2.2mm, inner sep=0pt},
  g/.style={black!20, line width=0.4pt},
  lab/.style={font=\small, inner sep=1.5pt}]
\path[use as bounding box] (-0.350,-1.020) rectangle (4.850,1.300);
\draw[g] (0.000,0.000) -- (1.500,0.450);
\draw[g] (0.000,0.000) -- (1.500,-0.450);
\draw[g] (1.500,0.450) -- (3.000,0.900);
\draw[g] (1.500,0.450) -- (3.000,0.000);
\draw[g] (1.500,-0.450) -- (3.000,0.000);
\draw[g] (1.500,-0.450) -- (3.000,-0.900);
\draw[g] (3.000,0.900) -- (4.500,0.900);
\draw[g] (3.000,0.900) -- (4.500,0.000);
\draw[g] (3.000,0.000) -- (4.500,0.000);
\draw[g] (3.000,0.000) -- (4.500,-0.900);
\draw[g] (3.000,-0.900) -- (4.500,-0.900);
\draw[mdl, line width=6.50pt] (1.500,0.450) -- (3.000,0.900);
\draw[mdl, line width=2.00pt] (1.500,0.450) -- (3.000,0.000);
\draw[mdl, line width=1.50pt] (1.500,0.450) -- (1.500,0.030);
\draw[mdl, line width=0.8pt] (1.424,0.030) -- (1.576,0.030);
\draw[tgt, line width=1.2pt, line cap=round] (0.000,0.000) -- (1.500,0.450);
\draw[tgt, line width=1.2pt, line cap=round] (1.500,0.450) -- (3.000,0.900);
\draw[tgt, line width=1.2pt, line cap=round] (3.000,0.900) -- (4.500,0.000);
\draw[tgt, line width=1.60pt] (4.500,0.000) -- (4.500,-0.420);
\draw[black, line width=0.8pt] (4.422,-0.420) -- (4.578,-0.420);
\node[vp] (o) at (0.000,0.000) {};
\node[vn] (a1) at (1.500,0.450) {};
\node[vx] (b1) at (1.500,-0.450) {};
\node[vp] (a2) at (3.000,0.900) {};
\node[vx] (b2) at (3.000,0.000) {};
\node[vx] (c2) at (3.000,-0.900) {};
\node[vx] (a3) at (4.500,0.900) {};
\node[vp] (x) at (4.500,0.000) {};
\node[vx] (c3) at (4.500,-0.900) {};
\node[lab, left=1pt, text=tgt] at (o.west) {$\omega_0$};
\node[lab, above=0pt, text=tgt] at (x.north) {$\omega_{T-1}$};
\node[lab, anchor=south east, inner sep=1pt, text=mdl] at (a1.north west) {$p_\theta(\cdot \mid {\color{tgt}\omega_n})$};
\node[lab, anchor=south east, inner sep=1pt, text=tgt] at (a2.north west) {$\omega_{n+1}$};
\end{tikzpicture}
    \end{minipage}\hfill
    \begin{minipage}[t]{0.37\textwidth}
        \begin{minipage}[t][2.3cm][t]{\linewidth}
        \raggedright\textbf{Generation}
        \begin{algorithmic}
            \STATE draw $X_0 \sim \iota$, then $X_{n+1} \sim p_\theta(\cdot \mid X_n)$ until $X_{n+1} = \partial$
            \STATE \textbf{return} the final state $X_{T-1}$
        \end{algorithmic}
        \end{minipage}
        \centering
        \definecolor{tgt}{HTML}{B2182B}
\definecolor{mdl}{HTML}{1F5FA8}
\begin{tikzpicture}[
  vx/.style={circle, draw=black!40, fill=white, line width=0.45pt, minimum size=2.2mm, inner sep=0pt},
  vd/.style={circle, draw=black, fill=white, line width=0.6pt, minimum size=2.2mm, inner sep=0pt},
  vp/.style={circle, draw=tgt, fill=white, line width=0.9pt, minimum size=2.2mm, inner sep=0pt},
  vn/.style={circle, draw=tgt, fill=tgt, line width=0.9pt, minimum size=2.2mm, inner sep=0pt},
  vg/.style={circle, draw=mdl, fill=white, line width=0.9pt, minimum size=2.2mm, inner sep=0pt},
  g/.style={black!20, line width=0.4pt},
  lab/.style={font=\small, inner sep=1.5pt}]
\path[use as bounding box] (-0.350,-1.020) rectangle (4.850,1.300);
\draw[g] (0.000,0.000) -- (1.500,0.450);
\draw[g] (0.000,0.000) -- (1.500,-0.450);
\draw[g] (1.500,0.450) -- (3.000,0.900);
\draw[g] (1.500,0.450) -- (3.000,0.000);
\draw[g] (1.500,-0.450) -- (3.000,0.000);
\draw[g] (1.500,-0.450) -- (3.000,-0.900);
\draw[g] (3.000,0.900) -- (4.500,0.900);
\draw[g] (3.000,0.900) -- (4.500,0.000);
\draw[g] (3.000,0.000) -- (4.500,0.000);
\draw[g] (3.000,0.000) -- (4.500,-0.900);
\draw[g] (3.000,-0.900) -- (4.500,-0.900);
\draw[mdl!30, line width=3.00pt] (0.000,0.000) -- (1.500,0.450);
\draw[mdl!30, line width=1.00pt] (0.000,0.000) -- (0.000,-0.420);
\draw[mdl!30, line width=0.8pt] (-0.068,-0.420) -- (0.068,-0.420);
\draw[mdl!30, line width=2.50pt] (1.500,-0.450) -- (3.000,-0.900);
\draw[mdl!30, line width=1.50pt] (1.500,-0.450) -- (1.500,-0.870);
\draw[mdl!30, line width=0.8pt] (1.424,-0.870) -- (1.576,-0.870);
\draw[mdl!30, line width=2.00pt] (3.000,0.000) -- (4.500,0.000);
\draw[mdl!30, line width=1.50pt] (3.000,0.000) -- (4.500,-0.900);
\draw[mdl, line width=6.00pt] (0.000,0.000) -- (1.500,-0.450);
\draw[mdl, line width=6.00pt] (1.500,-0.450) -- (3.000,0.000);
\draw[mdl, line width=6.50pt] (3.000,0.000) -- (3.000,-0.420);
\draw[black, line width=0.8pt] (2.836,-0.420) -- (3.164,-0.420);
\node[vg] (o) at (0.000,0.000) {};
\node[vx] (a1) at (1.500,0.450) {};
\node[vg] (b1) at (1.500,-0.450) {};
\node[vx] (a2) at (3.000,0.900) {};
\node[vg] (b2) at (3.000,0.000) {};
\node[vx] (c2) at (3.000,-0.900) {};
\node[vx] (a3) at (4.500,0.900) {};
\node[vx] (x) at (4.500,0.000) {};
\node[vx] (c3) at (4.500,-0.900) {};
\node[lab, left=1pt, text=mdl] at (o.west) {$X_0$};
\node[lab, above=1pt, text=mdl] at (b2.north) {$X_{T-1}$};
\end{tikzpicture}
    \end{minipage}
    \caption{Kill Matching, on a small construction graph. \emph{Training}: a reference path $\omega$ (red) and a step $n$ (filled) are drawn. The model's kernel $p_\theta(\cdot \mid \omega_n)$ (blue, with widths proportional to probabilities and a bar for stopping) is scored on $\omega_{n+1}$. \emph{Generation}: the trained chain walks from $X_0$, drawing each step from its kernel until it draws stopping, and returns the final state $X_{T-1}$.}
    \label{fig:kill_matching}
\end{figure*}

\paragraph{The loss.}
We impose the following four requirements on $\cL$, for every killed random walk $\Q$ on $G$ with finite support.\footnote{Again automatic if $G$ is acyclic. With a cycle, the restriction keeps the losses of \zcref{prop:loss} proper: if $H(\Q) = \infty$, the path cross-entropy is $+\infty$ for every model, $\Q$ included.}
\begin{enumerate}
    \item \emph{Properness.} If the model class contains the target $\Q$, we want minimisation of $\cL_\Q$ to attain it.
    Formally, $\cL_\Q(\P) \geq \cL_\Q(\Q)$ for all $\P \in \cP(\Omega_G)$, with equality only if $\P = \Q$.
    \item \emph{Estimability.} To learn from samples, we want a sample-wise unbiased estimator of $\cL_\Q$.
    Formally, there exists $\ell \colon \cP(\Omega_G) \times \Omega_G \to \R \cup \{+\infty\}$ such that
    \begin{equation*}
        \cL_\Q(\P) = \E_{X \sim \Q}\ab[\ell(\P, X)].
    \end{equation*}
    \item \emph{Locality.} The sample-wise loss $\ell$ at a path $\omega$ should depend on the model only through its probability of $\omega$.
    Formally, there exists $\tilde\ell \colon [0, 1] \times \Omega_G \to \R \cup \{+\infty\}$ such that
    \begin{equation*}
        \ell(\P, \omega) = \tilde\ell(\P(\omega), \omega).
    \end{equation*}
    \item \emph{Smoothness.} For gradient-based optimisers to be applicable, we require $p \mapsto \tilde\ell(p, \omega)$ to be differentiable on $(0, 1]$ for all $\omega \in \Omega_G$.
\end{enumerate}
By the discrete case of a theorem of \citet[Theorem~2; \zcref{app:loss}]{bernardo1979expected}, these requirements force $\cL$ to be the path cross-entropy, up to a positive multiplicative constant and an additive term that does not depend on the model.
\newcommand{\StmtPropLoss}{
    Suppose $\Omega_G$ has at least three elements.
    Then $\cL$ satisfies requirements 1--4 if and only if there exist $a > 0$ and $b \colon \Omega_G \to \R$ such that, for every killed random walk $\Q$ on $G$ with finite support and every $\P \in \cP(\Omega_G)$, with $-\log 0 = +\infty$,
    \begin{equation}\eqlabel{eq:loss_form}
        \cL_\Q(\P) = a\,\E_\Q[-\log \P] + \E_\Q[b].
    \end{equation}
    Hence $\cL_\Q$ has the same minimisers as the \emph{path cross-entropy} $\E_\Q[-\log \P]$.
}
\begin{proposition}\label{prop:loss}\StmtPropLoss
\end{proposition}
Henceforth, $\cL_\Q(\P) = \E_\Q[-\log \P]$.

\paragraph{The model class.}
By \eqref{eq:killed_path_probability}, a model with an arbitrary initial distribution and kernels $\P(X_{n+1} \in \cdot \mid X_{0:n})$ that may depend on the entire history $X_{0:n}$ can represent every killed random walk, i.e.\ $\cC = \cP(\Omega_G)$.
Often, however, learning theory \citep{rissanen1978modeling,blumer1987occam} and empirical practice \citep{lecun1989backpropagation,geman1992neural} prefer a simpler model class.
Here, the less information about the history a kernel uses, the simpler it is.
We describe this information by the histories that a model cannot tell apart: for an equivalence relation $\sim$ on histories, let $\cC_\sim$ be the class of killed random walks on $G$ whose kernels agree at any two histories $h \sim h'$.
Relating the histories that end at the same vertex gives the class $\cM$ of killed Markov chains on $G$.
We find that $\cM$ is the smallest class $\cC_\sim$ for which $(\cL, \cC_\sim)$ is sound: \zcref{prop:markov_matches_terminal} shows that $(\cL, \cM)$ is sound, and \zcref{prop:markov_minimal} that every such class contains $\cM$.
\newcommand{\StmtPropMarkovMatchesTerminal}{
    For the reference $\Q$ and every killed Markov chain $\P$ on $G$ with initial distribution $\iota$ and kernel $p$,
    \begin{equation}\eqlabel{eq:loss_decomposition}
        \cL_\Q(\P) = H(\iota) + \E_\Q\ab[\sum_{n < T} -\log p(X_{n+1} \mid X_n)].
    \end{equation}
    $\cL_\Q$ has a unique minimiser $\P^\ast$ over $\cM$, the \emph{Markov projection} of $\Q$, which starts from $\iota$ and has kernel
    \begin{equation}\eqlabel{eq:markov_projection}
        p^\ast(v \mid u) = \frac{\sum_{n \in \N} \Q(X_n = u, X_{n+1} = v)}{\sum_{n \in \N} \Q(X_n = u)}
    \end{equation}
    for $u \in V$ visited by $\Q$ and $v \in V_{\partial}$.
    Its terminal distribution is $\tau$, and $\E_{\P^\ast}[T] = \E_\Q[T]$.
}
\begin{proposition}\label{prop:markov_matches_terminal}\StmtPropMarkovMatchesTerminal
\end{proposition}
The Markov projection $\P^\ast$ \citep{brunick2013mimicking} steps from each vertex $u$ as the reference paths do on average, regardless of their history before $u$.
It therefore differs from $\Q$ when $\Q$ uses its history, yet it ends at $\tau$.

\newcommand{\StmtPropMarkovMinimal}{
    If $(\cL, \cC_\sim)$ is sound, then $\sim$ relates only histories that end at the same vertex, and hence $\cM \subseteq \cC_\sim$.
    Since $(\cL, \cM)$ is sound, $\cM$ is the smallest class of the form $\cC_\sim$ for which $(\cL, \cC_\sim)$ is sound.
}
\begin{proposition}\label{prop:markov_minimal}\StmtPropMarkovMinimal
\end{proposition}

\paragraph{Training and generation.}
The loss and model class $(\cL, \cM)$ determine a framework for generating samples from $\tau$, which we call Kill Matching.
It has two stages, illustrated in \zcref{fig:kill_matching}.
At training, we find the minimiser of $\cL_\Q$ over $\cM$.
In practice, we restrict $\cM$ to the chains $\P_\theta$ with initial distribution $\iota$ and a parametric kernel $p_\theta$, and fit $\theta$ by gradient descent on $\cL_\Q(\P_\theta)$.
By \eqref{eq:loss_decomposition}, we have
\begin{equation}\label{eq:step_gradient}
    \nabla_\theta \cL_\Q(\P_\theta) = \E\nolimits_\Q[T]\, \nabla_\theta \E\nolimits_{\mathbb{S}}\ab[-\log p_\theta(X_{n+1} \mid X_n)],
\end{equation}
where $\mathbb{S}$ draws a path $\omega$ with probability $\Q(\omega)\, T(\omega)/\E_\Q[T]$ and $n$ from $\Unif\{0, \dots, T(\omega) - 1\}$.
Thus, with $(\omega, n)$ sampled from $\mathbb{S}$, $-\nabla_\theta \log p_\theta(\omega_{n+1} \mid \omega_n)$ is an unbiased estimate of $\nabla_\theta \cL_\Q(\P_\theta)$ up to the factor $\E_\Q[T]$, which may be absorbed into the learning rate.\footnote{Paths $\omega$ sampled from $\Q$ itself give unbiased estimates of $\nabla_\theta \cL_\Q(\P_\theta)$ too: $-T(\omega) \nabla_\theta \log p_\theta(\omega_{n+1} \mid \omega_n)$ with $n$ drawn as above, or $-\sum_{n < T(\omega)} \nabla_\theta \log p_\theta(\omega_{n+1} \mid \omega_n)$ (\zcref{app:soft_targets}).}
At generation, we run the trained chain from $X_0 \sim \iota$, drawing each step from $p_\theta$, until it draws $\partial$, and return its final state $X_{T-1}$.

\subsection{Designing sample paths}\label{ssec:path_design}
We extend Kill Matching to the case where only samples of $\tau$ are available, i.e.\ the final objects without how they were built, by designing $\Q$ ourselves.
Every $\Q$ with terminal distribution $\tau$ is a mixture of conditional laws $\Q_{a, x}$ of paths from $a$ to $x$, weighted by a coupling $\pi$ of an initial distribution $\iota$ and $\tau$, i.e.\ $\Q = \sum_{a, x} \pi(a, x)\, \Q_{a, x}$.
With $\pi$ and $\Q_{a, x}$, paths of $\Q$ can be drawn conditionally $\omega \sim \Q_{a, x}$ after drawing their endpoints $(a, x) \sim \pi$.
We propose two design principles for $\pi$ and $\Q_{a, x}$---least length, to make paths short and inference efficient, and maximum entropy, to favour no path over another beyond what least length requires---and consider three \emph{geodesic references} they entail (\zcref{fig:path_design}).

\begin{figure*}[t]
    \centering
    \resizebox{\linewidth}{!}{\input{figures/fig_paths.tex}}
    \caption{The conditional law $\Qgeo_{o, x}$ and its local alternatives $\Qfwd_{o, x}$ and $\Qbwd_{o, x}$. Left: the geodesics from $o$ to $x$ (black), and a path drawn along one of them (red). Right: for each, the probabilities it assigns to the three geodesics, each shown under its bar. Below: how each draws a step when sampling forwards from $o$ or backwards from $x$.}
    \label{fig:path_design}
\end{figure*}

\paragraph{Least length.}
Our primary principle is to minimise the expected length $\E_\Q[T]$ of the reference paths.
The chief reason is the cost of generation: at the optimum, the trained chain takes $\E_\Q[T]$ steps on average (\zcref{prop:markov_matches_terminal}).
It is also motivated by error accumulation: by \zcref{prop:error_accumulation}, the error of a suboptimal chain in its terminal distribution is at most $\E_\Q[T]$ times its average error per step.
\newcommand{\StmtPropErrorAccumulation}{
    Let $\Q$ and $\P$ be killed Markov chains on $G$ with the same initial distribution, kernels $q$ and $p$, and $\E_\Q[T] < \infty$.
    Let $\epsilon(v) = \KL{q(\cdot \mid v)}{p(\cdot \mid v)}$ be the per-step error at $v \in V$, and $\bar\epsilon = \E_\Q\ab[\sum_{n < T} \epsilon(X_n)] / \E_\Q[T]$ its average along the paths of $\Q$.
    Then
    \begin{equation}\eqlabel{eq:error_bound}
        \KL{\Q(X_{T-1} \in \cdot)}{\P(X_{T-1} \in \cdot)} \leq \E_\Q[T]\, \bar\epsilon.
    \end{equation}
    The bound is tight: for every $\tau \in \cP(V)$, $n \geq 1$ and $\epsilon > 0$, equality holds for some such $\Q$ and $\P$ on some graph whose vertex set contains $V$, where $\Q$ has terminal distribution $\tau$, $\E_\Q[T] = n$ and $\epsilon(v) = \epsilon$ at every vertex it visits.
}
\begin{proposition}\label{prop:error_accumulation}\StmtPropErrorAccumulation
\end{proposition}

A path from $a$ to $x$, which we assume exists for all $a$ in the support of $\iota$ and $x$ in the support of $\tau$, visits at least $d(a, x) + 1$ vertices, with equality exactly when it is a shortest path, or \emph{geodesic}.
Least length therefore makes $\Q$ a reference over geodesics.
When the coupling is ours to choose, least length selects it too: $\pi$ must minimise the expected distance $\sum_{a, x} \pi(a, x)\, d(a, x)$, i.e.\ lie in the set $\Pi_{\mathrm{OT}}(\iota, \tau)$ of optimal transport plans for the cost $d$ \citep{peyre2019computational}.

\paragraph{Maximum entropy.}
Among the references over geodesics, we choose by the principle of maximum entropy \citep{jaynes1957information} the one that commits to nothing beyond least length.
Intuitively, without evidence that some paths are easier to learn, no path should be preferred over another.
\newcommand{\StmtPropMaxEntropy}{
    Among the killed random walks $\Q$ on $G$ with initial distribution $\iota$ and terminal distribution $\tau$ that minimise $\E_\Q[T]$, the entropy $H(\Q)$ has a unique maximiser $\Qgeo$.
    Its conditional laws $\Qgeo_{a, x}$ are uniform on the geodesics from $a$ to $x$, and its coupling $\pi^{\mathrm{geo}}$ maximises $H(\pi) + \sum_{a, x} \pi(a, x) \log N(a, x)$ over $\Pi_{\mathrm{OT}}(\iota, \tau)$, where $N(a, x)$ is the number of geodesics from $a$ to $x$.
    If a coupling $\pi$ is given, the same holds with $\pi$ in place of $\pi^{\mathrm{geo}}$.
}
\begin{proposition}\label{prop:max_entropy}\StmtPropMaxEntropy
\end{proposition}
$\Qgeo$ is also the small-noise limit of Schr\"odinger bridges on $G$, as straight lines are of Brownian bridges \citep{leonard2012schrodinger}, and, with $\pi^{\mathrm{geo}}$, a killed Markov chain (\zcref{prop:sb_limit}).

Sampling $\Qgeo$ forwards needs the number of geodesics from each vertex to $x$, and backwards the number from $a$ to each vertex, both intractable to count in general.\footnote{For the graph of down-sets of a finite poset, with edges adding one element, the geodesics from $\emptyset$ to the whole poset are its linear extensions, \#P-complete to count \citep{brightwell1991counting}.}
However, a step from $v$ to $w$ stays on a geodesic exactly when $d(w, x) = d(v, x) - 1$, which is often cheap to check.
Applying maximum entropy to each step rather than to the whole path, we draw every step uniformly among those that stay on a geodesic, building the path forwards from $a$ (the \emph{forward local} conditional law $\Qfwd_{a, x}$) or backwards from $x$ (the \emph{backward local} conditional law $\Qbwd_{a, x}$).
Both are supported on geodesics, and coincide with $\Qgeo_{a, x}$ when $x$ is reached from $a$ by adding parts in any order (\zcref{lem:any_order}), but not in general (\zcref{fig:path_design}).
For molecule generation on QM9 (\citealp{ramakrishnan2014quantum}; \zcref{app:exp_molecules}), all three yield similar test likelihoods, and each beats conditional laws fixed on one geodesic per molecule, drawn at random or in RDKit SMILES order \citep{weininger1988smiles,rdkit}.

\paragraph{Training on designed paths.}
A designed reference offers more than sample paths: its step laws are known, and they can replace the sampled next vertex as the target of the loss.
\newcommand{\StmtLemSoftTargets}{
    Let $Z_n$ be a function of the path and the step $n$, such as $(X_0, X_{T-1})$, and define the \emph{soft target}
    \begin{equation*}
        Y(w \mid v, z) = \frac{\sum_{n \in \N} \Q(X_n = v, Z_n = z, X_{n+1} = w)}{\sum_{n \in \N} \Q(X_n = v, Z_n = z)}
    \end{equation*}
    for $w \in V_{\partial}$ and every pair $(v, z)$ that $\Q$ visits.
    Then, for every killed Markov chain $\P$ on $G$ with initial distribution $\iota$ and kernel $p$,
    \begin{equation*}
        \cL_\Q(\P) = H(\iota) + \E_\Q\ab[\sum_{n < T} H\ab(Y(\cdot \mid X_n, Z_n), p(\cdot \mid X_n))].
    \end{equation*}
}
\begin{lemma}\label{lem:soft_targets}\StmtLemSoftTargets
\end{lemma}
Using the soft target in place of the sampled next vertex lowers the variance of the stochastic gradient of \eqref{eq:step_gradient} (\zcref{lem:soft_variance}).
To leverage this for the geodesic references, we condition on the endpoints $Z_n = (X_0, X_{T-1})$, so that the soft target is the forward kernel of $\Q_{a, x}$.
Forward sampling draws from this kernel, so soft targets cost nothing beyond sampling for $\Qfwd_{a, x}$, and for $\Qgeo_{a, x}$ sampled forwards.
The backward local reference has its own advantage when $\iota$ is a point mass at a source $o$ and the graph is given explicitly: one breadth-first search from $o$ yields $d(o, \cdot)$ and $N(o, \cdot)$ for every target at once, so paths of $\Qbwd$ and of $\Qgeo$ can be sampled backwards at the cost of that search, although their soft targets are then not free.
We use the forward local reference by default, since in most of our experiments the distances it needs, and hence its soft targets, are free.

\section{Experiments}\label{sec:experiments}
We evaluate Kill Matching on unconditional generation of graphs with structural constraints and of molecules, and on maximum independent set search, framed as conditional generation.
Maximum independent set illustrates a general principle: the solutions of many combinatorial problems, such as travelling salesman tours or knapsack packings, can be built one element at a time while staying feasible, so Kill Matching applies to them directly.
Each subsection describes the construction graph, the reference with its initial distribution, and the model, and then compares with baselines.
Further experimental details are in \zcref{app:experiments}.

\subsection{Constrained graph generation}\label{ssec:exp_graphs}
\begin{figure}[t]
    \centering
    \input{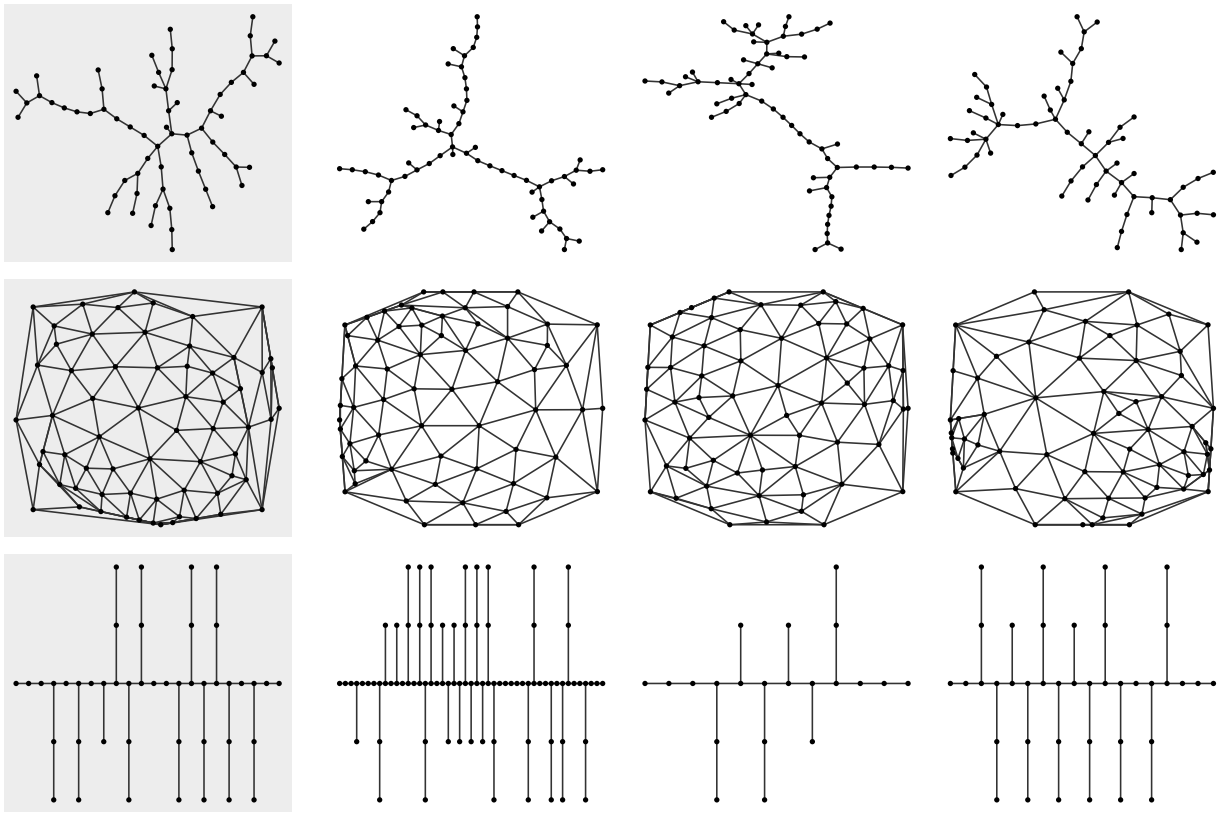}
    \caption{A test graph (shaded) and three graphs generated by Kill Matching, uncurated, on Tree, Planar, and Lobster (top to bottom).}
    \label{fig:graph_samples}
\end{figure}

We consider constrained generation of graphs in the tree, planar and lobster families, on the benchmarks of ConStruct \citep{madeira2024construct}.
We let the states of the construction graph be the pairs $(m, H)$ of an edge budget $m$ and a graph $H$ such that a graph in the constraint family can be built by adding $m$ edges to $H$.
A step adds an edge to $H$ and decrements $m$.
A reference path starts from the empty graph on the $n$ nodes of a training graph, with its number of edges $m$ as budget, and ends at that graph; on Tree and Lobster, $m = n - 1$.
As edges may be added in any order, our three geodesic references coincide here.
The kernel $p_\theta$ is parametrised by ConStruct's network, with its training configuration, and we let the model kill the walk only when $m = 0$, so that every generated graph is in the constraint family (\zcref{fig:graph_samples}).
We compare with ConStruct, DeFoG \citep{qin2025defog}, NSPSG \citep{zhang2026hard} and trajectory matching \citep[TM;][]{kemper2026trajectory}.

\zcref[S]{tab:exp_graphs} reports the ratio of DeFoG, which compares five graph statistics of the samples with those of the test set, relative to the training set.
This ratio is noisy because the training and test sets are small.
We therefore also compute a population ratio, against 2,000 fresh graphs from the data generator and relative to an exact sampler.
By this ratio, Kill Matching is the closest to the data of the models we ran.
It also takes fewer steps on average, one per edge.
\begin{table}[t]
    \centering
    \small
    \setlength{\tabcolsep}{1.8pt}
    \caption{Constrained graph generation. V.U.N. is the percentage of valid, unique and novel graphs. Rows marked $^{*}$ are models we ran: ConStruct retrained and DeFoG from its released checkpoints. Other baseline numbers are published, with ratios computed by us from their printed MMDs ($^{\dagger}$) or as printed ($^{\S}$). Best values in bold. Values are mean $\pm$ error, defined for each row in \zcref{app:exp_graphs}.}
    \label{tab:exp_graphs}
    \begin{tabular}{@{}lcccc@{}}
        \toprule
        Method & Ratio\,$\downarrow$ & Pop.\ ratio\,$\downarrow$ & V.U.N.\,$\uparrow$ & Calls\,$\downarrow$ \\
        \midrule
        \multicolumn{5}{@{}l}{\emph{Planar} (train 128, test 40, 64 nodes)} \\
        Exact & $1.05 \pm 0.06$ & 1 & 100.0 & --- \\
        ConStruct & 1.15$^{\dagger}$ & --- & $\mathbf{100.0} \pm 0.0$ & 500 \\
        ConStruct$^{*}$ & $1.49 \pm 0.42$ & $6.34 \pm 2.07$ & \textbf{100.0} & 500 \\
        DeFoG & $1.6 \pm 0.4^{\S}$ & --- & $99.5 \pm 1.0$ & 1000 \\
        DeFoG$^{*}$ & $1.91 \pm 0.14$ & 4.03 & $99.6 \pm 0.1$ & 1000 \\
        NSPSG (best) & \textbf{1.12}$^{\dagger}$ & --- & $\mathbf{100.0} \pm 0.0$ & 600 \\
        Kill Matching & $1.76 \pm 0.07$ & $\mathbf{3.51} \pm 0.18$ & \textbf{100.0} & \textbf{178} \\
        \midrule
        \multicolumn{5}{@{}l}{\emph{Tree} (train 128, test 40, 64 nodes)} \\
        Exact & $1.51 \pm 0.11$ & 1 & 100.0 & --- \\
        ConStruct & 1.71$^{\dagger}$ & --- & $83.0 \pm 1.8$ & 500 \\
        ConStruct$^{*}$ & $2.05 \pm 0.37$ & $1.47 \pm 0.18$ & $76.2 \pm 2.9$ & 500 \\
        DeFoG & $1.6 \pm 0.4^{\S}$ & --- & $96.5 \pm 2.6$ & 1000 \\
        DeFoG$^{*}$ & $\mathbf{1.34} \pm 0.12$ & 1.08 & $94.8 \pm 0.6$ & 1000 \\
        NSPSG (best) & 1.38$^{\dagger}$ & --- & $\mathbf{100.0} \pm 0.0$ & 600 \\
        TM & $2.5 \pm 0.6^{\S}$ & --- & $\mathbf{100.0} \pm 0.0$ & 1000 \\
        Kill Matching & $1.90 \pm 0.04$ & $\mathbf{0.85} \pm 0.03$ & \textbf{100.0} & \textbf{63} \\
        \midrule
        \multicolumn{5}{@{}l}{\emph{Lobster} (train 64, test 20, up to 100 nodes)} \\
        Exact & $0.81 \pm 0.03$ & 1 & 99.7 & --- \\
        ConStruct & 1.30$^{\dagger}$ & --- & $83.2 \pm 2.3$ & 500 \\
        ConStruct$^{*}$ & $1.13 \pm 0.20$ & $4.23 \pm 1.11$ & $76.8 \pm 3.4$ & 500 \\
        NSPSG (best) & 2.09$^{\dagger}$ & --- & $96.9 \pm 0.0$ & 600 \\
        Kill Matching & $\mathbf{0.94} \pm 0.01$ & $\mathbf{1.86} \pm 0.09$ & $\mathbf{97.40} \pm 0.09$ & \textbf{48} \\
        \bottomrule
    \end{tabular}
\end{table}

\vspace{-5pt}
\subsection{Molecule generation}\label{ssec:exp_molecules}
\begin{figure}[t]
    \centering
    \input{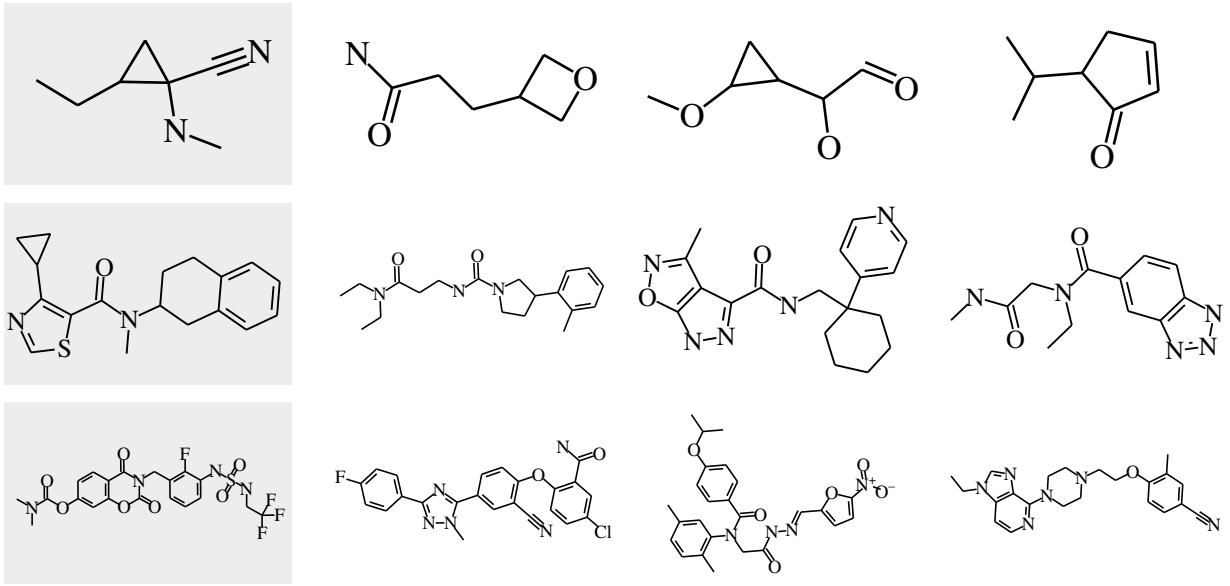}
    \caption{A test molecule (shaded) and three molecules generated by Kill Matching, uncurated, on QM9, MOSES, and GuacaMol (top to bottom). Hydrogens are implicit.}
    \label{fig:mol_samples}
\end{figure}
\begin{figure*}[t]
    \centering
    \resizebox{\linewidth}{!}{\input{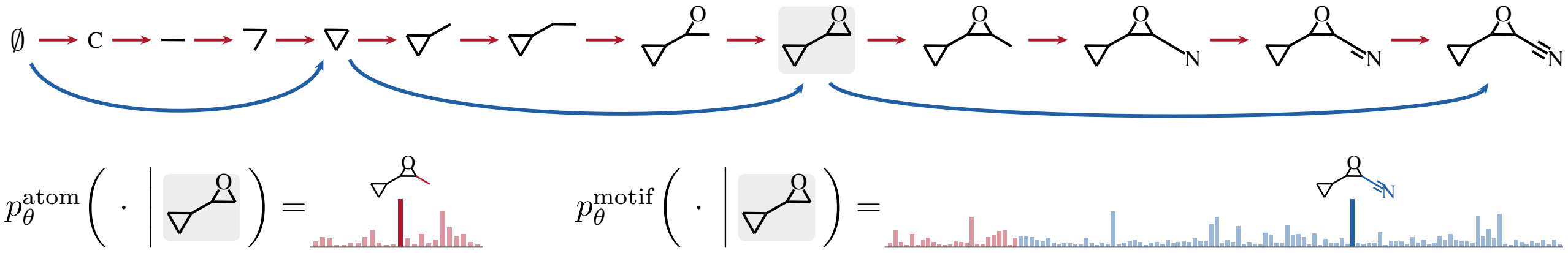}}
    \caption{Shorter paths at the cost of more choices. Top: two paths that build a QM9 molecule, with 12 atom steps (red arrows) or 3 motif steps (blue arrows). Bottom: the kernels $p^{\mathrm{atom}}_\theta$ over atom steps and $p^{\mathrm{motif}}_\theta$ over motif steps at the shaded molecule, with illustrative probabilities on separate scales, atom steps in red and motif steps in blue.}
    \label{fig:moves}
\end{figure*}

We consider unconditional generation of molecules on QM9 \citep{ramakrishnan2014quantum}, MOSES \citep{polykovskiy2020molecular} and GuacaMol \citep{brown2019guacamol} (\zcref{fig:mol_samples}).
The states of the construction graph are the connected molecules within the valences seen in the training data.
We use two sets of steps, and hence two construction graphs: atom steps, which add an atom or a bond, and motif steps, which also insert a whole motif from a fixed vocabulary, shortening the paths at the price of more choices per step (\zcref{fig:moves}).
A reference path starts from the empty molecule and ends at a training molecule, following the forward local conditional law on each graph.
With motif steps, this reference needs the geodesics of each molecule, which are too costly to compute for the larger molecules of GuacaMol. Hence, we also use a tractable alternative, which fixes the motifs of each molecule once, as in MoLeR \citep{maziarz2022learning}, and adds them one at a time, in a random order (\zcref{app:exp_molecules}).
The kernel $p_\theta$ is parametrised by the network of DiGress \citep{vignac2023digress} and DeFoG \citep{qin2025defog}, and as every state is a molecule, we let the model kill the walk at any state.
We compare with DiGress, DisCo \citep{xu2024discrete}, Cometh \citep{siraudin2024cometh}, DeFoG and TM (\zcref{tab:exp_molecules}).

\begin{table*}[t]
    \centering
    \small
    \setlength{\tabcolsep}{3.5pt}
    \caption{Molecule generation. Columns are those reported by DiGress and DeFoG. V.U.N. is the percentage of valid, unique and novel molecules. On GuacaMol, FCD and KL are the benchmark's scores, decreasing functions of the FCD and the KL divergences, in percent. On MOSES, the FCD is against the scaffold test set, and the baselines marked $^{\ddagger}$ do not state their test set. Values are means, and best values are in bold. Error bars, additional rows, and further details in \zcref{tab:exp_molecules_full}. MOSES results on the standard test set in \zcref{tab:moses_both}. Numbers of training molecules, test molecules, and the maximum number of heavy atoms in parentheses for each dataset.}
    \label{tab:exp_molecules}
    \begin{tabular}{@{}lcccccccccccc@{}}
        \toprule
        & \multicolumn{3}{c}{QM9 (97k, 13k, 9)} & \multicolumn{4}{c}{MOSES (1.58M, 176k, 27)} & \multicolumn{4}{c}{GuacaMol (1.12M, 210k, 88)} & \\
        \cmidrule(lr){2-4} \cmidrule(lr){5-8} \cmidrule(lr){9-12}
        Method & Valid\,$\uparrow$ & Unique\,$\uparrow$ & FCD\,$\downarrow$ & Valid\,$\uparrow$ & Unique\,$\uparrow$ & Novel\,$\uparrow$ & FCD\,$\downarrow$ & Valid\,$\uparrow$ & FCD\,$\uparrow$ & KL\,$\uparrow$ & V.U.N.\,$\uparrow$ & Calls\,$\downarrow$ \\
        \midrule
        Real molecules & --- & --- & 0.065 & --- & --- & --- & 0.518 & --- & 88.2 & 99.8 & --- & --- \\
        \midrule
        DiGress & 99.0 & 96.2 & --- & 85.7 & \textbf{100.0} & 95.0 & 1.19 & 85.2 & 68.0 & 92.9 & 85.1 & 500 \\
        DisCo & --- & --- & --- & 88.3 & \textbf{100.0} & \textbf{97.7} & 1.44$^{\ddagger}$ & 86.6 & 59.7 & 92.6 & 86.5 & $\geq$50 \\
        Cometh & --- & --- & --- & 90.5 & 99.9 & 92.6 & 1.27$^{\ddagger}$ & 98.9 & 72.7 & 96.7 & 97.6 & $\geq$500 \\
        DeFoG & 99.3 & 96.3 & 0.12 & 92.8 & 99.9 & 92.1 & 1.95$^{\ddagger}$ & 99.0 & 73.8 & \textbf{97.7} & 97.9 & 500 \\
        TM (best) & 99.0 & \textbf{96.6} & 0.085 & 82.0 & \textbf{100.0} & 94.6 & 0.94$^{\ddagger}$ & --- & --- & --- & --- & 500 \\
        Kill Matching & \textbf{100.0} & 96.5 & 0.070 & \textbf{100.0} & \textbf{100.0} & 87.3 & 0.547 & \textbf{100.0} & 82.7 & 96.4 & \textbf{98.9} & 13, 32, 42 \\
        KM, motifs & \textbf{100.0} & 96.4 & \textbf{0.068} & \textbf{100.0} & 99.9 & 81.7 & \textbf{0.530} & --- & --- & --- & --- & \textbf{5}, \textbf{7}, --- \\
        KM, fixed motifs & \textbf{100.0} & 96.4 & 0.070 & \textbf{100.0} & \textbf{100.0} & 82.7 & 0.556 & \textbf{100.0} & \textbf{83.8} & 96.8 & 98.6 & 8, 13, \textbf{20} \\
        \bottomrule
    \end{tabular}
\end{table*}
\vspace{2.95pt}
Every molecule Kill Matching generates is valid and, by FCD \citep{preuer2018frechet}, its samples are the closest to the data on all three datasets.
Kill Matching also takes fewer calls than the baselines, further reduced by motif steps, at no detectable cost to FCD.

\subsection{Maximum independent set search}\label{ssec:exp_mis}
\begin{figure}[t]
    \centering
    \input{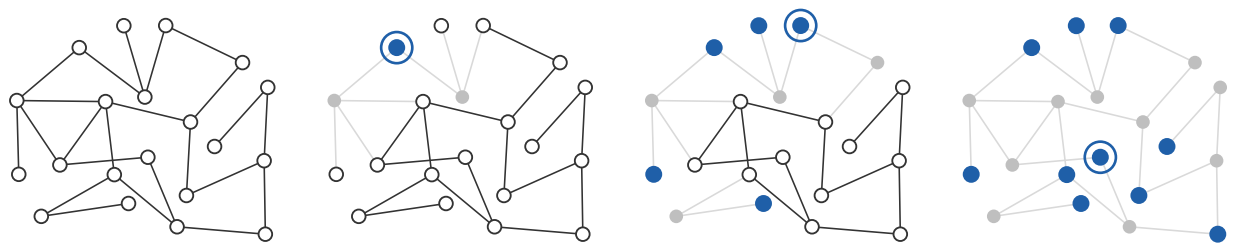}
    \caption{A greedy path of Kill Matching building an independent set of a small Erd\H{o}s--R\'enyi graph, after 0, 1, 5 and 10 steps (left to right). Free nodes in white, blocked nodes in grey, and chosen nodes in blue, with the last chosen node ringed.}
    \label{fig:mis}
\end{figure}

We consider conditional generation of a maximum independent set of a given graph, a largest set of nodes of which no two are adjacent. We use the benchmarks of DIFUSCO \citep{sun2023difusco}: Erd\H{o}s--R\'enyi graphs with 700 to 800 nodes (ER) and SATLIB graphs, which encode satisfiability problems, labelled with large independent sets by a solver.
The states of the construction graph are the independent sets of the input graph, and a step adds a node adjacent to none in the set.
A reference path starts from the empty set and ends at the labelled set of the same graph.
As nodes may be added in any order, our three geodesic references coincide here.
The kernel $p_\theta$ is parametrised by DIFUSCO's network, with its training budget, and we let the model kill the walk only when no node can be added, so that every output is independent and maximal (\zcref{fig:mis}).
Since the task is to find one large set, not to sample, we decode greedily, as DIFUSCO does.
Each call takes the most probable step or, with top-$k$ decoding, up to $k$ of the most probable steps, skipping any that an earlier one blocks.
We compare with our rerun of DIFUSCO's released checkpoints.

Kill Matching finds larger independent sets than DIFUSCO, with fewer calls (\zcref{tab:exp_mis}).
On SATLIB, top-$k$ decoding is needed to stay below DIFUSCO's calls.
On ER, whose sets are about ten times smaller, greedy decoding suffices.

\section{Related work}\label{sec:related}
\paragraph{Discrete flow matching.}\label{ssec:dfm}
Discrete flow matching (DFM) \citep{campbell2024generative,gat2024discrete} learns a \emph{continuous-time} Markov chain on sequences of a fixed length $L$ over a finite alphabet.
In the masked setting of \citet{gat2024discrete}, the optimal process has a time-independent transition kernel $q$ equal to the kernel of the geodesic references\footnote{Our three geodesic references coincide here, since coordinates may be unmasked in any order.} of Kill Matching on the construction graph of partially masked sequences, whose steps unmask one coordinate (\zcref{app:proofs_dfm}).
To see this, we bring our loss and the DFM loss to a common form, letting $p_\theta$ be the kernel of the process defined by the DFM network.
With $t$ uniform, the DFM loss \citep[equation 28]{gat2024discrete} is, up to a constant,
\begin{equation*}
    \begin{gathered}
        \E_\Q\ab[\sum_{n < T} \lambda_n \ab(-\log p_\theta(X_{n+1} \mid X_n))], \\
        \lambda_n = (L - n) \int_0^1 \binom{L}{n} \kappa_t^n (1 - \kappa_t)^{L - n}\, dt,
    \end{gathered}
\end{equation*}
where the scheduler $\kappa_t$ is the probability that a coordinate is unmasked by time $t$.
Setting $\lambda_n = 1$ gives our loss \eqref{eq:loss_decomposition}.
\begin{table}[t]
    \centering
    \small
    \setlength{\tabcolsep}{4.5pt}
    \caption{Maximum independent set search. Each row compares Kill Matching, with greedy or top-$k$ decoding, against a DIFUSCO setting (steps $\times$ samples). Network calls per graph in parentheses. Difference is our independent set size minus DIFUSCO's, as mean $\pm$ standard error over the test graphs. W / T / L counts the test graphs on which our independent sets are larger, equal or smaller. Details in \zcref{app:exp_mis}.}
    \label{tab:exp_mis}
    \begin{tabular}{@{}llll@{}}
        \toprule
        DIFUSCO & Kill Matching & Difference\,$\uparrow$ & W / T / L \\
        \midrule
        \multicolumn{4}{@{}l}{\emph{ER} (train 163,840, test 128, up to 800 nodes)} \\
        $20 \times 8$ (160) & greedy (43.3) & $+2.256 \pm 0.076$ & 127 / 1 / 0 \\
        $50 \times 1$ (50) & greedy (43.3) & $+4.925 \pm 0.138$ & 128 / 0 / 0 \\
        \midrule
        \multicolumn{4}{@{}l}{\emph{SATLIB} (train 39,500, test 500, up to 1,347 nodes)} \\
        $50 \times 4$ (200) & top-3 (142.4) & $+0.166 \pm 0.033$ & 181 / 234 / 85 \\
        $50 \times 1$ (50) & top-12 (36.2) & $+0.437 \pm 0.041$ & 287 / 139 / 74 \\
        \bottomrule
    \end{tabular}
\end{table}
Since $X_n$ has $n$ unmasked coordinates, $\lambda_n$ is a function of $X_n$, so in both losses $p_\theta(\cdot \mid v)$ can be optimised for each vertex $v$ separately, and both are minimised by the kernel of the reference.
Outside the masked setting, the kernel of the optimal process may depend on $t$, so the correspondence is no longer exact.

\paragraph{Trajectory matching.}\label{ssec:trajectory_matching}
Concurrently with this work, \citet{kemper2026trajectory} propose trajectory matching, which also generates structured objects by a sequence of steps on a construction graph.
Where our model is a Markov chain that returns its state when it is killed, theirs is a continuous-time Markov chain with an external clock, which runs from $t = 0$ and returns its state at $t = 1$.
They choose this model to generalise discrete flow matching, whereas ours is the smallest model class for which learning is sound.
The two frameworks have analogous components, but this difference affects each of them.
The reference they learn from also runs on the clock: it follows a path from a source to a data point, drawn from a chosen trajectory distribution, and takes its steps at random times in $[0, 1]$.
These distributions are chosen so that their rates have a closed form and compared as inductive biases, whereas we derive ours from least length and maximum entropy.
Training matches the rates of the two chains at every time, with Rao--Blackwellised targets in the role of our soft targets.
At generation, they sample with Euler steps, each of which may apply several steps at once, which together can leave the construction graph, so their samples can include invalid molecules \citep[Appendix~G.3]{kemper2026trajectory}, whereas each step of Kill Matching stays in the construction graph.

\paragraph{Generative flow networks.}\label{ssec:gflownets}
Generative flow networks \citep{bengio2021flow,bengio2023gflownet} also build structured objects using constructive steps and a terminating action, which can be seen as running a killed Markov chain $\P_\theta$ on a directed acyclic construction graph.
However, they learn the chain in a different problem setting: rather than using samples from the data distribution, they use a reward function $R$ proportional to the data density.\footnote{\citet{zhang2022generative} apply them to data by learning the reward along with the chain, as an energy-based model fitted to the data.}
A common objective, trajectory balance \citep{malkin2022trajectory}, minimises $\big(\log \frac{Z\, \P_\theta(\omega)}{R(x)\, P_B(\omega \mid x)}\big)^2$ over paths $\omega$ ending at $x$, where $Z$ is a learned constant and $P_B(\cdot \mid x)$ is a chosen distribution over the paths that end at $x$, analogous to our reference.
Without samples $x$, they cannot draw training paths from $P_B(\cdot \mid x)$, so they draw them from $\P_\theta$ itself as it learns.

\section{Conclusion}\label{sec:conclusion}
We introduced Kill Matching, a framework for generating structured objects with a killed Markov chain on a construction graph, learned from recorded construction sequences or only their final states.
We showed that, under natural requirements, the learning objective must be the cross-entropy of whole paths, and that killed Markov chains are the smallest model class whose minimiser reproduces the distribution of final states on every graph.
When only the final states are observed, we designed the paths to be as short as possible, which minimises the number of network calls, and otherwise of maximum entropy.
On constrained graph generation, molecule generation and maximum independent set search, Kill Matching matches or outperforms discrete diffusion and flow models in sample quality, with every sample valid by construction, and with fewer calls per sample.
However, with one call per step, the number of calls is fixed by the path length.
Few-step approaches could be explored to reduce it further.\footnote{Top-$k$ decoding is viable in maximum independent set search, but sampling $k$ steps in parallel harms molecule generation (\mbox{\zcref{tab:parallel_moves}}).}
Finally, learning directly from recorded construction sequences could be examined, as on chemical synthesis routes, for example, it would let Kill Matching generate molecules together with a route to synthesise them.

\section*{Impact Statement}
This paper presents work whose goal is to advance the field of machine learning.
Generative models of molecules could in principle be used to propose harmful compounds.
Our models are trained on public benchmarks of small organic and drug-like molecules, do not optimise any property, and add no capability beyond that of existing molecular generative models.
We see no other societal consequences that must be highlighted here.

\section*{AI Disclosure Statement}
We used large language models as assistants to draft text, to check derivations and proofs, to write the code that generates the figures, and to write experiment code.
All results were run, checked and interpreted by the authors, who take full responsibility for the content of the paper.

\bibliographystyle{icml2027}
\bibliography{references}

\appendix
\onecolumn

\section{Theoretical results and proofs for \texorpdfstring{\zcref{ssec:flow_matchin_on_graph}}{Section 3.1}}\label{app:proofs_learning}

\subsection{The loss}\label{app:loss}
For reference, the four requirements of \zcref{ssec:flow_matchin_on_graph} are, for every killed random walk $\Q$ on $G$ with finite support,
\begin{enumerate}
    \item \emph{Properness.} $\cL_\Q(\P) \geq \cL_\Q(\Q)$ for all $\P \in \cP(\Omega_G)$, with equality only if $\P = \Q$.
    \item \emph{Estimability.} There exists $\ell \colon \cP(\Omega_G) \times \Omega_G \to \R \cup \{+\infty\}$ such that $\cL_\Q(\P) = \E_{X \sim \Q}[\ell(\P, X)]$.
    \item \emph{Locality.} There exists $\tilde\ell \colon [0, 1] \times \Omega_G \to \R \cup \{+\infty\}$ such that $\ell(\P, \omega) = \tilde\ell(\P(\omega), \omega)$.
    \item \emph{Smoothness.} The map $p \mapsto \tilde\ell(p, \omega)$ is differentiable on $(0, 1]$ for all $\omega \in \Omega_G$.
\end{enumerate}
\begin{restate}{prop:loss}\StmtPropLoss
\end{restate}
\begin{proof}[Proof of \zcref{prop:loss}]
    We prove the two directions in turn.
    For the first, suppose $\cL$ satisfies requirements 1--4, and write $g_\omega(p) = \tilde\ell(p, \omega)$ for the sample-wise loss of a path $\omega$ to which the model gives probability $p$.
    We show in three steps that, for some $a > 0$ and $b \colon \Omega_G \to \R$, and with $-\log 0 = +\infty$,
    \begin{equation*}
        g_\omega(p) = -a \log p + b(\omega) \qquad \forall p \in [0, 1],\ \omega \in \Omega_G.
    \end{equation*}
    We find this form on $(0, 1]$ with some $a \in \R$, then show that $a > 0$, and finally extend the form to $p = 0$.

    \emph{Form on $(0, 1]$.}
    We test requirement 1 on distributions supported on three paths.
    Fix distinct $\omega_1, \omega_2, \omega_3 \in \Omega_G$, which exist as $\Omega_G$ has at least three elements.
    For $s \in \Delta = \{s \in (0, 1)^3 : s_1 + s_2 + s_3 = 1\}$, let
    \begin{equation*}
        \Q_s = s_1 \delta_{\omega_1} + s_2 \delta_{\omega_2} + s_3 \delta_{\omega_3}.
    \end{equation*}
    By requirements 2 and 3, for $t \in \Delta$,
    \begin{equation*}
        \cL_{\Q_s}(\Q_t) = s_1 g_{\omega_1}(t_1) + s_2 g_{\omega_2}(t_2) + s_3 g_{\omega_3}(t_3),
    \end{equation*}
    which by requirement 1 is minimised over $\Delta$ at $t = s$.
    By requirement 4 it is differentiable in $t$, so its gradient at $t = s$ is orthogonal to the tangent space of $\Delta$ at $s$, $\{v : v_1 + v_2 + v_3 = 0\}$, and hence lies in its orthogonal complement $\{(c, c, c) : c \in \R\}$.
    Its three coordinates are therefore equal, to a common value we denote $\lambda(s)$:
    \begin{equation*}
        s_1 g_{\omega_1}'(s_1) = s_2 g_{\omega_2}'(s_2) = s_3 g_{\omega_3}'(s_3) = \lambda(s).
    \end{equation*}
    The third coordinate takes up the mass left by the first two, so these can be varied independently, and varying $s$ in this way shows that $\lambda$ is constant.

    Specifically, taking $s = (\alpha, \beta, 1 - \alpha - \beta)$ shows that $\alpha\, g_{\omega_1}'(\alpha) = \beta\, g_{\omega_2}'(\beta)$ whenever $\alpha + \beta < 1$.
    Thus, for any $\beta_1, \beta_2 \in (0, 1)$, taking $\alpha < 1 - \max(\beta_1, \beta_2)$ gives
    \begin{equation*}
        \beta_1 g_{\omega_2}'(\beta_1) = \alpha\, g_{\omega_1}'(\alpha) = \beta_2 g_{\omega_2}'(\beta_2).
    \end{equation*}
    Therefore, $\beta\, g_{\omega_2}'(\beta)$ takes the same value at every $\beta \in (0, 1)$, say $-a \in \R$.
    The same chain gives $\alpha\, g_{\omega_1}'(\alpha) = -a$ for every $\alpha \in (0, 1)$, as every such $\alpha$ admits a $\beta_1$ with $\alpha + \beta_1 < 1$.

    For any other path $\omega \notin \{\omega_1, \omega_2\}$, the same argument applied to the triple $(\omega, \omega_1, \omega_2)$ shows that $r\, g_\omega'(r)$ and $r\, g_{\omega_1}'(r)$ are equal to the same constant $-a$ on $(0, 1)$.
    Thus
    \begin{equation*}
        r\, g_\omega'(r) = -a \qquad \forall r \in (0, 1),\ \omega \in \Omega_G.
    \end{equation*}
    Integrating $g_\omega'(r) = -a / r$ gives $g_\omega(r) = -a \log r + b(\omega)$ for $r \in (0, 1)$, for some $b(\omega) \in \R$.
    Both sides are continuous at $r = 1$, the left-hand side because $g_\omega$ is differentiable there by requirement 4, so
    \begin{equation*}
        g_\omega(r) = -a \log r + b(\omega) \qquad \forall r \in (0, 1],\ \omega \in \Omega_G.
    \end{equation*}

    \emph{Sign of $a$.}
    We now test requirement 1 on two paths.
    Let $\Q = \frac12 \delta_{\omega_1} + \frac12 \delta_{\omega_2}$ and, for $t \in (0, 1)$, let $\P_t = t \delta_{\omega_1} + (1 - t) \delta_{\omega_2}$, so that $\Q = \P_{1/2}$.
    By requirements 2 and 3 and the form on $(0, 1]$,
    \begin{equation*}
        \cL_\Q(\P_t) = \frac12 g_{\omega_1}(t) + \frac12 g_{\omega_2}(1 - t) = -\frac{a}{2} \log\ab(t (1 - t)) + \frac{b(\omega_1) + b(\omega_2)}{2}.
    \end{equation*}
    If $a = 0$, this does not depend on $t$, so $\cL_\Q(\P_t) = \cL_\Q(\Q)$ for every $t \in (0, 1)$, although $\P_t \neq \Q$ for $t \neq \frac12$, contradicting the equality case of requirement 1.
    If $a < 0$, then $-a / 2 > 0$, so this tends to $-\infty$ as $t \to 0$ or $t \to 1$ and falls below $\cL_\Q(\Q)$, contradicting requirement 1 again.
    Therefore $a > 0$.

    \emph{Value at $0$.}
    It remains to find the loss of a path to which the model gives probability zero.
    We test requirement 1 on a model that puts all its mass on another path.
    Let $\omega_1 \neq \omega_2$ and $\P = \delta_{\omega_2}$, and, for $\epsilon \in (0, 1)$, let $\Q_\epsilon = \epsilon \delta_{\omega_1} + (1 - \epsilon) \delta_{\omega_2}$.
    By requirement 1,
    \begin{equation*}
        \epsilon\, g_{\omega_1}(0) + (1 - \epsilon)\, b(\omega_2) = \cL_{\Q_\epsilon}(\P) \geq \cL_{\Q_\epsilon}(\Q_\epsilon) = \epsilon \ab(b(\omega_1) - a \log \epsilon) + (1 - \epsilon) \ab(b(\omega_2) - a \log (1 - \epsilon)).
    \end{equation*}
    Subtracting $(1 - \epsilon)\, b(\omega_2)$ and dividing by $\epsilon$ gives
    \begin{equation*}
        g_{\omega_1}(0) \geq b(\omega_1) + a \ab(-\log \epsilon - \frac{1 - \epsilon}{\epsilon} \log (1 - \epsilon)).
    \end{equation*}
    As $\epsilon \to 0$, $-\log \epsilon \to +\infty$ and $\frac{1 - \epsilon}{\epsilon} \log (1 - \epsilon) \to -1$.
    Thus, as $a > 0$, the right-hand side tends to $+\infty$, while the left-hand side does not depend on $\epsilon$.
    Hence $g_{\omega_1}(0) = +\infty$, and, as $\omega_1$ was arbitrary, $g_\omega(0) = +\infty = -a \log 0 + b(\omega)$ for every $\omega$.

    \emph{Conclusion.}
    By requirement 3 and the three steps, $\ell(\P, \omega) = g_\omega(\P(\omega)) = -a \log \P(\omega) + b(\omega)$ for every $\P \in \cP(\Omega_G)$ and $\omega \in \Omega_G$.
    Therefore, by requirement 2,
    \begin{equation*}
        \cL_\Q(\P) = \E_{X \sim \Q}\ab[-a \log \P(X) + b(X)] = a\, \E_\Q[-\log \P] + \E_\Q[b],
    \end{equation*}
    which is \eqref{eq:loss_form}.

    \emph{Converse.}
    Suppose now that $\cL$ has the form \eqref{eq:loss_form}, with $a > 0$.
    Requirements 2 and 3 hold with $\tilde\ell(p, \omega) = -a \log p + b(\omega)$, and requirement 4 holds as $p \mapsto -a \log p$ is differentiable on $(0, 1]$.
    For requirement 1, let $\Q$ have finite support, so that $\E_\Q[b]$ and $H(\Q)$ are finite.
    Then, for every $\P \in \cP(\Omega_G)$,
    \begin{equation*}
        \cL_\Q(\P) - \cL_\Q(\Q) = a \ab(\E_\Q[-\log \P] - \E_\Q[-\log \Q]) = a \KL{\Q}{\P} \geq 0,
    \end{equation*}
    with equality if and only if $\P = \Q$.
\end{proof}

\subsection{The Markov projection}
As in \zcref{ssec:flow_matchin_on_graph}, let $\Q$ be the reference, with initial distribution $\iota$, terminal distribution $\tau$ and $\E_\Q[T] < \infty$.
\begin{restate}{prop:markov_matches_terminal}\StmtPropMarkovMatchesTerminal
\end{restate}
We prove \zcref{prop:markov_matches_terminal} in two steps, both of which rest on the occupation measures of a killed random walk, the expected numbers of times it visits each vertex and traverses each edge.
We first define them and collect the identities they satisfy (\zcref{lem:occupation}), and use them to express the kernel of the Markov projection.
\zcref[S]{lem:decomposition} then expresses the loss through the occupation measures of $\Q$ and shows that it is minimised by matching $p$ to $p^\ast$ at every vertex that $\Q$ visits.
\zcref[S]{lem:preservation} shows that the resulting chain $\P^\ast$ has the same occupation measures as $\Q$, from which its terminal distribution and expected length follow.

\paragraph{Occupation measures.}
For a killed random walk $\Q$ on $G$, let
\begin{equation*}
    \rho_\Q(v) \coloneqq \sum_{n \in \N} \Q(X_n = v), \qquad \rho_\Q(u, v) \coloneqq \sum_{n \in \N} \Q(X_n = u, X_{n+1} = v),
\end{equation*}
for $v \in V$, and for $u \in V$ and $v \in V_{\partial}$.
By Tonelli's theorem, $\rho_\Q(v) = \E_\Q\ab[\sum_{n \in \N} \mathbf{1}[X_n = v]]$ is the expected number of visits to $v$, and likewise $\rho_\Q(u, v)$ is the expected number of traversals of $(u, v)$.

\begin{lemma}\label{lem:occupation}
    For every killed random walk $\Q$ on $G$, in $[0, \infty]$,
    \begin{enumerate}[label=(\roman*)]
        \item $\sum_{v \in V} \rho_\Q(v) = \E_\Q[T]$,
        \item $\sum_{v \in V_{\partial}} \rho_\Q(u, v) = \rho_\Q(u)$ for every $u \in V$,
        \item $\rho_\Q(u, \partial) = \Q(X_{T-1} = u)$ for every $u \in V$,
        \item $\rho_\Q(v) = \Q(X_0 = v) + \sum_{u \in V} \rho_\Q(u, v)$ for every $v \in V$,
        \item $\rho_\Q(u, v) = \rho_\Q(u)\, q(v \mid u)$ for every $u \in V$ and $v \in V_{\partial}$, if $\Q$ is a killed Markov chain with kernel $q$.
    \end{enumerate}
    In particular, $\rho_\Q(v)$ and $\rho_\Q(u, v)$ are finite when $\E_\Q[T] < \infty$.
\end{lemma}
\begin{proof}
    Throughout, we use that a killed path is in $V$ before its termination time and at $\partial$ from then on.
    All sums below have non-negative terms, so, by Tonelli's theorem, they can be taken in any order.

    (i)
    The expected number of visits to vertices of $V$ is the expected path length.
    Formally,
    \begin{align*}
        \sum_{v \in V} \rho_\Q(v)
        &= \sum_{v \in V} \sum_{n \in \N} \Q(X_n = v) = \sum_{n \in \N} \sum_{v \in V} \Q(X_n = v) \\
        &= \sum_{n \in \N} \Q(X_n \in V) = \sum_{n \in \N} \Q(n < T) = \E_\Q\ab[\sum_{n \in \N} \mathbf{1}[n < T]] = \E_\Q[T].
    \end{align*}

    (ii)
    The expected number of steps out of $u$, to a vertex or to $\partial$, is the expected number of visits to $u$.
    Formally,
    \begin{align*}
        \sum_{v \in V_{\partial}} \rho_\Q(u, v)
        &= \sum_{v \in V_{\partial}} \sum_{n \in \N} \Q(X_n = u, X_{n+1} = v) = \sum_{n \in \N} \sum_{v \in V_{\partial}} \Q(X_n = u, X_{n+1} = v) \\
        &= \sum_{n \in \N} \Q(X_n = u) = \rho_\Q(u).
    \end{align*}

    (iii)
    The expected number of times the walk is killed at $u$ is the probability that it ends at $u$.
    Formally,
    \begin{align*}
        \rho_\Q(u, \partial)
        &= \sum_{n \in \N} \Q(X_n = u, X_{n+1} = \partial) = \sum_{n \in \N} \Q(X_n = u, T = n + 1) \\
        &= \sum_{n \in \N} \Q(X_{T-1} = u, T = n + 1) = \Q(X_{T-1} = u).
    \end{align*}

    (iv)
    The expected number of visits to $v$ is the probability of starting at $v$ plus the expected number of steps into $v$.
    Formally,
    \begin{align*}
        \rho_\Q(v)
        &= \Q(X_0 = v) + \sum_{n \geq 1} \Q(X_n = v) = \Q(X_0 = v) + \sum_{n \geq 1} \sum_{u \in V} \Q(X_{n-1} = u, X_n = v) \\
        &= \Q(X_0 = v) + \sum_{u \in V} \sum_{n \in \N} \Q(X_n = u, X_{n+1} = v) = \Q(X_0 = v) + \sum_{u \in V} \rho_\Q(u, v),
    \end{align*}
    where the second equality uses that nothing follows $\partial$, so $u = \partial$ contributes nothing.

    (v)
    The expected number of steps from $u$ to $v$ is the expected number of visits to $u$ times the probability of stepping from $u$ to $v$.
    Formally, $X_n = u \in V$ implies $n < T$, so, by the Markov property, $\Q(X_n = u, X_{n+1} = v) = \Q(X_n = u)\, q(v \mid u)$, and
    \begin{equation*}
        \rho_\Q(u, v) = \sum_{n \in \N} \Q(X_n = u, X_{n+1} = v) = \sum_{n \in \N} \Q(X_n = u)\, q(v \mid u) = \rho_\Q(u)\, q(v \mid u).
    \end{equation*}

    Finally, if $\E_\Q[T] < \infty$, (i) gives $\rho_\Q(v) \leq \E_\Q[T]$, and (ii) gives $\rho_\Q(u, v) \leq \rho_\Q(u)$.
\end{proof}

\zcref[S]{lem:occupation} lets us write the Markov projection \eqref{eq:markov_projection} in terms of occupation measures,
\begin{equation*}
    p^\ast(v \mid u) = \frac{\rho_\Q(u, v)}{\rho_\Q(u)} \qquad \forall u \in V_+,
\end{equation*}
where $V_+ \coloneqq \{v \in V : \rho_\Q(v) > 0\}$ is the set of vertices that $\Q$ visits.
This is a kernel, as it sums to $1$ over $v \in V_{\partial}$ by \zcref{lem:occupation}(ii).
Written in this way, the Markov projection yields a form of the loss in terms of occupation measures (\zcref{lem:decomposition}).
In its proof, and in that of \zcref{lem:preservation}, we need two further facts, which hold as $p^\ast$ averages the steps of $\Q$.
First, $p^\ast$ only takes steps that $\Q$ takes.
Second, as a consequence, a chain with kernel $p^\ast$ and initial distribution $\iota$ never reaches a vertex that $\Q$ does not visit.

\begin{lemma}\label{lem:decomposition}
    Let $\Q$ be a killed random walk on $G$ with initial distribution $\iota$ and $\E_\Q[T] < \infty$.
    Define $V_+$ and $p^\ast$ from $\Q$ as above.
    Let $\mu$ be a probability distribution on $V$ and $p$ a kernel, and let
    \begin{equation*}
        \P(\omega) = \mu(\omega_0) \prod_{n < T(\omega)} p(\omega_{n+1} \mid \omega_n)
    \end{equation*}
    for every killed path $\omega$.
    Then
    \begin{equation}\label{eq:loss_weighted}
    \begin{aligned}
        \E_\Q[-\log \P]
        &= H(\iota, \mu) + \E_\Q\ab[\sum_{n < T} -\log p(X_{n+1} \mid X_n)] \\
        &= H(\iota, \mu) + \sum_{u \in V_+} \rho_\Q(u)\, H\ab(p^\ast(\cdot \mid u), p(\cdot \mid u)).
    \end{aligned}
    \end{equation}
    The minimum of \eqref{eq:loss_weighted} over $(\mu, p)$ is finite, and it is attained exactly when $\mu = \iota$ and $p(\cdot \mid u) = p^\ast(\cdot \mid u)$ for every $u \in V_+$.
    All minimisers give the same weight to every killed path, which we denote $\P^\ast(\omega)$.
\end{lemma}
\begin{proof}
    We first derive the two lines of \eqref{eq:loss_weighted}, and then read off the minimisers from a rearrangement of it.

    \emph{Decomposition.}
    Taking logarithms,
    \begin{equation*}
        -\log \P(\omega) = -\log \mu(\omega_0) + \sum_{n < T(\omega)} -\log p(\omega_{n+1} \mid \omega_n).
    \end{equation*}
    Taking the expectation under $\Q$, whose initial distribution is $\iota$, gives the first line of \eqref{eq:loss_weighted}:
    \begin{align*}
        \E_\Q[-\log \P]
        &= \E_\Q[-\log \mu(X_0)] + \E_\Q\ab[\sum_{n < T} -\log p(X_{n+1} \mid X_n)] \\
        &= \E_\iota[-\log \mu] + \E_\Q\ab[\sum_{n < T} -\log p(X_{n+1} \mid X_n)] \\
        &= H(\iota, \mu) + \E_\Q\ab[\sum_{n < T} -\log p(X_{n+1} \mid X_n)].
    \end{align*}
    For the second line,
    \begin{align*}
        \E_\Q\ab[\sum_{n < T} -\log p(X_{n+1} \mid X_n)]
        &= \sum_{n \in \N} \sum_{u \in V,\, v \in V_{\partial}} \Q(X_n = u, X_{n+1} = v) \ab(-\log p(v \mid u)) \\
        &= \sum_{u \in V,\, v \in V_{\partial}} \rho_\Q(u, v) \ab(-\log p(v \mid u)) \\
        &= \sum_{u \in V_+} \rho_\Q(u) \sum_{v \in V_{\partial}} p^\ast(v \mid u) \ab(-\log p(v \mid u))
        = \sum_{u \in V_+} \rho_\Q(u)\, H\ab(p^\ast(\cdot \mid u), p(\cdot \mid u)),
    \end{align*}
    where the first equality exchanges the expectation and the sum over steps, by Tonelli's theorem, as all terms are non-negative, and the third drops the terms with $u \notin V_+$, which vanish as $\rho_\Q(u, v) \leq \rho_\Q(u) = 0$.

    \emph{Minimiser.}
    We rewrite \eqref{eq:loss_weighted} so that $\mu$ and $p$ enter only through KL divergences.
    Writing each cross-entropy as an entropy plus a KL divergence, \eqref{eq:loss_weighted} becomes
    \begin{equation}\label{eq:loss_kl}
        \E_\Q[-\log \P] = H(\iota) + \sum_{u \in V_+} \rho_\Q(u)\, H\ab(p^\ast(\cdot \mid u)) + \KL{\iota}{\mu} + \sum_{u \in V_+} \rho_\Q(u) \KL{p^\ast(\cdot \mid u)}{p(\cdot \mid u)}.
    \end{equation}
    The first two terms of \eqref{eq:loss_kl} do not depend on $\mu$ or $p$ and are finite:
    \begin{equation*}
        H(\iota) + \sum_{u \in V_+} \rho_\Q(u)\, H\ab(p^\ast(\cdot \mid u)) \leq \log |V| + \sum_{u \in V_+} \rho_\Q(u) \log(|V| + 1) = \log |V| + \E_\Q[T] \log(|V| + 1) < \infty.
    \end{equation*}
    The inequality uses that entropy on $V$ is at most $\log |V|$, and on $V_{\partial}$ at most $\log(|V| + 1)$.
    The equality follows from \zcref{lem:occupation}(i), since $\rho_\Q$ vanishes outside $V_+$.
    The last two terms of \eqref{eq:loss_kl} are non-negative and vanish exactly when $\mu = \iota$ and $p(\cdot \mid u) = p^\ast(\cdot \mid u)$ for every $u \in V_+$.
    Thus, the minimisers are the pairs $(\iota, p)$ with $p = p^\ast$ on $V_+$, and the minimum is finite.
    Since a chain with kernel $p^\ast$ and initial distribution $\iota$ never leaves $V_+$, it never uses the kernel outside $V_+$, which the conditions leave free.
    Hence, minimising pairs may differ outside $V_+$, but they all give the same weight to every killed path.
\end{proof}

\zcref[S]{lem:decomposition} identifies the minimisers through the weights $\P^\ast$ they give to killed paths.
It remains to show that $\P^\ast$ is a killed random walk with terminal distribution $\tau$.
We do so by showing that it has the same occupation measures as $\Q$.

\begin{lemma}\label{lem:preservation}
    Let $\Q$ be a killed random walk on $G$ with initial distribution $\iota$, terminal distribution $\tau$ and $\E_\Q[T] < \infty$.
    Let $\P^\ast$ be as in \zcref{lem:decomposition}.
    Then the weights $\P^\ast$ define a killed Markov chain on $G$, with initial distribution $\iota$ and kernel $p^\ast$.
    Moreover,
    \begin{gather*}
        \rho_{\P^\ast}(v) = \rho_\Q(v) \qquad \forall v \in V, \\
        \rho_{\P^\ast}(u, v) = \rho_\Q(u, v) \qquad \forall u \in V,\ v \in V_{\partial}.
    \end{gather*}
    Hence the terminal distribution of $\P^\ast$ is $\tau$, and $\E_{\P^\ast}[T] = \E_\Q[T]$.
\end{lemma}
\begin{proof}
    We proceed in four steps.
    We first show that both occupation measures satisfy the same affine equation on $V_+$.
    The occupation measure of $\P^\ast$ is its smallest non-negative solution, which gives the inequality $\rho_\Q \geq \rho_{\P^\ast}$.
    Their difference solves the corresponding homogeneous equation, and, as $\Q$ stops with probability one, it is zero, which gives the equality $\rho_{\P^\ast} = \rho_\Q$.
    Finally, we deduce the consequences: $\P^\ast$ stops with probability one, and its expected length and terminal distribution are those of $\Q$.

    \emph{Affine equation.}
    We write both occupation measures in terms of one matrix $K$, built from $p^\ast$.
    Let $K$ be the sub-stochastic matrix with entries $K(u, v) \coloneqq p^\ast(v \mid u)$ for $u, v \in V_+$, and treat $\iota$, $\rho_\Q$ and $\rho_{\P^\ast}$ as row vectors indexed by $V_+$.
    The chain $\P^\ast$ starts from $\iota$ and never leaves $V_+$, so $\P^\ast(X_n = v) = (\iota K^n)(v)$ for $v \in V_+$.
    Hence, for $v \in V_+$,
    \begin{align*}
        \rho_{\P^\ast}(v)
        &= \sum_{n \in \N} \P^\ast(X_n = v) = \sum_{n \in \N} (\iota K^n)(v) \\
        &= \iota(v) + \sum_{n \in \N} (\iota K^{n+1})(v) = \iota(v) + (\rho_{\P^\ast} K)(v).
    \end{align*}
    For $\Q$, by \zcref{lem:occupation}(iv), for $v \in V_+$,
    \begin{align*}
        \rho_\Q(v)
        &= \Q(X_0 = v) + \sum_{u \in V} \rho_\Q(u, v) = \iota(v) + \sum_{u \in V_+} \rho_\Q(u, v) \\
        &= \iota(v) + \sum_{u \in V_+} \rho_\Q(u)\, p^\ast(v \mid u) = \iota(v) + (\rho_\Q K)(v),
    \end{align*}
    where the second equality drops the terms with $u \notin V_+$, which vanish as $\rho_\Q(u, v) \leq \rho_\Q(u) = 0$.
    In vector form, the two occupation measures therefore satisfy
    \begin{align}
        \rho_{\P^\ast} &= \iota + \rho_{\P^\ast} K, \label{eq:affine_pstar} \\
        \rho_\Q &= \iota + \rho_\Q K. \label{eq:affine_q}
    \end{align}

    \emph{Inequality.}
    We show that $\rho_\Q \geq \rho_{\P^\ast}$.
    Substituting \eqref{eq:affine_q} into itself gives, for every $n$,
    \begin{equation*}
        \rho_\Q = \iota + \rho_\Q K = \iota + \iota K + \rho_\Q K^2 = \dots = \sum_{k < n} \iota K^k + \rho_\Q K^n \geq \sum_{k < n} \iota K^k,
    \end{equation*}
    as $\rho_\Q K^n \geq 0$.
    As $n \to \infty$, the right-hand side tends to $\sum_{k \in \N} \iota K^k = \rho_{\P^\ast}$.

    \emph{Equality.}
    We show that the difference $\delta \coloneqq \rho_\Q - \rho_{\P^\ast}$ is zero.
    By the previous step, $\delta \geq 0$, and it is finite, as $\rho_\Q$ is (\zcref{lem:occupation}).
    By \eqref{eq:affine_q} and \eqref{eq:affine_pstar},
    \begin{equation}\label{eq:delta_fixed}
        \delta = \rho_\Q - \rho_{\P^\ast} = (\iota + \rho_\Q K) - (\iota + \rho_{\P^\ast} K) = (\rho_\Q - \rho_{\P^\ast}) K = \delta K.
    \end{equation}
    Let $S \coloneqq \{u \in V_+ : \delta(u) > 0\}$.
    We show that $\Q$ can neither leave $S$ nor terminate in it, so that $S$ must be empty.
    Using \eqref{eq:delta_fixed},
    \begin{align*}
        \sum_{v \in V_+} \delta(v)
        &= \sum_{v \in V_+} \sum_{u \in V_+} \delta(u) K(u, v) = \sum_{u \in V_+} \delta(u) \sum_{v \in V_+} p^\ast(v \mid u) \\
        &= \sum_{u \in V_+} \delta(u) \ab(1 - p^\ast(\partial \mid u)) = \sum_{u \in V_+} \delta(u) - \sum_{u \in V_+} \delta(u)\, p^\ast(\partial \mid u),
    \end{align*}
    where the third equality uses that $p^\ast(\cdot \mid u)$ puts its mass on $V_+ \cup \{\partial\}$.
    As these sums are finite and $\delta$ vanishes outside $S$,
    \begin{align*}
        0
        &= \sum_{v \in V_+} \delta(v) - \ab(\sum_{u \in V_+} \delta(u) - \sum_{u \in V_+} \delta(u)\, p^\ast(\partial \mid u)) \\
        &= \sum_{u \in V_+} \delta(u)\, p^\ast(\partial \mid u) = \sum_{u \in S} \delta(u)\, p^\ast(\partial \mid u).
    \end{align*}
    Similarly, using \eqref{eq:delta_fixed},
    \begin{equation*}
        0 = \delta(v) = \sum_{u \in V_+} \delta(u) K(u, v) = \sum_{u \in S} \delta(u) K(u, v) \qquad \forall v \in V_+ \setminus S.
    \end{equation*}
    As $\delta > 0$ on $S$ and every term of these two sums is non-negative, every term vanishes:
    \begin{gather*}
        p^\ast(\partial \mid u) = 0 \qquad \forall u \in S, \\
        K(u, v) = 0 \qquad \forall u \in S,\ v \in V_+ \setminus S.
    \end{gather*}
    Consequently, for $u \in S$, $\rho_\Q(u, v) = \rho_\Q(u)\, p^\ast(v \mid u) = 0$ for $v \in (V_+ \setminus S) \cup \{\partial\}$, and $\rho_\Q(u, v) \leq \rho_\Q(v) = 0$ for $v \in V \setminus V_+$ by \zcref{lem:occupation}(iv).
    Thus,
    \begin{equation*}
        \rho_\Q(u, v) = 0 \qquad \forall u \in S,\ v \in (V \setminus S) \cup \{\partial\}.
    \end{equation*}
    That is, once in $S$, $\Q$ neither leaves $S$ nor terminates.
    If $S$ were non-empty, $\Q$ would enter it with positive probability, as $S \subseteq V_+$, and then never reach $\partial$, although every killed path does.
    Therefore, $S = \emptyset$, and $\rho_{\P^\ast} = \rho_\Q$ on $V_+$.
    Outside $V_+$, both vanish, as neither chain visits there, so $\rho_{\P^\ast}(v) = \rho_\Q(v)$ for every $v \in V$.

    \emph{Consequences.}
    We first show that $\P^\ast$ stops with probability one, and then apply \zcref{lem:occupation} to it.
    The paths of $\P^\ast$ that have not stopped after $n$ steps are those with $X_n \in V_+$, so
    \begin{equation*}
        \P^\ast(T > n) = \sum_{v \in V_+} \P^\ast(X_n = v) = \sum_{v \in V_+} (\iota K^n)(v).
    \end{equation*}
    Thus, using \zcref{lem:occupation}(i) for $\Q$,
    \begin{align*}
        \sum_{n \in \N} \P^\ast(T > n)
        &= \sum_{n \in \N} \sum_{v \in V_+} (\iota K^n)(v) = \sum_{v \in V_+} \sum_{n \in \N} (\iota K^n)(v) = \sum_{v \in V_+} \rho_{\P^\ast}(v) \\
        &= \sum_{v \in V_+} \rho_\Q(v) = \E_\Q[T] < \infty.
    \end{align*}
    Therefore, $\P^\ast(T > n) \to 0$ as $n \to \infty$, and $\P^\ast$ stops with probability one.
    Thus, $\P^\ast$ is a killed Markov chain on $G$.
    \zcref[S]{lem:occupation} therefore applies to $\P^\ast$ as well as to $\Q$.
    By \zcref{lem:occupation}(i) for both,
    \begin{equation*}
        \E_{\P^\ast}[T] = \sum_{v \in V} \rho_{\P^\ast}(v) = \sum_{v \in V} \rho_\Q(v) = \E_\Q[T].
    \end{equation*}
    By \zcref{lem:occupation}(v) for $\P^\ast$, for $u \in V_+$ and $v \in V_{\partial}$,
    \begin{equation*}
        \rho_{\P^\ast}(u, v) = \rho_{\P^\ast}(u)\, p^\ast(v \mid u) = \rho_\Q(u)\, p^\ast(v \mid u) = \rho_\Q(u, v),
    \end{equation*}
    and, for $u \notin V_+$, both sides vanish.
    Finally, by \zcref{lem:occupation}(iii) for both,
    \begin{equation*}
        \P^\ast(X_{T-1} = u) = \rho_{\P^\ast}(u, \partial) = \rho_\Q(u, \partial) = \Q(X_{T-1} = u) = \tau(u).
    \end{equation*}
\end{proof}

\begin{proof}[Proof of \zcref{prop:markov_matches_terminal}]
    We prove the three claims in turn: the decomposition of the loss, that $\P^\ast$ is its unique minimiser over $\cM$, and the terminal distribution and expected length of $\P^\ast$.

    \emph{Decomposition.}
    We first write the loss of a killed Markov chain in terms of its kernel.
    Let $\P$ be a killed Markov chain on $G$ with initial distribution $\iota$ and kernel $p$.
    By \zcref{lem:decomposition},
    \begin{align*}
        \cL_\Q(\P)
        &= \E_\Q[-\log \P] = H(\iota, \iota) + \E_\Q\ab[\sum_{n < T} -\log p(X_{n+1} \mid X_n)] \\
        &= H(\iota) + \E_\Q\ab[\sum_{n < T} -\log p(X_{n+1} \mid X_n)].
    \end{align*}

    \emph{Minimiser.}
    We show that $\P^\ast$ is the unique minimiser of $\cL_\Q$ over $\cM$.
    By \zcref{lem:preservation}, $\P^\ast \in \cM$.
    Let $\P \in \cM$ have initial distribution $\mu$ and kernel $p$.
    By \zcref{lem:decomposition},
    \begin{equation*}
        \cL_\Q(\P) = \E_\Q[-\log \P] \geq \E_\Q[-\log \P^\ast] = \cL_\Q(\P^\ast),
    \end{equation*}
    with equality if and only if $\mu = \iota$ and $p(\cdot \mid u) = p^\ast(\cdot \mid u)$ for every $u \in V_+$.
    In that case, by \zcref{lem:decomposition}, $\P(\omega) = \P^\ast(\omega)$ for every killed path $\omega$, that is, $\P = \P^\ast$.
    Therefore, $\P^\ast$ is the unique minimiser of $\cL_\Q$ over $\cM$.
    By \zcref{lem:preservation}, it has initial distribution $\iota$ and kernel $p^\ast$, with
    \begin{equation*}
        p^\ast(v \mid u) = \frac{\rho_\Q(u, v)}{\rho_\Q(u)} = \frac{\sum_{n \in \N} \Q(X_n = u, X_{n+1} = v)}{\sum_{n \in \N} \Q(X_n = u)} \qquad \forall u \in V_+,\ v \in V_{\partial}.
    \end{equation*}

    \emph{Terminal distribution and expected length.}
    Both follow from \zcref{lem:preservation}:
    \begin{gather*}
        \P^\ast(X_{T-1} = u) = \tau(u) \qquad \forall u \in V, \\
        \E_{\P^\ast}[T] = \E_\Q[T].
    \end{gather*}
\end{proof}
When the reference is itself a killed Markov chain, its Markov projection is the reference itself.
\begin{corollary}\label{cor:markov_fixed}
    Let $\Q$ be a killed Markov chain on $G$ with initial distribution $\iota$, kernel $q$ and $\E_\Q[T] < \infty$.
    Then $\P^\ast = \Q$, and $p^\ast(\cdot \mid u) = q(\cdot \mid u)$ for every $u \in V_+$.
\end{corollary}
\begin{proof}
    By the Markov property of $\Q$, $\Q(X_n = u, X_{n+1} = v) = \Q(X_n = u)\, q(v \mid u)$ for $u \in V$ and $v \in V_{\partial}$.
    Thus, for $u \in V_+$ and $v \in V_{\partial}$,
    \begin{equation*}
        p^\ast(v \mid u) = \frac{\sum_{n \in \N} \Q(X_n = u, X_{n+1} = v)}{\sum_{n \in \N} \Q(X_n = u)} = \frac{\sum_{n \in \N} \Q(X_n = u)\, q(v \mid u)}{\sum_{n \in \N} \Q(X_n = u)} = q(v \mid u).
    \end{equation*}
    By \zcref{lem:preservation}, $\rho_{\P^\ast} = \rho_\Q$, which vanishes outside $V_+$, so neither $\P^\ast$ nor $\Q$ visits a vertex outside $V_+$.
    Both have initial distribution $\iota$.
    Therefore, every killed path $\omega$ that stays in $V_+$ satisfies
    \begin{equation*}
        \P^\ast(\omega) = \iota(\omega_0) \prod_{n < T(\omega)} p^\ast(\omega_{n+1} \mid \omega_n) = \iota(\omega_0) \prod_{n < T(\omega)} q(\omega_{n+1} \mid \omega_n) = \Q(\omega),
    \end{equation*}
    and both chains give every other killed path the weight $0$.
\end{proof}

In practice, a kernel may be defined and trained on a larger graph than $G$, and restricted to $G$ only at generation, as we do in the Planar experiment (\zcref{app:exp_graphs}).
Let $G' = (V', E')$ be a directed graph with $V \subseteq V'$ and $E \subseteq E'$, and let $p$ be a kernel on $G'$.
For $v \in V$, we denote by $p(G \mid v)$ the probability that $p(\cdot \mid v)$ puts on the steps of $G_{\partial}$ from $v$,
\begin{equation*}
    p(G \mid v) \coloneqq \sum_{w \,:\, (v, w) \in E_{\partial}} p(w \mid v),
\end{equation*}
and assume that $p(G \mid v) > 0$ for every $v \in V$.
The restriction of $p$ to $G$ is the kernel $p_G$ on $G$ with
\begin{equation*}
    p_G(w \mid v) \coloneqq \frac{p(w \mid v)}{p(G \mid v)} \qquad \forall (v, w) \in E_{\partial}.
\end{equation*}
Drawing a step from $p(\cdot \mid v)$, and redrawing until it lies in $G_{\partial}$, draws from $p_G(\cdot \mid v)$.
\zcref[S]{cor:restriction} shows that restriction never raises the loss, and leaves it unchanged for a kernel that puts all its mass on the steps of $G_{\partial}$ at the vertices of $V_+$.
By \zcref{lem:decomposition}, applied on $G'$, this holds for the kernels on $G'$ that minimise the loss, as they agree with $p^\ast$ on $V_+$.

\begin{corollary}\label{cor:restriction}
    Let $\Q$ be a killed random walk on $G$ with initial distribution $\iota$ and $\E_\Q[T] < \infty$, and define $V_+$ from $\Q$ as above.
    Let $G'$, $p$ and $p_G$ be as above, and, for every killed path $\omega$ on $G$, let
    \begin{gather*}
        \P(\omega) = \iota(\omega_0) \prod_{n < T(\omega)} p(\omega_{n+1} \mid \omega_n), \\
        \P_G(\omega) = \iota(\omega_0) \prod_{n < T(\omega)} p_G(\omega_{n+1} \mid \omega_n).
    \end{gather*}
    Then, in $[0, \infty]$,
    \begin{equation*}
        \E_\Q[-\log \P_G] = \E_\Q[-\log \P] - \sum_{v \in V_+} \rho_\Q(v) \ab(-\log p(G \mid v)) \leq \E_\Q[-\log \P],
    \end{equation*}
    If $\E_\Q[-\log \P] < \infty$, the inequality is an equality if and only if $p(G \mid v) = 1$ for every $v \in V_+$.
\end{corollary}
\begin{proof}
    Restricting divides the probability of each step of $\Q$ from a vertex $v$ by $p(G \mid v) \leq 1$, which lowers its loss by $-\log p(G \mid v) \geq 0$.
    Formally, every step $(v, w)$ of $\Q$ lies in $E_{\partial}$, where
    \begin{equation*}
        -\log p_G(w \mid v) = -\log p(w \mid v) + \log p(G \mid v).
    \end{equation*}
    Moreover,
    \begin{align*}
        \E_\Q\ab[\sum_{n < T} -\log p(G \mid X_n)]
        &= \sum_{n \in \N} \sum_{v \in V} \Q(X_n = v) \ab(-\log p(G \mid v)) = \sum_{v \in V} \rho_\Q(v) \ab(-\log p(G \mid v)) \\
        &= \sum_{v \in V_+} \rho_\Q(v) \ab(-\log p(G \mid v)),
    \end{align*}
    where the first equality exchanges the expectation and the sum over steps, by Tonelli's theorem, as all terms are non-negative.
    This sum is finite, as $\rho_\Q$ is finite by \zcref{lem:occupation} and $p(G \mid v) > 0$.
    Thus, by \zcref{lem:decomposition} with $\mu = \iota$, applied on $G$ to $\P_G$ and on $G'$ to $\P$,
    \begin{align*}
        \E_\Q[-\log \P_G]
        &= H(\iota) + \E_\Q\ab[\sum_{n < T} -\log p_G(X_{n+1} \mid X_n)] \\
        &= H(\iota) + \E_\Q\ab[\sum_{n < T} \ab(-\log p(X_{n+1} \mid X_n) + \log p(G \mid X_n))] \\
        &= H(\iota) + \E_\Q\ab[\sum_{n < T} -\log p(X_{n+1} \mid X_n)] - \E_\Q\ab[\sum_{n < T} -\log p(G \mid X_n)] \\
        &= \E_\Q[-\log \P] - \sum_{v \in V_+} \rho_\Q(v) \ab(-\log p(G \mid v)),
    \end{align*}
    where the third equality holds as the subtracted expectation is finite.
    Every term of the last sum is non-negative, as $p(G \mid v) \leq 1$.
    Therefore,
    \begin{equation*}
        \E_\Q[-\log \P_G] = \E_\Q[-\log \P] - \sum_{v \in V_+} \rho_\Q(v) \ab(-\log p(G \mid v)) \leq \E_\Q[-\log \P].
    \end{equation*}
    Finally, if $\E_\Q[-\log \P] < \infty$, the inequality is an equality if and only if the sum vanishes.
    As its terms are non-negative and $\rho_\Q(v) > 0$ for $v \in V_+$, this holds if and only if $p(G \mid v) = 1$ for every $v \in V_+$.
\end{proof}

\subsection{Minimality of Markov chains}
As in \zcref{ssec:flow_matchin_on_graph}, for an equivalence relation $\sim$ on histories and a graph $G$ on $V$, we denote by $\cC_\sim$ the class of killed random walks on $G$ whose kernels $\P(X_{n+1} \in \cdot \mid X_{0:n})$ agree at any two histories $h \sim h'$.
The pair $(\cL, \cC)$ is sound if, for every graph on $V$ and every reference $\Q$ on it with $\E_\Q[T] < \infty$, $\cL_\Q$ has minimisers over $\cC$, all with terminal distribution $\Q(X_{T-1} \in \cdot)$.
\begin{restate}{prop:markov_minimal}\StmtPropMarkovMinimal
\end{restate}
We prove \zcref{prop:markov_minimal} using a counterexample.
A walk in $\cC_\sim$ takes its steps after two related histories from the same kernel.
If these histories end at different vertices, it cannot stop after one of them without also stopping after the other, at a different vertex.
\zcref[S]{lem:counterexample} uses this to construct a reference on the complete graph such that no walk in $\cC_\sim$ with finite loss has its terminal distribution.
\zcref[S]{cor:counterexample_minimiser} then shows that the same holds for every minimiser of the loss over $\cC_\sim$.

\begin{lemma}\label{lem:counterexample}
    Let $\sim$ be an equivalence relation on histories, and let $h = (v_0, \dots, v_n)$ and $h' = (u_0, \dots, u_m)$ be histories with $h \sim h'$ and $v_n \neq u_m$.
    Let $G = (V, V \times V)$ be the complete directed graph on $V$, with $\cC_\sim$ defined on $G$ as above.
    Let $\Q = \frac12 \delta_{\omega} + \frac12 \delta_{\omega'}$, where $\omega = (v_0, \dots, v_n, \partial)$ and $\omega' = (u_0, \dots, u_m, v_n, \partial)$.
    Then $\Q$ is a killed random walk on $G$ with $\E_\Q[T] < \infty$, and every $\P \in \cC_\sim$ with $\E_\Q[-\log \P] < \infty$ satisfies
    \begin{equation*}
        \P(X_{T-1} = u_m) > 0 = \Q(X_{T-1} = u_m).
    \end{equation*}
\end{lemma}
\begin{proof}
    As $G$ is complete, $\omega$ and $\omega'$ are killed paths on $G$.
    Thus, $\Q$ is a killed random walk on $G$, with
    \begin{gather*}
        \E_\Q[T] = \tfrac12 T(\omega) + \tfrac12 T(\omega') = \tfrac12 (n + 1) + \tfrac12 (m + 2) < \infty, \\
        \Q(X_{T-1} = u_m) = 0.
    \end{gather*}
    A walk in $\cC_\sim$ with finite cross-entropy gives positive probability to both paths of $\Q$.
    Formally, let $\P \in \cC_\sim$ with
    \begin{equation*}
        \E_\Q[-\log \P] = \tfrac12 \ab(-\log \P(\omega)) + \tfrac12 \ab(-\log \P(\omega')) < \infty.
    \end{equation*}
    Thus, $\P(\omega) > 0$ and $\P(\omega') > 0$.

    The walk $\P$ therefore stops after $h$ with positive probability, and, as its kernels at $h$ and $h'$ agree, it also stops after $h'$, at $u_m \neq v_n$, with positive probability.
    Formally,
    \begin{equation*}
        0 < \P(\omega) = \P(X_{0:n} = h,\ X_{n+1} = \partial) = \P(X_{0:n} = h)\, \P(X_{n+1} = \partial \mid X_{0:n} = h),
    \end{equation*}
    and thus $\P(X_{n+1} = \partial \mid X_{0:n} = h) > 0$.
    Similarly,
    \begin{equation*}
        \P(X_{0:m} = h') \geq \P(X_{0:m} = h',\ X_{m+1} = v_n,\ X_{m+2} = \partial) = \P(\omega') > 0.
    \end{equation*}
    As $h \sim h'$, the kernels of $\P$ at $h$ and $h'$ agree:
    \begin{equation*}
        \P(X_{m+1} = \partial \mid X_{0:m} = h') = \P(X_{n+1} = \partial \mid X_{0:n} = h) > 0.
    \end{equation*}
    Therefore,
    \begin{align*}
        \P(X_{T-1} = u_m)
        &\geq \P(X_{0:m} = h',\ X_{m+1} = \partial) = \P(X_{0:m} = h')\, \P(X_{m+1} = \partial \mid X_{0:m} = h') \\
        &> 0 = \Q(X_{T-1} = u_m),
    \end{align*}
    where the inequality holds as $X_{0:m} = h'$ and $X_{m+1} = \partial$ imply $X_{T-1} = X_m = u_m$.
\end{proof}

To apply \zcref{lem:counterexample} to a minimiser, we need it to have finite loss.
This follows by comparing it with the uniform walk on the complete graph, which belongs to every class $\cC_\sim$.

\begin{corollary}\label{cor:counterexample_minimiser}
    Let $\sim$, $h$, $h'$, $G$ and $\Q$ be as in \zcref{lem:counterexample}.
    Then every minimiser $\P$ of $\cL_\Q$ over $\cC_\sim$ satisfies
    \begin{equation*}
        \P(X_{T-1} = u_m) > 0 = \Q(X_{T-1} = u_m).
    \end{equation*}
\end{corollary}
\begin{proof}
    Let $\mathbb{U}$ be the killed Markov chain on $G$ whose initial distribution is uniform on $V$ and whose kernel is uniform on $V_{\partial}$ at every vertex.
    It is killed with probability $1 / (|V| + 1)$ at every step, hence
    \begin{equation*}
        \mathbb{U}(T > n) = \ab(\frac{|V|}{|V| + 1})^n \qquad \forall n \in \N,
    \end{equation*}
    which tends to $0$ as $n \to \infty$.
    Therefore, $\mathbb{U}$ stops with probability one.
    It gives every killed path $\omega$ the weight
    \begin{equation*}
        \mathbb{U}(\omega) = \frac{1}{|V|} \ab(\frac{1}{|V| + 1})^{T(\omega)}.
    \end{equation*}
    Its kernels at all histories are equal, hence $\mathbb{U} \in \cC_\sim$.
    As $\P$ is a minimiser over $\cC_\sim$,
    \begin{equation*}
        \cL_\Q(\P) \leq \cL_\Q(\mathbb{U}) = \E_\Q[-\log \mathbb{U}] = \log |V| + \E_\Q[T] \log(|V| + 1) < \infty.
    \end{equation*}
    Thus, by \zcref{lem:counterexample},
    \begin{equation*}
        \P(X_{T-1} = u_m) > 0 = \Q(X_{T-1} = u_m).
    \end{equation*}
\end{proof}

\begin{proof}[Proof of \zcref{prop:markov_minimal}]
    We proceed in three steps.
    We first show that, if $\sim$ relates two histories that end at different vertices, then $(\cL, \cC_\sim)$ is not sound.
    It follows that, if $(\cL, \cC_\sim)$ is sound, every killed Markov chain belongs to $\cC_\sim$.
    Finally, as $(\cL, \cM)$ is sound and $\cM$ is itself of the form $\cC_\sim$, $\cM$ is the smallest such class.

    \emph{Relating histories with different endpoints yields an unsound class.}
    Let $\sim$ relate histories $h = (v_0, \dots, v_n)$ and $h' = (u_0, \dots, u_m)$ with $v_n \neq u_m$, and let $G$ and $\Q$ be as in \zcref{lem:counterexample}.
    Suppose that $(\cL, \cC_\sim)$ is sound, and let $\P$ be a minimiser of $\cL_\Q$ over $\cC_\sim$.
    By \zcref{cor:counterexample_minimiser},
    \begin{equation*}
        \P(X_{T-1} = u_m) > 0 = \Q(X_{T-1} = u_m),
    \end{equation*}
    which contradicts the soundness of $(\cL, \cC_\sim)$.

    \emph{Markov chains are in every sound class.}
    By the previous step, if $(\cL, \cC_\sim)$ is sound, then $\sim$ relates only histories that end at the same vertex.
    Let $G$ be a graph on $V$, and let $\P$ be a killed Markov chain on $G$ with kernel $p$.
    For histories $h = (v_0, \dots, v_n) \sim h' = (u_0, \dots, u_m)$, we then have $v_n = u_m$, and thus
    \begin{equation*}
        \P(X_{n+1} \in \cdot \mid X_{0:n} = h) = p(\cdot \mid v_n) = p(\cdot \mid u_m) = \P(X_{m+1} \in \cdot \mid X_{0:m} = h').
    \end{equation*}
    Therefore, $\P \in \cC_\sim$, and $\cM \subseteq \cC_\sim$.

    \emph{Markov chains are the minimal sound class.}
    By \zcref{prop:markov_matches_terminal}, for every graph $G$ on $V$ and every reference $\Q$ on $G$, $\cL_\Q$ has a unique minimiser over $\cM$, with terminal distribution $\Q(X_{T-1} \in \cdot)$.
    Thus, $(\cL, \cM)$ is sound.
    Moreover, $\cM = \cC_\sim$ for the relation $\sim$ that relates the histories ending at the same vertex.
    Therefore, by the previous step, $\cM$ is the smallest class of the form $\cC_\sim$ for which $(\cL, \cC_\sim)$ is sound.
\end{proof}

\section{Theoretical results and proofs for \texorpdfstring{\zcref{ssec:path_design}}{Section 3.2}}\label{app:proofs_design}

\subsection{Error accumulation}
\begin{restate}{prop:error_accumulation}\StmtPropErrorAccumulation
\end{restate}
\begin{proof}[Proof of \zcref{prop:error_accumulation}]
    We proceed in four steps.
    We first bound the left-hand side of \eqref{eq:error_bound} by the KL divergence between the laws $\Q$ and $\P$ of whole paths, and write this divergence as an expected sum over steps.
    We then show that this divergence equals $\E_\Q[T]\, \bar\epsilon$, which proves \eqref{eq:error_bound}, taking for granted an exchange of sums and expectations that we justify in the third step.
    Finally, we construct chains for which the bound holds with equality.

    \emph{The terminal divergence is at most the path divergence.}
    The final state $X_{T-1}$ is a function of the path, and the initial distributions of $\Q$ and $\P$ agree.
    Thus, by the data-processing inequality for the KL divergence,
    \begin{align*}
        \KL{\Q(X_{T-1} \in \cdot)}{\P(X_{T-1} \in \cdot)}
        &\leq \KL{\Q}{\P} = \E_\Q\ab[\log \frac{\Q}{\P}] = \E_\Q\ab[\log \frac{\iota(X_0) \prod_{n < T} q(X_{n+1} \mid X_n)}{\iota(X_0) \prod_{n < T} p(X_{n+1} \mid X_n)}] \\
        &= \E_\Q\ab[\sum_{n < T} \log \frac{q(X_{n+1} \mid X_n)}{p(X_{n+1} \mid X_n)}] = \E_\Q\ab[\sum_{n < T} \zeta_n],
    \end{align*}
    where $\iota$ is the common initial distribution and $\zeta_n \coloneqq \log(q(X_{n+1} \mid X_n) / p(X_{n+1} \mid X_n)) \in (-\infty, +\infty]$ for $n < T$.

    \emph{The path divergence is $\E_\Q[T]\, \bar\epsilon$.}
    By the Markov property of $\Q$, on $\{n < T\} = \{X_n \in V\}$,
    \begin{equation*}
        \E_\Q[\zeta_n \mid X_n] = \sum_{w \in V_{\partial}} \Q(X_{n+1} = w \mid X_n) \log \frac{q(w \mid X_n)}{p(w \mid X_n)} = \sum_{w \in V_{\partial}} q(w \mid X_n) \log \frac{q(w \mid X_n)}{p(w \mid X_n)} = \epsilon(X_n).
    \end{equation*}
    Exchanging the sums over steps with the expectations, which we justify in the next step, gives, in $[0, \infty]$,
    \begin{equation}\label{eq:path_kl}
    \begin{aligned}
        \KL{\Q}{\P}
        &= \E_\Q\ab[\sum_{n < T} \zeta_n] = \sum_{n \in \N} \E_\Q\ab[\mathbf{1}[n < T]\, \zeta_n] = \sum_{n \in \N} \E_\Q\ab[\mathbf{1}[n < T]\, \E_\Q[\zeta_n \mid X_n]] \\
        &= \sum_{n \in \N} \E_\Q\ab[\mathbf{1}[n < T]\, \epsilon(X_n)] = \E_\Q\ab[\sum_{n < T} \epsilon(X_n)] = \E_\Q[T]\, \bar\epsilon,
    \end{aligned}
    \end{equation}
    where the third equality uses that $\{n < T\} = \{X_n \in V\}$ is determined by $X_n$.
    Therefore, by the previous step,
    \begin{equation*}
        \KL{\Q(X_{T-1} \in \cdot)}{\P(X_{T-1} \in \cdot)} \leq \KL{\Q}{\P} = \E_\Q[T]\, \bar\epsilon.
    \end{equation*}

    \emph{The exchange of sums and expectations is valid.}
    The terms $\zeta_n$ can be negative, so we show that $\E_\Q[\sum_{n < T} \zeta_n^-] < \infty$, where $\zeta_n^- \coloneqq \max(-\zeta_n, 0)$.

    Let $v \in V$ with $\Q(X_n = v) > 0$, and let $U_v \coloneqq \{w \in V_{\partial} : 0 < q(w \mid v) < p(w \mid v)\}$ be the set of steps from $v$ for which $\zeta_n < 0$.
    By the Markov property of $\Q$,
    \begin{align*}
        \E_\Q[\zeta_n^- \mid X_n = v]
        &= \sum_{w \in V_{\partial}} q(w \mid v) \ab(\log \frac{q(w \mid v)}{p(w \mid v)})^- = \sum_{w \in U_v} q(w \mid v) \log \frac{p(w \mid v)}{q(w \mid v)} \\
        &= \sum_{w \in U_v} p(w \mid v)\, \frac{q(w \mid v)}{p(w \mid v)} \log \frac{p(w \mid v)}{q(w \mid v)} \leq \sum_{w \in U_v} \frac{p(w \mid v)}{e} \leq \frac{1}{e},
    \end{align*}
    where the first inequality uses that $r \log(1/r) \leq 1/e$ for $r \in (0, 1]$.
    Thus, by Tonelli's theorem, as all terms are non-negative,
    \begin{equation*}
        \E_\Q\ab[\sum_{n < T} \zeta_n^-] = \sum_{n \in \N} \E_\Q\ab[\mathbf{1}[n < T]\, \zeta_n^-] = \sum_{n \in \N} \E_\Q\ab[\mathbf{1}[n < T]\, \E_\Q[\zeta_n^- \mid X_n]] \leq \frac{1}{e} \sum_{n \in \N} \Q(n < T) = \frac{\E_\Q[T]}{e} < \infty.
    \end{equation*}
    Thus, by Fubini's theorem for functions with an integrable negative part, the sums and expectations in \eqref{eq:path_kl} may be exchanged, and the conditional expectations $\E_\Q[\zeta_n \mid X_n]$ are well defined.

    \emph{The bound is tight.}
    We construct killed Markov chains $\Q$ and $\P$ such that
    \begin{equation*}
        \KL{\Q(X_{T-1} \in \cdot)}{\P(X_{T-1} \in \cdot)} = \E_\Q[T]\, \bar\epsilon.
    \end{equation*}
    Let $\tau \in \cP(V)$, $n \geq 1$ and $\epsilon > 0$, and let $\delta \coloneqq 1 - e^{-\epsilon}$.
    The chain $\Q$ draws its final state $x \sim \tau$ at the start and then walks to $x$ in $n$ steps, while $\P$ takes the same steps but, at each of them, moves with probability $\delta$ to a sink $s$, a vertex without outgoing edges, where it stops.

    First, we construct an augmented graph $G'$, which adds to $V$, for each $x$ in the support $V_0$ of $\tau$, a path of $n - 1$ new vertices that leads to $x$, and a sink $s$ with an edge into it from every other vertex.
    Formally, let $c^x_k$, for $x \in V_0$ and $1 \leq k < n$, and $s$ be distinct vertices outside $V$, and let $c^x_n \coloneqq x$ for $x \in V_0$.
    Let $G' = (V', E')$ with $V' = V \cup \{c^x_k : x \in V_0,\ 1 \leq k < n\} \cup \{s\}$ and
    \begin{equation*}
        E' = \{(c^x_k, c^x_{k+1}) : x \in V_0,\ 1 \leq k < n\} \cup \{(v, s) : v \in V' \setminus \{s\}\}.
    \end{equation*}
    Next, let $\Q$ be the killed Markov chain on $G'$ with initial distribution $\Q(X_0 = c^x_1) = \tau(x)$ for $x \in V_0$, and kernel
    \begin{align*}
        q(c^x_{k+1} \mid c^x_k) &= 1 && \forall x \in V_0,\ 1 \leq k < n, \\
        q(\partial \mid v) &= 1 && \forall v \in V \cup \{s\}.
    \end{align*}
    Let $\P$ be the killed Markov chain on $G'$ with the same initial distribution and kernel
    \begin{align*}
        p(\cdot \mid v) &= (1 - \delta)\, q(\cdot \mid v) + \delta\, \mathbf{1}[\cdot = s] && \forall v \in V' \setminus \{s\}, \\
        p(\partial \mid s) &= 1.
    \end{align*}
    Both chains stop within $n + 1$ steps.
    The paths of $\Q$ are $\omega^x \coloneqq (c^x_1, \dots, c^x_n, \partial)$ for $x \in V_0$, and
    \begin{align*}
        \Q(\omega^x) &= \tau(x) \prod_{1 \leq k < n} q(c^x_{k+1} \mid c^x_k) \cdot q(\partial \mid x) = \tau(x), \\
        \P(\omega^x) &= \tau(x) \prod_{1 \leq k < n} p(c^x_{k+1} \mid c^x_k) \cdot p(\partial \mid x) = \tau(x)\, (1 - \delta)^{n-1} (1 - \delta) = (1 - \delta)^n\, \tau(x).
    \end{align*}
    Thus, $\Q$ has terminal distribution $\tau$ and $\E_\Q[T] = n$.
    Since $\omega^x$ is the only path of $\P$ that ends at $x$,
    \begin{equation*}
        \KL{\Q(X_{T-1} \in \cdot)}{\P(X_{T-1} \in \cdot)} = \sum_{x \in V_0} \tau(x) \log \frac{\tau(x)}{(1 - \delta)^n\, \tau(x)} = -n \log(1 - \delta) = n \epsilon.
    \end{equation*}
    At every vertex $v \neq s$,
    \begin{equation*}
        \epsilon(v) = \sum_{w \in V'_{\partial}} q(w \mid v) \log \frac{q(w \mid v)}{(1 - \delta)\, q(w \mid v) + \delta\, \mathbf{1}[w = s]} = \sum_{w \in V'_{\partial}} q(w \mid v) \log \frac{q(w \mid v)}{(1 - \delta)\, q(w \mid v)} = -\log(1 - \delta) = \epsilon,
    \end{equation*}
    where the second equality uses that $q(s \mid v) = 0$.
    As $\Q$ never visits $s$,
    \begin{equation*}
        \E_\Q[T]\, \bar\epsilon = \E_\Q\ab[\sum_{m < T} \epsilon(X_m)] = \E_\Q[T]\, \epsilon = n \epsilon = \KL{\Q(X_{T-1} \in \cdot)}{\P(X_{T-1} \in \cdot)}.
    \end{equation*}
\end{proof}

\subsection{Maximum entropy}
We first prove \zcref{prop:max_entropy}, which characterises the uniform-geodesic reference $\Qgeo$.
Then, we show that $\Qgeo$ is the small-noise limit of Schr\"odinger bridges, and hence a killed Markov chain (\zcref{prop:sb_limit}).
Finally, we show that the three geodesic references coincide when the parts of the target can be added in any order (\zcref{lem:any_order}).

\paragraph{The maximum-entropy reference.}
As in \zcref{ssec:path_design}, we let $\Q$ be a killed random walk on $G$ with initial distribution $\iota$ and terminal distribution $\tau$.
We denote its coupling of $\iota$ and $\tau$ by $\pi(a, x) \coloneqq \Q(X_0 = a, X_{T-1} = x)$ and, for $\pi(a, x) > 0$, its conditional laws by $\Q_{a, x} \coloneqq \Q(\cdot \mid X_0 = a, X_{T-1} = x)$, so that
\begin{equation*}
    \Q = \sum_{a, x} \pi(a, x)\, \Q_{a, x}.
\end{equation*}
We denote by $\Pi(\iota, \tau)$ the set of couplings of $\iota$ and $\tau$, and by $\Gamma_{a, x} \subseteq \Omega_G$ the set of geodesics from $a$ to $x$, as killed paths, so that $N(a, x) = |\Gamma_{a, x}|$.
We assume that $\Gamma_{a, x}$ is non-empty for every $a \in \operatorname{supp} \iota$ and $x \in \operatorname{supp} \tau$.
\begin{restate}{prop:max_entropy}\StmtPropMaxEntropy
\end{restate}
\begin{proof}[Proof of \zcref{prop:max_entropy}]
    We proceed in three steps.
    First, we show that the walks minimising $\E_\Q[T]$ are those with conditional laws supported on geodesics and, unless the coupling is given, a coupling in $\Pi_{\mathrm{OT}}(\iota, \tau)$.
    Then, we bound the entropy of such a walk with coupling $\pi$ by $J(\pi) \coloneqq H(\pi) + \sum_{a, x} \pi(a, x) \log N(a, x)$, with equality exactly for conditional laws uniform on the geodesics.
    This proves the proposition for a given coupling.
    Finally, we show that $J$ has a unique maximiser $\pi^{\mathrm{geo}}$ over $\Pi_{\mathrm{OT}}(\iota, \tau)$.
    This proves the proposition when the coupling is not given.

    \emph{Least length selects geodesics and an optimal coupling.}
    A killed path $\omega$ from $a$ to $x$ has $T(\omega) - 1$ edges, so $T(\omega) \geq d(a, x) + 1$, with equality if and only if $\omega \in \Gamma_{a, x}$.
    Thus, for $\Q$ with coupling $\pi$ and conditional laws $\Q_{a, x}$,
    \begin{equation*}
        \E_\Q[T] = \sum_{a, x} \pi(a, x)\, \E_{\Q_{a, x}}[T] \geq \sum_{a, x} \pi(a, x) \ab(d(a, x) + 1) = \sum_{a, x} \pi(a, x)\, d(a, x) + 1 \geq m + 1,
    \end{equation*}
    where $m \coloneqq \min_{\pi' \in \Pi(\iota, \tau)} \sum_{a, x} \pi'(a, x)\, d(a, x)$ is the optimal transport cost.
    The first inequality is an equality if and only if $\Q_{a, x}$ is supported on $\Gamma_{a, x}$ whenever $\pi(a, x) > 0$, and the second if and only if $\pi \in \Pi_{\mathrm{OT}}(\iota, \tau)$.
    Both can hold at once, as $\Gamma_{a, x}$ is non-empty for $a \in \operatorname{supp} \iota$ and $x \in \operatorname{supp} \tau$.
    Therefore, the minimisers of $\E_\Q[T]$ are the $\Q$ with $\pi \in \Pi_{\mathrm{OT}}(\iota, \tau)$ and $\Q_{a, x}$ supported on $\Gamma_{a, x}$ whenever $\pi(a, x) > 0$.
    If a coupling $\pi$ is given, only the first inequality applies, and the minimisers are the $\Q$ with coupling $\pi$ and conditional laws supported on geodesics.

    \emph{Uniform conditional laws maximise the entropy for a given coupling.}
    The pair $(X_0, X_{T-1})$ is a function of the path.
    Thus, by the chain rule for entropy, every minimiser $\Q$ with coupling $\pi$ satisfies
    \begin{equation*}
        H(\Q) = H(\pi) + \sum_{a, x} \pi(a, x)\, H(\Q_{a, x}) \leq H(\pi) + \sum_{a, x} \pi(a, x) \log N(a, x) = J(\pi),
    \end{equation*}
    where the inequality uses that a probability distribution on the $N(a, x)$ elements of $\Gamma_{a, x}$ has entropy at most $\log N(a, x)$, with equality if and only if it is uniform.
    The inequality is therefore an equality if and only if $\Q_{a, x}$ is uniform on $\Gamma_{a, x}$ whenever $\pi(a, x) > 0$.
    Therefore, if a coupling $\pi$ is given, the unique maximiser of $H(\Q)$ among the minimisers of $\E_\Q[T]$ is the law with coupling $\pi$ and conditional laws uniform on the geodesics.

    \emph{The coupling $\pi^{\mathrm{geo}}$ is unique.}
    Every $\pi \in \Pi(\iota, \tau)$ vanishes outside $\operatorname{supp} \iota \times \operatorname{supp} \tau$, on which $N \geq 1$.
    Let $\nu$ be the probability distribution on $\operatorname{supp} \iota \times \operatorname{supp} \tau$ proportional to $N$,
    \begin{equation*}
        \nu(a, x) \coloneqq \frac{N(a, x)}{M}, \qquad M \coloneqq \sum_{a, x} N(a, x),
    \end{equation*}
    where the sums here and below run over $\operatorname{supp} \iota \times \operatorname{supp} \tau$.
    Then, for every $\pi \in \Pi(\iota, \tau)$,
    \begin{equation*}
        J(\pi) = -\sum_{a, x} \pi(a, x) \log \frac{\pi(a, x)}{N(a, x)} = \log M - \sum_{a, x} \pi(a, x) \log \frac{\pi(a, x)}{\nu(a, x)} = \log M - \KL{\pi}{\nu}.
    \end{equation*}
    Thus, $J$ is continuous and strictly concave on $\Pi(\iota, \tau)$.

    The set $\Pi(\iota, \tau)$ is non-empty, convex and compact.
    The set $\Pi_{\mathrm{OT}}(\iota, \tau)$ is the set of minimisers over $\Pi(\iota, \tau)$ of the linear function $\pi \mapsto \sum_{a, x} \pi(a, x)\, d(a, x)$, which is finite on $\operatorname{supp} \iota \times \operatorname{supp} \tau$.
    Hence, $\Pi_{\mathrm{OT}}(\iota, \tau)$ is also non-empty, convex and compact.
    Therefore, $J$ has a unique maximiser over $\Pi_{\mathrm{OT}}(\iota, \tau)$, which we denote by $\pi^{\mathrm{geo}}$.

    By the previous steps, every minimiser $\Q$ of $\E_\Q[T]$, with coupling $\pi \in \Pi_{\mathrm{OT}}(\iota, \tau)$, satisfies
    \begin{equation*}
        H(\Q) \leq J(\pi) \leq J(\pi^{\mathrm{geo}}).
    \end{equation*}
    The first inequality is an equality if and only if $\Q_{a, x}$ is uniform on $\Gamma_{a, x}$ whenever $\pi(a, x) > 0$.
    The second is an equality if and only if $\pi = \pi^{\mathrm{geo}}$, as $\pi^{\mathrm{geo}}$ is the unique maximiser of $J$ over $\Pi_{\mathrm{OT}}(\iota, \tau)$.
    Therefore, the unique maximiser of $H(\Q)$ is $\Qgeo$, with coupling $\pi^{\mathrm{geo}}$ and conditional laws uniform on the geodesics.
\end{proof}

\paragraph{Schr\"odinger bridges and the Markov property.}
For $0 < \beta < 1 / |V|$, let $R_\beta$ be the probability distribution on $\Omega_G$ that weights a killed path by $\beta$ per edge of $G$,
\begin{equation*}
    R_\beta(\omega) \coloneqq \frac{\beta^{T(\omega) - 1}}{Z_\beta} \qquad \forall \omega \in \Omega_G,
\end{equation*}
where
\begin{equation*}
    Z_\beta \coloneqq \sum_{\omega \in \Omega_G} \beta^{T(\omega) - 1} \leq \sum_{k \in \N} |V|^{k+1} \beta^k = \frac{|V|}{1 - |V| \beta} < \infty,
\end{equation*}
as there are at most $|V|^{k+1}$ killed paths with $k$ edges of $G$.
\zcref[S]{prop:sb_limit} shows that the Schr\"odinger bridge \citep{leonard2014survey} with reference $R_\beta$ converges to $\Qgeo$ as $\beta \to 0$.\footnote{\citet{leonard2016lazy} proves an analogous result for continuous-time random walks on graphs whose jump rates tend to zero, with a limit supported on geodesics.}
For probability distributions $\mu_\beta$ and $\mu$ on a countable set $S$, we say that $\mu_\beta \to \mu$ in total variation as $\beta \to 0$ if
\begin{equation*}
    \|\mu_\beta - \mu\|_{\mathrm{TV}} \coloneqq \sum_{s \in S} \lvert \mu_\beta(s) - \mu(s) \rvert \to 0 \qquad \text{as } \beta \to 0.
\end{equation*}
\begin{proposition}\label{prop:sb_limit}
    Let $\iota, \tau \in \cP(V)$.
    For $0 < \beta < 1 / |V|$, let $\Q_\beta$ be the killed random walk on $G$ with initial distribution $\iota$ and terminal distribution $\tau$ that minimises $\KL{\Q}{R_\beta}$, the Schr\"odinger bridge from $\iota$ to $\tau$ with reference $R_\beta$.
    Then $\Q_\beta$ exists, is unique and is a killed Markov chain, and $\Q_\beta \to \Qgeo$ in total variation as $\beta \to 0$.
    Consequently, $\Qgeo$ is a killed Markov chain, and it is its own Markov projection.
\end{proposition}
We prove \zcref{prop:sb_limit} in two steps.
\zcref[S]{lem:bridge_markov} shows that, for a fixed $\beta$, the bridge is a mixture of the conditional distributions of $R_\beta$ given its endpoints, with a coupling of product form, and that this form makes it a killed Markov chain.
\zcref[S]{lem:bridge_limit} shows that, as $\beta \to 0$, these conditional distributions become uniform on the geodesics and the coupling converges to $\pi^{\mathrm{geo}}$.

Both lemmas use the following quantities.
Let $0 < \beta < 1 / |V|$.
For $a, x \in V$ and $k \in \N$, let $W_k(a, x)$ be the number of walks on $G$ with $k$ edges from $a$ to $x$.
Each step of a walk has at most $|V|$ choices, so $W_k(a, x) \leq |V|^k$.
A killed path $\omega$ from $a$ to $x$ is a walk with $T(\omega) - 1$ edges, followed by $\partial$.
Thus, the endpoints of $R_\beta$ have the distribution
\begin{equation*}
    R^e_\beta(a, x) \coloneqq R_\beta(X_0 = a, X_{T-1} = x) = \frac{1}{Z_\beta} \sum_{\omega \,:\, \omega_0 = a,\ \omega_{T-1} = x} \beta^{T(\omega) - 1} = \frac{1}{Z_\beta} \sum_{k \in \N} W_k(a, x)\, \beta^k.
\end{equation*}
For $R^e_\beta(a, x) > 0$, we denote by $R_\beta(\cdot \mid a, x)$ the conditional distribution of $R_\beta$ given these endpoints,
\begin{equation*}
    R_\beta(\omega \mid a, x) \coloneqq R_\beta(\omega \mid X_0 = a, X_{T-1} = x) = \frac{\beta^{T(\omega) - 1}}{Z_\beta\, R^e_\beta(a, x)}\, \mathbf{1}[\omega_0 = a,\ \omega_{T-1} = x] \qquad \forall \omega \in \Omega_G.
\end{equation*}

\begin{lemma}\label{lem:bridge_markov}
    Let $\iota$, $\tau$ and $\Q_\beta$ be as in \zcref{prop:sb_limit}, and let $0 < \beta < 1 / |V|$.
    \begin{enumerate}[label=(\roman*)]
        \item $\KL{\pi}{R^e_\beta}$ has a unique minimiser $\pi_\beta$ over $\Pi(\iota, \tau)$.
        \item $\Q_\beta$ exists, is unique and is given by
        \begin{equation*}
            \Q_\beta = \sum_{a, x} \pi_\beta(a, x)\, R_\beta(\cdot \mid a, x).
        \end{equation*}
        \item There are functions $\alpha, \gamma \colon V \to [0, \infty)$, which vanish outside $\operatorname{supp} \iota$ and $\operatorname{supp} \tau$, respectively, such that
        \begin{equation*}
            \Q_\beta(\omega) = \frac{\alpha(\omega_0)\, \beta^{T(\omega) - 1}\, \gamma(\omega_{T-1})}{Z_\beta} \qquad \forall \omega \in \Omega_G.
        \end{equation*}
        \item $\Q_\beta$ is a killed Markov chain, whose kernel we denote by $q_\beta$.
    \end{enumerate}
\end{lemma}
\begin{proof}
    (i)
    Let $a \in \operatorname{supp} \iota$ and $x \in \operatorname{supp} \tau$.
    The walks with $d(a, x)$ edges from $a$ to $x$ are the geodesics, of which there is at least one, so
    \begin{equation*}
        R^e_\beta(a, x) = \frac{1}{Z_\beta} \sum_{k \in \N} W_k(a, x)\, \beta^k \geq \frac{W_{d(a, x)}(a, x)\, \beta^{d(a, x)}}{Z_\beta} = \frac{N(a, x)\, \beta^{d(a, x)}}{Z_\beta} > 0.
    \end{equation*}
    Every $\pi \in \Pi(\iota, \tau)$ vanishes outside $\operatorname{supp} \iota \times \operatorname{supp} \tau$, so that
    \begin{equation*}
        \KL{\pi}{R^e_\beta} = \sum_{a \in \operatorname{supp} \iota,\ x \in \operatorname{supp} \tau} \pi(a, x) \log \frac{\pi(a, x)}{R^e_\beta(a, x)}.
    \end{equation*}
    As $R^e_\beta > 0$ on $\operatorname{supp} \iota \times \operatorname{supp} \tau$, every term of this sum is finite and continuous in $\pi$.
    Thus, $\pi \mapsto \KL{\pi}{R^e_\beta}$ is finite, continuous and strictly convex on $\Pi(\iota, \tau)$.
    As $\Pi(\iota, \tau)$ is non-empty, convex and compact, $\KL{\pi}{R^e_\beta}$ has a unique minimiser $\pi_\beta$ over it.

    (ii)
    Let $\Q$ be a killed random walk on $G$ with initial distribution $\iota$, terminal distribution $\tau$, coupling $\pi$ and conditional laws $\Q_{a, x}$.
    As $(X_0, X_{T-1})$ is a function of the path, by the chain rule for the KL divergence,
    \begin{equation*}
        \KL{\Q}{R_\beta} = \KL{\pi}{R^e_\beta} + \sum_{a, x} \pi(a, x) \KL{\Q_{a, x}}{R_\beta(\cdot \mid a, x)}.
    \end{equation*}
    The second term is non-negative, and it vanishes if and only if $\Q_{a, x} = R_\beta(\cdot \mid a, x)$ whenever $\pi(a, x) > 0$.
    By (i), the first term is minimised exactly at $\pi = \pi_\beta$.
    Therefore, $\Q_\beta$ exists, is unique and is given by
    \begin{equation*}
        \Q_\beta = \sum_{a, x} \pi_\beta(a, x)\, R_\beta(\cdot \mid a, x).
    \end{equation*}

    (iii)
    By a standard result for entropic optimal transport \citep{peyre2019computational}, since $R^e_\beta > 0$ on $\operatorname{supp} \iota \times \operatorname{supp} \tau$, there exist functions $\alpha, \gamma \colon V \to [0, \infty)$, which vanish outside $\operatorname{supp} \iota$ and $\operatorname{supp} \tau$, respectively, such that
    \begin{equation*}
        \pi_\beta(a, x) = \alpha(a)\, R^e_\beta(a, x)\, \gamma(x) \qquad \forall a, x \in V.
    \end{equation*}
    Thus, by (ii), every killed path $\omega$ from $a \in \operatorname{supp} \iota$ to $x \in \operatorname{supp} \tau$ satisfies
    \begin{equation*}
        \Q_\beta(\omega) = \pi_\beta(a, x)\, R_\beta(\omega \mid a, x) = \pi_\beta(a, x)\, \frac{\beta^{T(\omega) - 1}}{Z_\beta\, R^e_\beta(a, x)} = \frac{\alpha(\omega_0)\, \beta^{T(\omega) - 1}\, \gamma(\omega_{T-1})}{Z_\beta},
    \end{equation*}
    and both sides vanish for the other killed paths.

    (iv)
    Let
    \begin{equation*}
        \eta(v) \coloneqq \sum_{\omega \in \Omega_G \,:\, \omega_0 = v} \beta^{T(\omega) - 1}\, \gamma(\omega_{T-1}) \qquad \forall v \in V.
    \end{equation*}
    Each $\eta(v)$ is finite, as
    \begin{equation*}
        \eta(v) \leq \max_{u \in V} \gamma(u) \sum_{\omega \in \Omega_G} \beta^{T(\omega) - 1} = Z_\beta \max_{u \in V} \gamma(u) < \infty.
    \end{equation*}
    Let $(v_0, \dots, v_n)$ be a path on $G$.
    Then, by (iii),
    \begin{equation}\label{eq:bridge_prefix}
    \begin{aligned}
        \Q_\beta(X_{0:n} = v_{0:n})
        &= \sum_{\omega \in \Omega_G \,:\, \omega_{0:n} = v_{0:n}} \Q_\beta(\omega)
        = \sum_{\omega \in \Omega_G \,:\, \omega_{0:n} = v_{0:n}} \frac{\alpha(v_0)\, \beta^{T(\omega) - 1}\, \gamma(\omega_{T(\omega) - 1})}{Z_\beta} \\
        &= \frac{\alpha(v_0)\, \beta^n}{Z_\beta} \sum_{\omega \in \Omega_G \,:\, \omega_{0:n} = v_{0:n}} \beta^{T(\omega) - n - 1}\, \gamma(\omega_{T(\omega) - 1})
        = \frac{\alpha(v_0)\, \beta^n}{Z_\beta} \sum_{\omega' \in \Omega_G \,:\, \omega'_0 = v_n} \beta^{T(\omega') - 1}\, \gamma(\omega'_{T(\omega') - 1}) \\
        &= \frac{\alpha(v_0)\, \beta^n\, \eta(v_n)}{Z_\beta}.
    \end{aligned}
    \end{equation}
    Moreover, by (iii),
    \begin{equation}\label{eq:bridge_kill}
        \Q_\beta(X_{0:n} = v_{0:n},\ X_{n+1} = \partial) = \Q_\beta\ab((v_0, \dots, v_n, \partial)) = \frac{\alpha(v_0)\, \beta^n\, \gamma(v_n)}{Z_\beta}.
    \end{equation}
    Assume that $\Q_\beta(X_{0:n} = v_{0:n}) > 0$.
    Then, by \eqref{eq:bridge_prefix} and \eqref{eq:bridge_kill},
    \begin{align*}
        \Q_\beta(X_{n+1} = w \mid X_{0:n} = v_{0:n}) &= \frac{\Q_\beta(X_{0:n+1} = (v_{0:n}, w))}{\Q_\beta(X_{0:n} = v_{0:n})} = \frac{\alpha(v_0)\, \beta^{n+1}\, \eta(w) / Z_\beta}{\alpha(v_0)\, \beta^n\, \eta(v_n) / Z_\beta} = \frac{\beta\, \eta(w)}{\eta(v_n)} && \forall w : (v_n, w) \in E, \\
        \Q_\beta(X_{n+1} = \partial \mid X_{0:n} = v_{0:n}) &= \frac{\alpha(v_0)\, \beta^n\, \gamma(v_n) / Z_\beta}{\alpha(v_0)\, \beta^n\, \eta(v_n) / Z_\beta} = \frac{\gamma(v_n)}{\eta(v_n)}.
    \end{align*}
    These depend on $v_n$ alone, so $\Q_\beta$ is a killed Markov chain.
\end{proof}

\begin{lemma}\label{lem:bridge_limit}
    Let $\iota$, $\tau$ and $\pi_\beta$ be as in \zcref{lem:bridge_markov}.
    Then, for $a \in \operatorname{supp} \iota$, $x \in \operatorname{supp} \tau$ and every killed path $\omega$ from $a$ to $x$,
    \begin{equation*}
        R_\beta(\omega \mid a, x) \to \frac{\mathbf{1}[\omega \in \Gamma_{a, x}]}{N(a, x)} \qquad \text{as } \beta \to 0.
    \end{equation*}
    Moreover, $\pi_\beta \to \pi^{\mathrm{geo}}$ pointwise on $V \times V$ as $\beta \to 0$.
\end{lemma}
\begin{proof}
    We proceed in three steps.
    First, we expand $Z_\beta R^e_\beta(a, x)$ in $\beta$.
    Its leading term is $N(a, x)\, \beta^{d(a, x)}$, which comes from the geodesics from $a$ to $x$.
    Then, we use this expansion to show that $R_\beta(\cdot \mid a, x)$ converges to the uniform distribution on these geodesics, which is the first claim.
    Finally, we use it to show that, up to terms that do not depend on $\pi$ or that vanish as $\beta \to 0$, $\KL{\pi}{R^e_\beta}$ is $\log(1/\beta)$ times the transport cost of $\pi$, minus $J(\pi)$.
    As $\beta \to 0$, its minimiser $\pi_\beta$ must therefore approach the optimal transport cost and, among the optimal couplings, maximise $J$, so that $\pi_\beta \to \pi^{\mathrm{geo}}$.

    \emph{The leading term of $Z_\beta R^e_\beta(a, x)$ is $N(a, x)\, \beta^{d(a, x)}$.}
    Let $a \in \operatorname{supp} \iota$ and $x \in \operatorname{supp} \tau$, and let $d \coloneqq d(a, x)$ and $N \coloneqq N(a, x)$.
    Then
    \begin{align*}
        Z_\beta\, R^e_\beta(a, x)
        &= \sum_{k \in \N} W_k(a, x)\, \beta^k = \sum_{k \geq d} W_k(a, x)\, \beta^k = W_d(a, x)\, \beta^d + \sum_{k \geq 1} W_{d+k}(a, x)\, \beta^{d+k} \\
        &= N \beta^d + \sum_{k \geq 1} W_{d+k}(a, x)\, \beta^{d+k} = N \beta^d \ab(1 + c_\beta(a, x)),
    \end{align*}
    where $c_\beta(a, x) \coloneqq \sum_{k \geq 1} W_{d+k}(a, x)\, \beta^k / N$.
    Moreover,
    \begin{equation*}
        0 \leq c_\beta(a, x) = \frac{1}{N} \sum_{k \geq 1} W_{d+k}(a, x)\, \beta^k \leq \sum_{k \geq 1} |V|^{d+k} \beta^k = \frac{|V|^{d+1} \beta}{1 - |V| \beta} \to 0 \qquad \text{as } \beta \to 0.
    \end{equation*}

    \emph{The conditional distributions of $R_\beta$ become uniform on the geodesics.}
    Let $\omega$ be a killed path from $a$ to $x$.
    Then, by the previous step,
    \begin{equation*}
        R_\beta(\omega \mid a, x) = \frac{\beta^{T(\omega) - 1}}{Z_\beta\, R^e_\beta(a, x)} = \frac{\beta^{T(\omega) - 1 - d}}{N \ab(1 + c_\beta(a, x))} \to
        \begin{cases}
            1 / N & \text{if } T(\omega) - 1 = d \\
            0 & \text{if } T(\omega) - 1 > d
        \end{cases}
        = \frac{\mathbf{1}[\omega \in \Gamma_{a, x}]}{N} \qquad \text{as } \beta \to 0.
    \end{equation*}

    \emph{The couplings $\pi_\beta$ converge to $\pi^{\mathrm{geo}}$.}
    Let $J$ and $m$ be as in the proof of \zcref{prop:max_entropy}.
    We first compare the KL divergences of $\pi_\beta$ and $\pi^{\mathrm{geo}}$ to show that $\liminf_{\beta \to 0} J(\pi_\beta) \geq J(\pi^{\mathrm{geo}})$ and that the cost of $\pi_\beta$ tends to $m$.
    For every $\pi \in \Pi(\iota, \tau)$, by the first step,
    \begin{align*}
        \KL{\pi}{R^e_\beta}
        &= \sum_{a, x} \pi(a, x) \log \frac{\pi(a, x)}{R^e_\beta(a, x)}
        = \sum_{a, x} \pi(a, x) \log \frac{Z_\beta\, \pi(a, x)}{N(a, x)\, \beta^{d(a, x)} \ab(1 + c_\beta(a, x))} \\
        &= \sum_{a, x} \pi(a, x) \ab(\log Z_\beta + d(a, x) \log \frac{1}{\beta} + \log \frac{\pi(a, x)}{N(a, x)} - \log\ab(1 + c_\beta(a, x))) \\
        &= \log Z_\beta + \log \frac{1}{\beta} \sum_{a, x} \pi(a, x)\, d(a, x) - J(\pi) - \sum_{a, x} \pi(a, x) \log\ab(1 + c_\beta(a, x)),
    \end{align*}
    where the sums and the maximum here and below run over $\operatorname{supp} \iota \times \operatorname{supp} \tau$.
    As $\pi_\beta$ minimises $\KL{\cdot}{R^e_\beta}$ over $\Pi(\iota, \tau)$ and $\pi^{\mathrm{geo}}$ has cost $m$,
    \begin{align*}
        &\log Z_\beta + \log \frac{1}{\beta} \sum_{a, x} \pi_\beta(a, x)\, d(a, x) - J(\pi_\beta) - \sum_{a, x} \pi_\beta(a, x) \log\ab(1 + c_\beta(a, x)) \\
        &\qquad = \KL{\pi_\beta}{R^e_\beta} \leq \KL{\pi^{\mathrm{geo}}}{R^e_\beta} = \log Z_\beta + \log \frac{1}{\beta}\, m - J(\pi^{\mathrm{geo}}) - \sum_{a, x} \pi^{\mathrm{geo}}(a, x) \log\ab(1 + c_\beta(a, x)).
    \end{align*}
    Let
    \begin{equation*}
        \bar c_\beta \coloneqq \max_{a, x} \log\ab(1 + c_\beta(a, x)) \to 0 \qquad \text{as } \beta \to 0.
    \end{equation*}
    Then,
    \begin{align*}
        0
        &\leq \log \frac{1}{\beta} \ab(\sum_{a, x} \pi_\beta(a, x)\, d(a, x) - m) \\
        &\leq \log \frac{1}{\beta} \ab(\sum_{a, x} \pi_\beta(a, x)\, d(a, x) - m) + \KL{\pi^{\mathrm{geo}}}{R^e_\beta} - \KL{\pi_\beta}{R^e_\beta} \\
        &= J(\pi_\beta) - J(\pi^{\mathrm{geo}}) + \sum_{a, x} \pi_\beta(a, x) \log\ab(1 + c_\beta(a, x)) - \sum_{a, x} \pi^{\mathrm{geo}}(a, x) \log\ab(1 + c_\beta(a, x)) \\
        &\leq J(\pi_\beta) - J(\pi^{\mathrm{geo}}) + \sum_{a, x} \pi_\beta(a, x) \log\ab(1 + c_\beta(a, x)) \\
        &\leq J(\pi_\beta) - J(\pi^{\mathrm{geo}}) + \sum_{a, x} \pi_\beta(a, x)\, \bar c_\beta \\
        &= J(\pi_\beta) - J(\pi^{\mathrm{geo}}) + \bar c_\beta.
    \end{align*}
    Hence,
    \begin{equation}\label{eq:bridge_liminf}
        \liminf_{\beta \to 0} J(\pi_\beta) \geq \liminf_{\beta \to 0} \ab(J(\pi^{\mathrm{geo}}) - \bar c_\beta) = J(\pi^{\mathrm{geo}}).
    \end{equation}
    Moreover, as $\log(1/\beta) > 0$ and $J$ is continuous on the compact set $\Pi(\iota, \tau)$,
    \begin{equation*}
        0 \leq \sum_{a, x} \pi_\beta(a, x)\, d(a, x) - m \leq \frac{J(\pi_\beta) - J(\pi^{\mathrm{geo}}) + \bar c_\beta}{\log(1/\beta)} \leq \frac{\max_{\pi \in \Pi(\iota, \tau)} J(\pi) - J(\pi^{\mathrm{geo}}) + \bar c_\beta}{\log(1/\beta)} \to 0 \qquad \text{as } \beta \to 0.
    \end{equation*}
    Therefore,
    \begin{equation}\label{eq:bridge_cost}
        \lim_{\beta \to 0} \sum_{a, x} \pi_\beta(a, x)\, d(a, x) = m.
    \end{equation}

    It remains to show that \eqref{eq:bridge_liminf} and \eqref{eq:bridge_cost} force $\pi_\beta \to \pi^{\mathrm{geo}}$.
    Let $\beta_k \to 0$.
    As $\Pi(\iota, \tau)$ is compact, there are a subsequence $(\beta_{k_j})_{j \in \N}$ and $\bar\pi \in \Pi(\iota, \tau)$ with $\pi_{\beta_{k_j}} \to \bar\pi$ as $j \to \infty$.
    By \eqref{eq:bridge_liminf},
    \begin{equation*}
        J(\bar\pi) = J\ab(\lim_{j \to \infty} \pi_{\beta_{k_j}}) = \lim_{j \to \infty} J(\pi_{\beta_{k_j}}) \geq \liminf_{\beta \to 0} J(\pi_\beta) \geq J(\pi^{\mathrm{geo}}).
    \end{equation*}
    By \eqref{eq:bridge_cost},
    \begin{equation*}
        \sum_{a, x} \bar\pi(a, x)\, d(a, x) = \sum_{a, x} \lim_{j \to \infty} \pi_{\beta_{k_j}}(a, x)\, d(a, x) = \lim_{j \to \infty} \sum_{a, x} \pi_{\beta_{k_j}}(a, x)\, d(a, x) = m.
    \end{equation*}
    Thus, $\bar\pi \in \Pi_{\mathrm{OT}}(\iota, \tau)$.
    As $\pi^{\mathrm{geo}}$ is the unique maximiser of $J$ over $\Pi_{\mathrm{OT}}(\iota, \tau)$, $\bar\pi = \pi^{\mathrm{geo}}$.
    Therefore, every sequence $\beta_k \to 0$ has a subsequence $(\beta_{k_j})_{j \in \N}$ with $\pi_{\beta_{k_j}} \to \pi^{\mathrm{geo}}$ as $j \to \infty$.
    Hence, $\pi_\beta \to \pi^{\mathrm{geo}}$ pointwise on $V \times V$.
\end{proof}

\begin{proof}[Proof of \zcref{prop:sb_limit}]
    By \zcref{lem:bridge_markov}(ii) and (iv), $\Q_\beta$ exists, is unique and is a killed Markov chain.
    We show the remaining claims in three steps.
    First, we combine \zcref{lem:bridge_markov}(ii) with \zcref{lem:bridge_limit} to show that $\Q_\beta(\omega) \to \Qgeo(\omega)$ for every killed path $\omega$.
    Then, as $\Q_\beta$ and $\Qgeo$ are probability distributions and $\Qgeo$ is supported on finitely many paths, we deduce that $\Q_\beta \to \Qgeo$ in total variation.
    Finally, we pass the Markov property of $\Q_\beta$ to the limit, and deduce from \zcref{cor:markov_fixed} that $\Qgeo$ is its own Markov projection.

    \emph{$\Q_\beta$ converges to $\Qgeo$ pointwise on $\Omega_G$.}
    Let $\omega$ be a killed path, and let $a \coloneqq \omega_0$ and $x \coloneqq \omega_{T(\omega) - 1}$.
    If $a \notin \operatorname{supp} \iota$ or $x \notin \operatorname{supp} \tau$, then $\Q_\beta(\omega) = 0 = \Qgeo(\omega)$, as $\pi_\beta$ and $\pi^{\mathrm{geo}}$ vanish at $(a, x)$.
    Otherwise, by \zcref{lem:bridge_markov}(ii) and \zcref{lem:bridge_limit},
    \begin{equation*}
        \Q_\beta(\omega) = \pi_\beta(a, x)\, R_\beta(\omega \mid a, x) \to \pi^{\mathrm{geo}}(a, x)\, \frac{\mathbf{1}[\omega \in \Gamma_{a, x}]}{N(a, x)} = \Qgeo(\omega) \qquad \text{as } \beta \to 0.
    \end{equation*}

    \emph{$\Q_\beta$ converges to $\Qgeo$ in total variation.}
    The support of $\Qgeo$ is contained in the finite set $\bigcup_{a, x} \Gamma_{a, x}$.
    Thus, as $|t| = t + 2 \max(-t, 0)$ for $t \in \R$,
    \begin{align*}
        \|\Q_\beta - \Qgeo\|_{\mathrm{TV}}
        &= \sum_{\omega \in \Omega_G} \lvert \Q_\beta(\omega) - \Qgeo(\omega) \rvert = \sum_{\omega \in \Omega_G} \ab(\Q_\beta(\omega) - \Qgeo(\omega)) + 2 \sum_{\omega \in \Omega_G} \max\ab(\Qgeo(\omega) - \Q_\beta(\omega), 0) \\
        &= (1 - 1) + 2 \sum_{\omega \in \operatorname{supp} \Qgeo} \max\ab(\Qgeo(\omega) - \Q_\beta(\omega), 0) \to 0 \qquad \text{as } \beta \to 0,
    \end{align*}
    where the limit holds by the previous step, as the last sum is finite.

    \emph{$\Qgeo$ is a killed Markov chain and its own Markov projection.}
    For every $A \subseteq \Omega_G$,
    \begin{equation}\label{eq:bridge_tv_event}
        \lvert \Q_\beta(A) - \Qgeo(A) \rvert = \left\lvert \sum_{\omega \in A} \ab(\Q_\beta(\omega) - \Qgeo(\omega)) \right\rvert \leq \sum_{\omega \in A} \lvert \Q_\beta(\omega) - \Qgeo(\omega) \rvert \leq \|\Q_\beta - \Qgeo\|_{\mathrm{TV}} \to 0 \qquad \text{as } \beta \to 0.
    \end{equation}
    Let $v_{0:n}$ satisfy $\Qgeo(X_{0:n} = v_{0:n}) > 0$, and let $w \in V_{\partial}$.
    By \eqref{eq:bridge_tv_event}, $\Q_\beta(X_{0:n} = v_{0:n}) \to \Qgeo(X_{0:n} = v_{0:n}) > 0$, so $\Q_\beta(X_{0:n} = v_{0:n}) > 0$ for all small enough $\beta$.
    Thus, by \eqref{eq:bridge_tv_event} and \zcref{lem:bridge_markov}(iv),
    \begin{align*}
        \Qgeo(X_{n+1} = w \mid X_{0:n} = v_{0:n})
        &= \frac{\Qgeo(X_{0:n} = v_{0:n},\ X_{n+1} = w)}{\Qgeo(X_{0:n} = v_{0:n})}
        = \lim_{\beta \to 0} \frac{\Q_\beta(X_{0:n} = v_{0:n},\ X_{n+1} = w)}{\Q_\beta(X_{0:n} = v_{0:n})} \\
        &= \lim_{\beta \to 0} \Q_\beta(X_{n+1} = w \mid X_{0:n} = v_{0:n})
        = \lim_{\beta \to 0} q_\beta(w \mid v_n).
    \end{align*}
    This depends on $v_n$ alone, so $\Qgeo$ is a killed Markov chain.
    Every path of $\Qgeo$ is a geodesic, which visits each vertex at most once, so $T \leq |V|$ under $\Qgeo$ and
    \begin{equation*}
        \E_{\Qgeo}[T] \leq |V| < \infty.
    \end{equation*}
    Therefore, by \zcref{cor:markov_fixed}, $\Qgeo$ is its own Markov projection.
\end{proof}

\paragraph{When the geodesic references coincide.}
Let $a, x \in V$ with $d \coloneqq d(a, x) < \infty$, and let $V_{a, x}$ be the set of vertices on the geodesics from $a$ to $x$.
For $v \in V_{a, x}$, the steps out of $v$ that stay on a geodesic to $x$, and the steps into $v$ that stay on a geodesic from $a$, are
\begin{gather*}
    F_{a, x}(v) \coloneqq \{w \in V : (v, w) \in E,\ d(w, x) = d(v, x) - 1\}, \\
    B_{a, x}(v) \coloneqq \{u \in V : (u, v) \in E,\ d(a, u) = d(a, v) - 1\}.
\end{gather*}
As $d(a, v) + d(v, x) = d$, these are the vertices that follow $v$, and those that precede $v$, on some geodesic from $a$ to $x$.
The forward local conditional law starts at $a$ and draws each step out of $v$ uniformly from $F_{a, x}(v)$.
Thus, it gives a geodesic $\omega$ from $a$ to $x$ the probability
\begin{equation*}
    \Qfwd_{a, x}(\omega) = \prod_{n < d} \frac{1}{|F_{a, x}(\omega_n)|}.
\end{equation*}
The backward local conditional law starts at $x$ and draws each step into $v$ uniformly from $B_{a, x}(v)$.
Thus, it gives $\omega$ the probability
\begin{equation*}
    \Qbwd_{a, x}(\omega) = \prod_{1 \leq n \leq d} \frac{1}{|B_{a, x}(\omega_n)|}.
\end{equation*}
\zcref[S]{ssec:path_design} states that the three geodesic references coincide when the parts of $x$ can be added in any order.
\zcref[S]{lem:any_order} makes this precise.
\begin{lemma}\label{lem:any_order}
    Let $a$, $x$, $d$ and $V_{a, x}$ be as above.
    Suppose that $S$ is a set with $d$ elements and $A$ is a bijection from $V_{a, x}$ to the subsets of $S$, with $A(a) = \emptyset$ and $A(x) = S$, such that
    \begin{equation}\label{eq:any_order_assumption}
        (v, w) \in E \iff A(w) = A(v) \cup \{s\} \text{ for some } s \in S \setminus A(v) \qquad \forall v, w \in V_{a, x}.
    \end{equation}
    Then $N(a, x) = d!$, and $\Qfwd_{a, x} = \Qbwd_{a, x} = \Qgeo_{a, x}$.
\end{lemma}
\begin{proof}
    We first show a bijective correspondence between the geodesics from $a$ to $x$ and the orders of $S$, and therefore that there are $d!$ geodesics.
    Then, we show that the local conditional laws give each geodesic the probability $1 / d!$.

    \emph{The geodesics from $a$ to $x$ are the $d!$ orders of $S$.}
    Let $\omega \in \Gamma_{a, x}$.
    Then, by \eqref{eq:any_order_assumption}, for every $k < d$,
    \begin{equation*}
        (\omega_k, \omega_{k+1}) \in E \implies A(\omega_{k+1}) = A(\omega_k) \cup \{\sigma_k\} \text{ for a unique } \sigma_k \notin A(\omega_k).
    \end{equation*}
    As $A(\omega_0) = A(a) = \emptyset$,
    \begin{equation}\label{eq:any_order_vertices}
        A(\omega_k) = \{\sigma_0, \dots, \sigma_{k-1}\} \qquad \forall k \leq d.
    \end{equation}
    Thus, $\sigma_0, \dots, \sigma_{d-1}$ are distinct, and, as $A(\omega_d) = A(x) = S$, $(\sigma_0, \dots, \sigma_{d-1})$ is an order of $S$.
    Therefore, every $\omega \in \Gamma_{a, x}$ determines a unique order of $S$ through \eqref{eq:any_order_vertices}.

    Conversely, let $(\sigma_0, \dots, \sigma_{d-1})$ be an order of $S$, and let $\omega_k \coloneqq A^{-1}(\{\sigma_0, \dots, \sigma_{k-1}\})$ for $k \leq d$.
    The vertices $\omega_0, \dots, \omega_d$ are distinct, as $A$ is a bijection.
    Moreover, by \eqref{eq:any_order_assumption}, for every $k < d$,
    \begin{equation*}
        A(\omega_{k+1}) = A(\omega_k) \cup \{\sigma_k\},\ \sigma_k \notin A(\omega_k) \implies (\omega_k, \omega_{k+1}) \in E.
    \end{equation*}
    Thus, $\omega \coloneqq (\omega_0, \dots, \omega_d, \partial)$ is a killed path from $\omega_0 = A^{-1}(\emptyset) = a$ to $\omega_d = A^{-1}(S) = x$.
    As it has $d$ edges, $\omega \in \Gamma_{a, x}$.
    Therefore, every order of $S$ determines a unique $\omega \in \Gamma_{a, x}$ through \eqref{eq:any_order_vertices}.

    Consequently, there is a bijective correspondence between $\Gamma_{a, x}$ and the $d!$ orders of $S$.
    In particular,
    \begin{equation*}
        N(a, x) = |\Gamma_{a, x}| = d!,
    \end{equation*}
    so $\Qgeo_{a, x}$ gives each geodesic the probability $1 / d!$.

    \emph{$\Qfwd_{a, x}$ and $\Qbwd_{a, x}$ give each geodesic the probability $1 / d!$.}
    Let $\omega \in \Gamma_{a, x}$, and let $k < d$.
    Let $\omega' \in \Gamma_{a, x}$ correspond to an order of $S$, denoted $\sigma'$, through \eqref{eq:any_order_vertices}.
    As $A$ is a bijection, by \eqref{eq:any_order_vertices},
    \begin{equation}\label{eq:any_order_prefix}
        \omega'_j = \omega_j \iff A(\omega'_j) = A(\omega_j) \iff \{\sigma'_0, \dots, \sigma'_{j-1}\} = A(\omega_j) \qquad \forall j \leq d.
    \end{equation}
    Thus,
    \begin{align*}
        F_{a, x}(\omega_k)
        &= \{\omega'_{k+1} : \omega' \in \Gamma_{a, x},\ \omega'_k = \omega_k\} \\
        &= \{A^{-1}(\{\sigma'_0, \dots, \sigma'_{k-1}\} \cup \{\sigma'_k\}) : \sigma' \text{ is an order of } S \text{ with } \{\sigma'_0, \dots, \sigma'_{k-1}\} = A(\omega_k)\} \\
        &= \{A^{-1}(A(\omega_k) \cup \{s\}) : s \in S \setminus A(\omega_k)\}.
    \end{align*}
    Therefore, as $A$ is a bijection,
    \begin{equation*}
        |F_{a, x}(\omega_k)| = \left|\{A^{-1}(A(\omega_k) \cup \{s\}) : s \in S \setminus A(\omega_k)\}\right| = |S \setminus A(\omega_k)| = d - k.
    \end{equation*}
    Similarly,
    \begin{align*}
        B_{a, x}(\omega_{k+1})
        &= \{\omega'_k : \omega' \in \Gamma_{a, x},\ \omega'_{k+1} = \omega_{k+1}\} \\
        &= \{A^{-1}(\{\sigma'_0, \dots, \sigma'_k\} \setminus \{\sigma'_k\}) : \sigma' \text{ is an order of } S \text{ with } \{\sigma'_0, \dots, \sigma'_k\} = A(\omega_{k+1})\} \\
        &= \{A^{-1}(A(\omega_{k+1}) \setminus \{s\}) : s \in A(\omega_{k+1})\}.
    \end{align*}
    Therefore, as $A$ is a bijection,
    \begin{equation*}
        |B_{a, x}(\omega_{k+1})| = \left|\{A^{-1}(A(\omega_{k+1}) \setminus \{s\}) : s \in A(\omega_{k+1})\}\right| = |A(\omega_{k+1})| = k + 1.
    \end{equation*}
    Thus,
    \begin{equation*}
        \Qfwd_{a, x}(\omega) = \prod_{k < d} \frac{1}{|F_{a, x}(\omega_k)|} = \prod_{k < d} \frac{1}{d - k} = \frac{1}{d!},
    \end{equation*}
    and
    \begin{equation*}
        \Qbwd_{a, x}(\omega) = \prod_{1 \leq n \leq d} \frac{1}{|B_{a, x}(\omega_n)|} = \prod_{k < d} \frac{1}{|B_{a, x}(\omega_{k+1})|} = \prod_{k < d} \frac{1}{k + 1} = \frac{1}{d!}.
    \end{equation*}
    As $\Qfwd_{a, x}$, $\Qbwd_{a, x}$ and $\Qgeo_{a, x}$ all give each geodesic the probability $1 / d!$, they are equal to each other.
\end{proof}

\subsection{Soft targets}\label{app:soft_targets}
As in \zcref{ssec:flow_matchin_on_graph}, let $\Q$ be a reference on $G$, with initial distribution $\iota$ and $\E_\Q[T] < \infty$.
We first prove \zcref{lem:soft_targets}, which writes the loss in terms of soft targets.
Then, we show that soft targets lower the variance of the gradient estimator of \zcref{fig:kill_matching}, which draws one transition from a path drawn in proportion to its length (\zcref{lem:soft_variance}).
Finally, we consider two estimators that draw paths from $\Q$ itself.
The variance reduction result carries over to one that weights a single transition by the path length (\zcref{lem:other_estimators}), but not to one that sums over the whole path (\zcref{rem:whole_path}).
\begin{restate}{lem:soft_targets}\StmtLemSoftTargets
\end{restate}
The proof is analogous to that of \zcref{lem:decomposition}, with the pairs $(X_n, Z_n)$ in place of the vertices $X_n$.
\begin{proof}[Proof of \zcref{lem:soft_targets}]
    Below, $v$ ranges over $V$, $z$ over the values of $Z$ and $w$ over $V_{\partial}$.
    The values of $Z$ are countably many, as $Z_n$ is a function of a path in the countable set $\Omega_G$ and of $n \in \N$.
    Let
    \begin{gather*}
        \rho_\Q(v, z) \coloneqq \sum_{n \in \N} \Q(X_n = v, Z_n = z), \\
        \rho_\Q(v, z, w) \coloneqq \sum_{n \in \N} \Q(X_n = v, Z_n = z, X_{n+1} = w),
    \end{gather*}
    so that $Y(w \mid v, z) = \rho_\Q(v, z, w) / \rho_\Q(v, z)$ whenever $\rho_\Q(v, z) > 0$.
    Then
    \begin{align*}
        \E_\Q\ab[\sum_{n < T} -\log p(X_{n+1} \mid X_n)]
        &= \sum_{n \in \N} \sum_{v, w} \Q(X_n = v, X_{n+1} = w) \ab(-\log p(w \mid v)) \\
        &= \sum_{n \in \N} \sum_{v, z, w} \Q(X_n = v, Z_n = z, X_{n+1} = w) \ab(-\log p(w \mid v)) \\
        &= \sum_{v, z, w} \rho_\Q(v, z, w) \ab(-\log p(w \mid v)) \\
        &= \sum_{(v, z) \,:\, \rho_\Q(v, z) > 0} \sum_{w} \rho_\Q(v, z, w) \ab(-\log p(w \mid v)) \\
        &= \sum_{(v, z) \,:\, \rho_\Q(v, z) > 0} \rho_\Q(v, z) \sum_{w} Y(w \mid v, z) \ab(-\log p(w \mid v)) \\
        &= \sum_{(v, z) \,:\, \rho_\Q(v, z) > 0} \rho_\Q(v, z)\, H\ab(Y(\cdot \mid v, z), p(\cdot \mid v)) \\
        &= \sum_{n \in \N} \sum_{(v, z) \,:\, \rho_\Q(v, z) > 0} \Q(X_n = v, Z_n = z)\, H\ab(Y(\cdot \mid v, z), p(\cdot \mid v)) \\
        &= \E_\Q\ab[\sum_{n < T} H\ab(Y(\cdot \mid X_n, Z_n), p(\cdot \mid X_n))].
    \end{align*}
    The first, third, seventh and last equalities exchange expectations and sums by Tonelli's theorem, as all terms are non-negative, and the fourth drops the pairs with $\rho_\Q(v, z) = 0$, for which $\rho_\Q(v, z, w) \leq \rho_\Q(v, z) = 0$.
    Therefore, by \zcref{prop:markov_matches_terminal},
    \begin{equation*}
        \cL_\Q(\P) = H(\iota) + \E_\Q\ab[\sum_{n < T} -\log p(X_{n+1} \mid X_n)] = H(\iota) + \E_\Q\ab[\sum_{n < T} H\ab(Y(\cdot \mid X_n, Z_n), p(\cdot \mid X_n))].
    \end{equation*}
\end{proof}

\paragraph{Variance reduction.}
For the variance of gradient estimates, we use the distribution $\mathbb{S}$ of \zcref{ssec:flow_matchin_on_graph} on $\Omega_G \times \N$,
\begin{equation*}
    \mathbb{S}(\omega, n) \coloneqq \frac{\Q(\omega)\, \mathbf{1}[n < T(\omega)]}{\E_\Q[T]},
\end{equation*}
which draws a path from $\Q$ reweighted by its length, and a step $N$ uniformly from its $T$ steps.
For a function $Z$ of the path and the step, we denote by $Y_Z$ the soft target of \zcref{lem:soft_targets} for $Z$.
The following lemma collects the facts about $\mathbb{S}$ that the proofs below use.
\begin{lemma}\label{lem:step_measure}
    Let $\mathbb{S}$ be as above.
    \begin{enumerate}[label=(\roman*)]
        \item For every non-negative or $\mathbb{S}$-integrable function $h$ of the path and the step,
        \begin{equation}\label{eq:step_measure}
            \E_{\mathbb{S}}[h] = \frac{1}{\E_\Q[T]}\, \E_\Q\ab[\sum_{n < T} h(\cdot, n)].
        \end{equation}
        \item For every function $Z$ of the path and the step, every pair $(v, z)$ that $\Q$ visits and every $w \in V_{\partial}$,
        \begin{equation*}
            \mathbb{S}(X_{N+1} = w \mid X_N = v, Z_N = z) = Y_Z(w \mid v, z).
        \end{equation*}
        \item For functions $Z$ and $Z'$ of the path and the step with $Z_n = \phi(Z'_n)$ for every $n \in \N$, for some function $\phi$,
        \begin{equation*}
            \E_{\mathbb{S}}\ab[Y_{Z'}(\cdot \mid X_N, Z'_N) \mid X_N, Z_N] = Y_Z(\cdot \mid X_N, Z_N).
        \end{equation*}
    \end{enumerate}
\end{lemma}
\begin{proof}
    (i)
    \begin{equation*}
        \E_{\mathbb{S}}[h] = \sum_{\omega \in \Omega_G} \sum_{n \in \N} \frac{\Q(\omega)\, \mathbf{1}[n < T(\omega)]}{\E_\Q[T]}\, h(\omega, n) = \frac{1}{\E_\Q[T]} \sum_{\omega \in \Omega_G} \Q(\omega) \sum_{n < T(\omega)} h(\omega, n) = \frac{1}{\E_\Q[T]}\, \E_\Q\ab[\sum_{n < T} h(\cdot, n)].
    \end{equation*}

    (ii)
    \begin{align*}
        \mathbb{S}(X_{N+1} = w \mid X_N = v, Z_N = z)
        &= \frac{\mathbb{S}(X_N = v, Z_N = z, X_{N+1} = w)}{\mathbb{S}(X_N = v, Z_N = z)}
        = \frac{\E_{\mathbb{S}}\ab[\mathbf{1}[X_N = v, Z_N = z, X_{N+1} = w]]}{\E_{\mathbb{S}}\ab[\mathbf{1}[X_N = v, Z_N = z]]} \\
        &= \frac{\E_\Q\ab[\sum_{n < T} \mathbf{1}[X_n = v, Z_n = z, X_{n+1} = w]] / \E_\Q[T]}{\E_\Q\ab[\sum_{n < T} \mathbf{1}[X_n = v, Z_n = z]] / \E_\Q[T]} \\
        &= \frac{\E_\Q\ab[\sum_{n < T} \mathbf{1}[X_n = v, Z_n = z, X_{n+1} = w]]}{\E_\Q\ab[\sum_{n < T} \mathbf{1}[X_n = v, Z_n = z]]} \\
        &= \frac{\E_\Q\ab[\sum_{n \in \N} \mathbf{1}[X_n = v, Z_n = z, X_{n+1} = w]]}{\E_\Q\ab[\sum_{n \in \N} \mathbf{1}[X_n = v, Z_n = z]]} \\
        &= \frac{\sum_{n \in \N} \Q(X_n = v, Z_n = z, X_{n+1} = w)}{\sum_{n \in \N} \Q(X_n = v, Z_n = z)}
        = Y_Z(w \mid v, z),
    \end{align*}
    where the third equality is (i), and the fifth uses that $X_n = v \in V$ implies $n < T$.

    (iii)
    By (ii) for $Z'$ and $Z$, and by the tower property under $\mathbb{S}$,
    \begin{equation*}
        \E_{\mathbb{S}}\ab[Y_{Z'}(\cdot \mid X_N, Z'_N) \mid X_N, Z_N] = \E_{\mathbb{S}}\ab[\mathbb{S}(X_{N+1} \in \cdot \mid X_N, Z'_N) \mid X_N, Z_N] = \mathbb{S}(X_{N+1} \in \cdot \mid X_N, Z_N) = Y_Z(\cdot \mid X_N, Z_N).
    \end{equation*}
\end{proof}

Let $\P_\theta$ be the killed Markov chain with initial distribution $\iota$ and kernel $p_\theta$, and, for a probability distribution $y$ on $V_{\partial}$ and $v \in V$, let
\begin{equation*}
    g_\theta(y, v) \coloneqq \nabla_\theta H\ab(y, p_\theta(\cdot \mid v)) = -\sum_{w \in V_{\partial}} y(w)\, \nabla_\theta \log p_\theta(w \mid v),
\end{equation*}
which is linear in $y$.
The \emph{single-transition} estimator with information $Z$ draws $(\omega, N) \sim \mathbb{S}$ and returns
\begin{equation*}
    \hat G_Z \coloneqq \E_\Q[T]\, g_\theta\ab(Y_Z(\cdot \mid X_N, Z_N), X_N).
\end{equation*}
For $Z_n = (X_{0:T}, n)$, the whole path and the step, the soft target is the \emph{hard target} $\delta_{X_{n+1}}$, the next vertex itself, and we denote the estimator by $\hat G_{\mathrm{hard}}$.
We compare estimators through their covariance matrices.
For symmetric matrices $A$ and $B$, we write $A \succeq B$ if $A - B$ is positive semi-definite, that is, if $u^\top (A - B)\, u \geq 0$ for every vector $u$.
As $u^\top (\Cov G)\, u = \Var(u^\top G)$ for a random vector $G$, $\Cov G' \succeq \Cov G$ means that $G'$ has at least the variance of $G$ along every direction $u$.
\zcref[S]{lem:total_covariance} shows that taking the conditional expectation of a random vector cannot increase its covariance in the sense of $\succeq$.
\begin{lemma}\label{lem:total_covariance}
    Let $G'$ be a random vector with finite second moments, let $W$ be a random variable, and let $G \coloneqq \E[G' \mid W]$.
    Then
    \begin{equation*}
        \Cov G' - \Cov G = \E\ab[(G' - G)(G' - G)^\top] \succeq 0.
    \end{equation*}
\end{lemma}
\begin{proof}
    Let $D \coloneqq G' - G$.
    By the law of total covariance,
    \begin{align*}
        \Cov G'
        &= \E\ab[\Cov(G' \mid W)] + \Cov\ab(\E[G' \mid W]) \\
        &= \E\ab[\E\ab[\ab(G' - \E[G' \mid W]) \ab(G' - \E[G' \mid W])^\top \mid W]] + \Cov\ab(\E[G' \mid W]) \\
        &= \E\ab[\E\ab[D D^\top \mid W]] + \Cov G \\
        &= \E\ab[D D^\top] + \Cov G.
    \end{align*}
    Moreover, $u^\top \E[D D^\top]\, u = \E[(u^\top D)^2] \geq 0$ for every vector $u$.
    Therefore,
    \begin{equation*}
        \Cov G' - \Cov G = \E\ab[(G' - G)(G' - G)^\top] \succeq 0.
    \end{equation*}
\end{proof}

\begin{lemma}\label{lem:soft_variance}
    Assume that $\E_\Q[\sum_{n < T} \|g_\theta(\delta_{X_{n+1}}, X_n)\|^2] < \infty$, and that $\nabla_\theta$ and $\E_\Q$ may be exchanged in $\nabla_\theta \E_\Q[\sum_{n < T} -\log p_\theta(X_{n+1} \mid X_n)]$.
    Let $Z$ and $Z'$ be functions of the path and the step with $Z_n = \phi(Z'_n)$ for every $n \in \N$, for some function $\phi$.
    Then the following hold.
    \begin{enumerate}[label=(\roman*)]
        \item $\hat G_Z = \E_{\mathbb{S}}[\hat G_{Z'} \mid X_N, Z_N]$.
        \item $\hat G_Z$ and $\hat G_{Z'}$ are unbiased estimates of $\nabla_\theta \cL_\Q(\P_\theta)$ under $\mathbb{S}$.
        \item $\Cov_{\mathbb{S}} \hat G_{Z'} - \Cov_{\mathbb{S}} \hat G_Z = \E_{\mathbb{S}}\ab[(\hat G_{Z'} - \hat G_Z)(\hat G_{Z'} - \hat G_Z)^\top] \succeq 0$.
    \end{enumerate}
\end{lemma}
\begin{proof}
    We first show that $\hat G_{\mathrm{hard}}$ has a finite second moment, which we use in (i), (ii) and (iii).
    By \zcref{lem:step_measure}(i) and the assumption,
    \begin{equation}\label{eq:hard_second_moment}
        \E_{\mathbb{S}}\|\hat G_{\mathrm{hard}}\|^2 = \E_\Q[T]^2\, \E_{\mathbb{S}}\|g_\theta(\delta_{X_{N+1}}, X_N)\|^2 = \E_\Q[T]\, \E_\Q\ab[\sum_{n < T} \|g_\theta(\delta_{X_{n+1}}, X_n)\|^2] < \infty.
    \end{equation}

    (i)
    By the definition of $g_\theta$,
    \begin{equation*}
        \hat G_{Z'} = -\E_\Q[T] \sum_{w \in V_{\partial}} Y_{Z'}(w \mid X_N, Z'_N)\, \nabla_\theta \log p_\theta(w \mid X_N).
    \end{equation*}
    Each term of this sum is integrable, as
    \begin{align*}
        \E_{\mathbb{S}}\left\|Y_{Z'}(w \mid X_N, Z'_N)\, \nabla_\theta \log p_\theta(w \mid X_N)\right\|
        &= \E_{\mathbb{S}}\ab[Y_{Z'}(w \mid X_N, Z'_N)\, \|\nabla_\theta \log p_\theta(w \mid X_N)\|] \\
        &= \E_{\mathbb{S}}\ab[\E_{\mathbb{S}}\ab[\mathbf{1}[X_{N+1} = w] \mid X_N, Z'_N]\, \|\nabla_\theta \log p_\theta(w \mid X_N)\|] \\
        &= \E_{\mathbb{S}}\ab[\E_{\mathbb{S}}\ab[\mathbf{1}[X_{N+1} = w]\, \|\nabla_\theta \log p_\theta(w \mid X_N)\| \mid X_N, Z'_N]] \\
        &= \E_{\mathbb{S}}\ab[\mathbf{1}[X_{N+1} = w]\, \|\nabla_\theta \log p_\theta(w \mid X_N)\|] \\
        &\leq \E_{\mathbb{S}}\|\nabla_\theta \log p_\theta(X_{N+1} \mid X_N)\| = \frac{\E_{\mathbb{S}}\|\hat G_{\mathrm{hard}}\|}{\E_\Q[T]} \leq \frac{\ab(\E_{\mathbb{S}}\|\hat G_{\mathrm{hard}}\|^2)^{1/2}}{\E_\Q[T]} < \infty,
    \end{align*}
    where the second equality is \zcref{lem:step_measure}(ii), the second inequality is the Cauchy--Schwarz inequality, and the last bound is finite by \eqref{eq:hard_second_moment}.
    Thus,
    \begin{align*}
        \E_{\mathbb{S}}[\hat G_{Z'} \mid X_N, Z_N]
        &= \E_{\mathbb{S}}\ab[-\E_\Q[T] \sum_{w \in V_{\partial}} Y_{Z'}(w \mid X_N, Z'_N)\, \nabla_\theta \log p_\theta(w \mid X_N) \mid X_N, Z_N] \\
        &= -\E_\Q[T] \sum_{w \in V_{\partial}} \E_{\mathbb{S}}\ab[Y_{Z'}(w \mid X_N, Z'_N)\, \nabla_\theta \log p_\theta(w \mid X_N) \mid X_N, Z_N] \\
        &= -\E_\Q[T] \sum_{w \in V_{\partial}} \E_{\mathbb{S}}\ab[Y_{Z'}(w \mid X_N, Z'_N) \mid X_N, Z_N]\, \nabla_\theta \log p_\theta(w \mid X_N) \\
        &= -\E_\Q[T] \sum_{w \in V_{\partial}} Y_Z(w \mid X_N, Z_N)\, \nabla_\theta \log p_\theta(w \mid X_N) \\
        &= \E_\Q[T]\, g_\theta\ab(Y_Z(\cdot \mid X_N, Z_N), X_N) = \hat G_Z,
    \end{align*}
    where the third equality uses that $\nabla_\theta \log p_\theta(w \mid X_N)$ is a function of $X_N$, and the fourth is \zcref{lem:step_measure}(iii).

    (ii)
    By (i) with $Z'_n = (X_{0:T}, n)$, every $Z$ satisfies
    \begin{equation*}
        \E_{\mathbb{S}} \hat G_Z = \E_{\mathbb{S}}\ab[\E_{\mathbb{S}}[\hat G_{\mathrm{hard}} \mid X_N, Z_N]] = \E_{\mathbb{S}} \hat G_{\mathrm{hard}}.
    \end{equation*}
    Moreover,
    \begin{align*}
        \E_{\mathbb{S}} \hat G_{\mathrm{hard}}
        &= \E_\Q[T]\, \E_{\mathbb{S}}\ab[g_\theta(\delta_{X_{N+1}}, X_N)] = \E_\Q\ab[\sum_{n < T} g_\theta(\delta_{X_{n+1}}, X_n)] = \E_\Q\ab[\sum_{n < T} -\nabla_\theta \log p_\theta(X_{n+1} \mid X_n)] \\
        &= \nabla_\theta \E_\Q\ab[\sum_{n < T} -\log p_\theta(X_{n+1} \mid X_n)] = \nabla_\theta \ab(H(\iota) + \E_\Q\ab[\sum_{n < T} -\log p_\theta(X_{n+1} \mid X_n)]) = \nabla_\theta \cL_\Q(\P_\theta),
    \end{align*}
    where the second equality is \zcref{lem:step_measure}(i), which applies as $\E_{\mathbb{S}}\|g_\theta(\delta_{X_{N+1}}, X_N)\| = \E_{\mathbb{S}}\|\hat G_{\mathrm{hard}}\| / \E_\Q[T] < \infty$ by \eqref{eq:hard_second_moment} and the Cauchy--Schwarz inequality, the fourth is the assumption, and the last is \zcref{prop:markov_matches_terminal}.

    (iii)
    By (i) with $Z'_n = (X_{0:T}, n)$, and by the conditional Jensen inequality for $\|\cdot\|^2$, every $Z$ satisfies
    \begin{equation*}
        \E_{\mathbb{S}}\|\hat G_Z\|^2 = \E_{\mathbb{S}}\left\|\E_{\mathbb{S}}[\hat G_{\mathrm{hard}} \mid X_N, Z_N]\right\|^2 \leq \E_{\mathbb{S}}\ab[\E_{\mathbb{S}}\ab[\|\hat G_{\mathrm{hard}}\|^2 \mid X_N, Z_N]] = \E_{\mathbb{S}}\|\hat G_{\mathrm{hard}}\|^2 < \infty.
    \end{equation*}
    Therefore, by \zcref{lem:total_covariance} under $\mathbb{S}$, with $G' = \hat G_{Z'}$, $W = (X_N, Z_N)$ and $G = \hat G_Z$,
    \begin{equation*}
        \Cov_{\mathbb{S}} \hat G_{Z'} - \Cov_{\mathbb{S}} \hat G_Z = \E_{\mathbb{S}}\ab[(\hat G_{Z'} - \hat G_Z)(\hat G_{Z'} - \hat G_Z)^\top] \succeq 0.
    \end{equation*}
\end{proof}

\paragraph{Other estimators.}
Two other unbiased estimators draw the path from $\Q$ itself, without the reweighting of $\mathbb{S}$.
The \emph{length-weighted} estimator draws $(\omega, N)$ from
\begin{equation*}
    \mathbb{L}(\omega, n) \coloneqq \frac{\Q(\omega)\, \mathbf{1}[n < T(\omega)]}{T(\omega)},
\end{equation*}
that is, a path $\omega \sim \Q$ and a step $N$ uniformly from $\{0, \dots, T - 1\}$, and returns
\begin{equation*}
    \hat G'_Z \coloneqq T\, g_\theta\ab(Y_Z(\cdot \mid X_N, Z_N), X_N).
\end{equation*}
The \emph{whole-path} estimator draws $\omega \sim \Q$ and returns
\begin{equation*}
    S_Z \coloneqq \sum_{n < T} g_\theta\ab(Y_Z(\cdot \mid X_n, Z_n), X_n).
\end{equation*}
For both, we write $\hat G'_{\mathrm{hard}}$ and $S_{\mathrm{hard}}$ for the hard target.
\zcref[S]{lem:soft_variance} carries over to the length-weighted estimator when the length $T$ is known from $(X_N, Z_N)$, but not to the whole-path estimator (\zcref{rem:whole_path}).
\begin{lemma}\label{lem:other_estimators}
    Under the assumptions of \zcref{lem:soft_variance}, the following hold.
    \begin{enumerate}[label=(\roman*)]
        \item $\hat G'_Z$ and $S_Z$ are unbiased estimates of $\nabla_\theta \cL_\Q(\P_\theta)$ under $\mathbb{L}$ and $\Q$, respectively.
        \item If $T$ is bounded and is a function of $(X_N, Z_N)$, then, for $Z'$ as in \zcref{lem:soft_variance},
        \begin{equation*}
            \Cov_{\mathbb{L}} \hat G'_{Z'} - \Cov_{\mathbb{L}} \hat G'_Z = \E_{\mathbb{L}}\ab[(\hat G'_{Z'} - \hat G'_Z)(\hat G'_{Z'} - \hat G'_Z)^\top] \succeq 0.
        \end{equation*}
    \end{enumerate}
\end{lemma}
\begin{proof}
    (i)
    Let $h \coloneqq g_\theta(Y_Z(\cdot \mid X_N, Z_N), X_N)$, as a function of the path and the step, so that $\hat G'_Z = T h$, $S_Z = \sum_{n < T} h(\cdot, n)$ and $\hat G_Z = \E_\Q[T]\, h$.
    We first show that $S_Z$ is unbiased, and then that $\hat G'_Z$ is.

    The whole-path estimator is integrable, as
    \begin{equation}\label{eq:whole_path_integrable}
        \E_\Q\|S_Z\| \leq \E_\Q\ab[\sum_{n < T} \|h(\cdot, n)\|] = \E_\Q[T]\, \E_{\mathbb{S}}\|h\| = \E_{\mathbb{S}}\|\hat G_Z\| < \infty,
    \end{equation}
    where the first equality is \zcref{lem:step_measure}(i) and the bound is \zcref{lem:soft_variance}(ii).
    Thus, by \zcref{lem:step_measure}(i),
    \begin{equation*}
        \E_\Q S_Z = \E_\Q\ab[\sum_{n < T} h(\cdot, n)] = \E_\Q[T]\, \E_{\mathbb{S}}[h] = \E_{\mathbb{S}} \hat G_Z.
    \end{equation*}
    Therefore, by \zcref{lem:soft_variance}(ii),
    \begin{equation}\label{eq:whole_path_unbiased}
        \E_\Q S_Z = \E_{\mathbb{S}} \hat G_Z = \nabla_\theta \cL_\Q(\P_\theta).
    \end{equation}

    The length-weighted estimator is integrable, as, by \eqref{eq:whole_path_integrable},
    \begin{equation*}
        \E_{\mathbb{L}}\|\hat G'_Z\| = \sum_{\omega \in \Omega_G} \sum_{n \in \N} \frac{\Q(\omega)\, \mathbf{1}[n < T(\omega)]}{T(\omega)}\, T(\omega)\, \|h(\omega, n)\| = \sum_{\omega \in \Omega_G} \Q(\omega) \sum_{n < T(\omega)} \|h(\omega, n)\| = \E_\Q\ab[\sum_{n < T} \|h(\cdot, n)\|] < \infty.
    \end{equation*}
    Thus,
    \begin{equation*}
        \E_{\mathbb{L}} \hat G'_Z = \sum_{\omega \in \Omega_G} \sum_{n \in \N} \frac{\Q(\omega)\, \mathbf{1}[n < T(\omega)]}{T(\omega)}\, T(\omega)\, h(\omega, n) = \sum_{\omega \in \Omega_G} \Q(\omega) \sum_{n < T(\omega)} h(\omega, n) = \E_\Q S_Z.
    \end{equation*}
    Therefore, by \eqref{eq:whole_path_unbiased},
    \begin{equation*}
        \E_{\mathbb{L}} \hat G'_Z = \E_\Q S_Z = \nabla_\theta \cL_\Q(\P_\theta).
    \end{equation*}

    (ii)
    Let $L$ be a bound on $T$, and let $\psi \coloneqq \E_\Q[T] / T$, which is a function of $(X_N, Z_N)$ by assumption.
    Then
    \begin{equation*}
        \mathbb{L}(\omega, n) = \frac{\Q(\omega)\, \mathbf{1}[n < T(\omega)]}{T(\omega)} = \frac{\E_\Q[T]}{T(\omega)} \cdot \frac{\Q(\omega)\, \mathbf{1}[n < T(\omega)]}{\E_\Q[T]} = \psi(\omega)\, \mathbb{S}(\omega, n).
    \end{equation*}
    Thus, for every $\mathbb{L}$-integrable function $f$ of the path and the step, by the abstract Bayes formula,
    \begin{equation}\label{eq:bayes_length_weighted}
        \E_{\mathbb{L}}[f \mid X_N, Z_N] = \frac{\E_{\mathbb{S}}[\psi f \mid X_N, Z_N]}{\E_{\mathbb{S}}[\psi \mid X_N, Z_N]} = \frac{\psi\, \E_{\mathbb{S}}[f \mid X_N, Z_N]}{\psi} = \E_{\mathbb{S}}[f \mid X_N, Z_N].
    \end{equation}
    Moreover, by the definitions of $\hat G'_{Z'}$ and $\hat G_{Z'}$,
    \begin{equation*}
        \hat G'_{Z'} = T\, g_\theta\ab(Y_{Z'}(\cdot \mid X_N, Z'_N), X_N) = \frac{T}{\E_\Q[T]}\, \E_\Q[T]\, g_\theta\ab(Y_{Z'}(\cdot \mid X_N, Z'_N), X_N) = \frac{\hat G_{Z'}}{\psi}.
    \end{equation*}
    Thus, by \eqref{eq:bayes_length_weighted},
    \begin{equation}\label{eq:length_weighted_cond}
        \E_{\mathbb{L}}[\hat G'_{Z'} \mid X_N, Z_N] = \E_{\mathbb{S}}[\hat G'_{Z'} \mid X_N, Z_N] = \E_{\mathbb{S}}[\hat G_{Z'} / \psi \mid X_N, Z_N] = \frac{\E_{\mathbb{S}}[\hat G_{Z'} \mid X_N, Z_N]}{\psi} = \frac{\hat G_Z}{\psi} = \hat G'_Z,
    \end{equation}
    where the fourth equality is \zcref{lem:soft_variance}(i).
    By \eqref{eq:length_weighted_cond} with $Z'_n = (X_{0:T}, n)$, and by the conditional Jensen inequality for $\|\cdot\|^2$,
    \begin{align*}
        \E_{\mathbb{L}}\|\hat G'_Z\|^2
        &= \E_{\mathbb{L}}\left\|\E_{\mathbb{L}}[\hat G'_{\mathrm{hard}} \mid X_N, Z_N]\right\|^2 \leq \E_{\mathbb{L}}\ab[\E_{\mathbb{L}}\ab[\|\hat G'_{\mathrm{hard}}\|^2 \mid X_N, Z_N]] = \E_{\mathbb{L}}\|\hat G'_{\mathrm{hard}}\|^2 \\
        &= \sum_{\omega \in \Omega_G} \sum_{n \in \N} \frac{\Q(\omega)\, \mathbf{1}[n < T(\omega)]}{T(\omega)}\, T(\omega)^2\, \|g_\theta(\delta_{\omega_{n+1}}, \omega_n)\|^2 = \E_\Q\ab[T \sum_{n < T} \|g_\theta(\delta_{X_{n+1}}, X_n)\|^2] \\
        &\leq L\, \E_\Q\ab[\sum_{n < T} \|g_\theta(\delta_{X_{n+1}}, X_n)\|^2] < \infty.
    \end{align*}
    Therefore, by \zcref{lem:total_covariance} under $\mathbb{L}$, with $G' = \hat G'_{Z'}$, $W = (X_N, Z_N)$ and $G = \hat G'_Z$,
    \begin{equation*}
        \Cov_{\mathbb{L}} \hat G'_{Z'} - \Cov_{\mathbb{L}} \hat G'_Z = \E_{\mathbb{L}}\ab[(\hat G'_{Z'} - \hat G'_Z)(\hat G'_{Z'} - \hat G'_Z)^\top] \succeq 0.
    \end{equation*}
\end{proof}
\begin{remark}\label{rem:whole_path}
    Soft targets need not lower the variance of the whole-path estimator, as shown by the following example.
    Intuitively, a soft target lowers the variance of a single term of the sum, but the terms of one path may cancel each other, and replacing one of them by its conditional expectation can undo this cancellation.

    Let $G$ be the graph on the vertices $o$, $a$, $b$ and $x$ with edges $(o, a)$, $(o, b)$, $(a, x)$ and $(b, x)$.
    Let the reference be $\Q = \frac12 \delta_{\omega_a} + \frac12 \delta_{\omega_b}$, where $\omega_a \coloneqq (o, a, x, \partial)$ and $\omega_b \coloneqq (o, b, x, \partial)$ go from $o$ to $x$ through $a$ and through $b$, respectively.
    Let $\theta \in \R$ be a scalar parameter, and let $p_\theta$ be the kernel with
    \begin{align*}
        p_\theta(a \mid o) &= \frac{e^{-\theta}}{e^{-\theta} + e^{\theta}}, & p_\theta(b \mid o) &= \frac{e^{\theta}}{e^{-\theta} + e^{\theta}}, \\
        p_\theta(x \mid a) &= \frac{e^{2\theta}}{e^{2\theta} + 1}, & p_\theta(\partial \mid a) &= \frac{1}{e^{2\theta} + 1}, \\
        p_\theta(x \mid b) &= \frac{e^{-2\theta}}{e^{-2\theta} + 1}, & p_\theta(\partial \mid b) &= \frac{1}{e^{-2\theta} + 1}, \\
        p_\theta(\partial \mid x) &= 1,
    \end{align*}
    so that $g_\theta(\delta_{\partial}, x) = 0$.
    At $\theta = 0$,
    \begin{gather*}
        g_\theta(\delta_a, o) = 1, \\
        g_\theta(\delta_b, o) = -1, \\
        g_\theta(\delta_x, a) = -1, \\
        g_\theta(\delta_x, b) = 1.
    \end{gather*}
    With hard targets, the whole-path estimator takes the values
    \begin{gather*}
        S_{\mathrm{hard}}(\omega_a) = g_\theta(\delta_a, o) + g_\theta(\delta_x, a) = 0, \\
        S_{\mathrm{hard}}(\omega_b) = g_\theta(\delta_b, o) + g_\theta(\delta_x, b) = 0.
    \end{gather*}
    With soft targets that condition on the endpoints $(o, x)$, the soft target at $o$ is uniform on $\{a, b\}$, and those at $a$ and $b$ are $\delta_x$, so
    \begin{gather*}
        S_Z(\omega_a) = \tfrac12 g_\theta(\delta_a, o) + \tfrac12 g_\theta(\delta_b, o) + g_\theta(\delta_x, a) = -1, \\
        S_Z(\omega_b) = \tfrac12 g_\theta(\delta_a, o) + \tfrac12 g_\theta(\delta_b, o) + g_\theta(\delta_x, b) = 1.
    \end{gather*}
    Thus, $\Var S_{\mathrm{hard}} = 0 < 1 = \Var S_Z$.
\end{remark}

\section{Theoretical results and proofs for \texorpdfstring{\zcref{sec:related}}{Section 5}}\label{app:proofs_dfm}
We prove the claims of \zcref{sec:related} on the masked setting of discrete flow matching (DFM) of \citet{gat2024discrete}.
First, we describe the construction graph and, in our notation, the conditional probability path, the continuous-time Markov chain (CTMC) and the loss of DFM.
Then, we show that the states that this CTMC visits form a killed Markov chain (\zcref{lem:dfm_chain}).
We also show that the three geodesic references coincide and that their mixture is a killed Markov chain (\zcref{lem:dfm_reference}).
Finally, we bring the DFM loss to the form of \zcref{sec:related}, and show that, like our loss, it is minimised by the kernel of this mixture.
Thus, the CTMC that DFM learns visits its states with the law of this mixture (\zcref{prop:dfm}).

\paragraph{The construction graph.}
Let $\tau$ be a probability distribution on $[K]^L$, the sequences of length $L$ over the alphabet $[K] = \{1, \dots, K\}$, and let $\mathtt{m} \notin [K]$ be the mask token.
The construction graph has the partially masked sequences $V \coloneqq ([K] \cup \{\mathtt{m}\})^L$ as vertices.
For $v \in V$, we write $M(v) \coloneqq \{i : v^i = \mathtt{m}\}$ for the set of its masked coordinates and $k(v) \coloneqq |M(v)|$ for their number.
For $i \in M(v)$ and $c \in [K]$, we write $v^{i \leftarrow c}$ for $v$ with coordinate $i$ set to $c$.
The edges are the pairs $(v, v^{i \leftarrow c})$, so that each step unmasks one coordinate.
The source is the point mass at $o \coloneqq (\mathtt{m}, \dots, \mathtt{m})$.
For $x \in [K]^L$ and $U \subseteq \{1, \dots, L\}$, we write $x_U \in V$ for the sequence that agrees with $x$ on $U$ and is masked elsewhere, so that $x_\emptyset = o$ and $x_{\{1, \dots, L\}} = x$.

\paragraph{The conditional probability path.}
The conditional probability path of \citet[equation 9]{gat2024discrete} from $o$ to $x \in [K]^L$, which we denote by $p_t(\cdot \mid x)$, unmasks each coordinate of $x$ independently with probability $\kappa_t$ by time $t \in [0, 1]$.
That is,
\begin{equation}\label{eq:dfm_path}
    p_t(x_U \mid x) = \kappa_t^{|U|} (1 - \kappa_t)^{L - |U|} \qquad \forall U \subseteq \{1, \dots, L\}.
\end{equation}
The scheduler $\kappa$ is continuously differentiable and strictly increasing, with $\kappa_0 = 0$ and $\kappa_1 = 1$, so that $0 < \kappa_t < 1$ for $0 < t < 1$.

\paragraph{The CTMC defined by a denoiser.}
A denoiser maps every $v \in V$ and coordinate $i$ to a probability distribution over $[K]$.
In general, it also depends on $t$.
In the masked setting, it can be taken independent of $t$, as the target of the DFM loss is \citep[Proposition~6]{gat2024discrete}.
We consider such denoisers $d$, which map $v$ and $i$ to $d(\cdot \mid v, i)$, and which copy the unmasked coordinates,
\begin{equation*}
    d(\cdot \mid v, i) = \delta_{v^i} \qquad \forall v \in V,\ i \in \{1, \dots, L\} \setminus M(v).
\end{equation*}
From $d$, DFM defines a CTMC on $V$, which starts at $o$ and, at time $t$, changes coordinate $i$ of its state $v$ to $c$ at the rate of \citet[equation 24]{gat2024discrete},
\begin{equation*}
    u^i_t(c, v) = \frac{\dot\kappa_t}{1 - \kappa_t} \ab[d(c \mid v, i) - \delta_{v^i}(c)].
\end{equation*}
For $i \notin M(v)$, this rate vanishes, as $d(\cdot \mid v, i) = \delta_{v^i}$.
For $i \in M(v)$, $\delta_{v^i}(c) = 0$ for $c \in [K]$.
Thus, the CTMC jumps from $v$ only to the vertices $v^{i \leftarrow c}$, at the rates
\begin{equation}\label{eq:dfm_rates}
    u^i_t(c, v) = \frac{\dot\kappa_t}{1 - \kappa_t}\, d(c \mid v, i) \qquad \forall i \in M(v),\ c \in [K].
\end{equation}
We denote by $\P^d$ the law of the CTMC defined by $d$, which is a probability distribution on $\mathcal{D}$, the set of right-continuous functions from $[0, 1]$ to $V$ with left limits.
For $\gamma \in \mathcal{D}$, we write $X_t(\gamma) \coloneqq \gamma(t)$ for its state at time $t \in [0, 1]$.
As $V$ is finite, $\gamma$ has finitely many jumps.
For $n$ at most their number, we write $Y_n(\gamma)$ for the state of $\gamma$ after its $n$-th jump, with $Y_0(\gamma) \coloneqq \gamma(0)$.

\paragraph{The loss.}
DFM learns the denoiser $d_\theta$ of a network by minimising the loss of \citet[equation 28]{gat2024discrete}, which, for a denoiser $d$ and with $t$ uniform on $[0, 1]$, is
\begin{equation*}
    \cL_{\mathrm{DFM}}(d) \coloneqq \int_0^1 \E_{x \sim \tau} \E_{v \sim p_t(\cdot \mid x)}\ab[\sum_{i \leq L} -\log d(x^i \mid v, i)]\, dt.
\end{equation*}

\paragraph{The states visited by the CTMC.}
DFM learns a CTMC, whereas Kill Matching learns a killed Markov chain on $G$.
\zcref[S]{lem:dfm_chain} relates the two: under $\P^d$, the states that the CTMC visits, followed by $\partial$, form a killed path on $G$, whose law is a killed Markov chain.
\begin{lemma}\label{lem:dfm_chain}
    Let $d$ be a denoiser that copies the unmasked coordinates, and let $p^d$ be the kernel on $G$ with
    \begin{equation*}
        p^d(v^{i \leftarrow c} \mid v) \coloneqq \frac{d(c \mid v, i)}{k(v)} \quad \forall v \in V,\ i \in M(v),\ c \in [K], \qquad p^d(\partial \mid v) \coloneqq \mathbf{1}[k(v) = 0] \quad \forall v \in V.
    \end{equation*}
    Then, $\P^d$-almost surely, $(Y_0, \dots, Y_L, \partial)$ is a killed path on $G$.
    Its law under $\P^d$ is the killed Markov chain on $G$ with initial distribution $\delta_o$ and kernel $p^d$.
\end{lemma}
\begin{proof}
    First, we show that, under $\P^d$, the probability of each jump does not depend on its time.
    Then, we show that, $\P^d$-almost surely, every coordinate is unmasked before time $1$.
    Finally, we combine the two to show that $(Y_0, \dots, Y_L, \partial)$ is a killed path on $G$, whose law under $\P^d$ is the killed Markov chain with initial distribution $\delta_o$ and kernel $p^d$.

    \emph{Under $\P^d$, a jump from $v$ goes to $v^{i \leftarrow c}$ with probability $p^d(v^{i \leftarrow c} \mid v)$, independent of the time.}
    By \eqref{eq:dfm_rates}, under $\P^d$, a jump from $v$ at time $t$ goes to $v^{i \leftarrow c}$ with probability
    \begin{align*}
        p^d_t(v^{i \leftarrow c} \mid v)
        &\coloneqq \frac{u^i_t(c, v)}{\sum_{j \in M(v)} \sum_{c' \in [K]} u^j_t(c', v)}
        = \frac{\dfrac{\dot\kappa_t}{1 - \kappa_t}\, d(c \mid v, i)}{\sum_{j \in M(v)} \sum_{c' \in [K]} \dfrac{\dot\kappa_t}{1 - \kappa_t}\, d(c' \mid v, j)} \\
        &= \frac{d(c \mid v, i)}{\sum_{j \in M(v)} \sum_{c' \in [K]} d(c' \mid v, j)} = \frac{d(c \mid v, i)}{k(v)} = p^d(v^{i \leftarrow c} \mid v).
    \end{align*}
    Thus, $p^d_t = p^d$ for every $t$.

    \emph{$\P^d$-almost surely, every coordinate is unmasked before time $1$.}
    By \eqref{eq:dfm_rates}, under $\P^d$, the CTMC unmasks each $i \in M(v)$ of its state $v$ at the total rate
    \begin{equation*}
        \sum_{c \in [K]} u^i_t(c, v) = \frac{\dot\kappa_t}{1 - \kappa_t} \sum_{c \in [K]} d(c \mid v, i) = \frac{\dot\kappa_t}{1 - \kappa_t}.
    \end{equation*}
    Thus, for every coordinate $i$,
    \begin{equation*}
        \frac{d}{dt} \P^d(i \in M(X_t)) = -\frac{\dot\kappa_t}{1 - \kappa_t}\, \P^d(i \in M(X_t)), \qquad \P^d(i \in M(X_0)) = 1.
    \end{equation*}
    As $\frac{d}{dt} \log(1 - \kappa_t) = -\dot\kappa_t / (1 - \kappa_t)$ and $\kappa_0 = 0$, the solution is
    \begin{equation*}
        \P^d(i \in M(X_t)) = \exp\ab(-\int_0^t \frac{\dot\kappa_s}{1 - \kappa_s}\, ds) = \exp\ab(\log(1 - \kappa_t)) = 1 - \kappa_t \to 0 \qquad \text{as } t \to 1.
    \end{equation*}
    Therefore, $\P^d$-almost surely, every coordinate is unmasked before time $1$.

    \emph{$(Y_0, \dots, Y_L, \partial)$ is a killed path on $G$, whose law under $\P^d$ is the killed Markov chain with initial distribution $\delta_o$ and kernel $p^d$.}
    By \eqref{eq:dfm_rates}, for $\P^d$-almost every $\gamma \in \mathcal{D}$, each jump of $\gamma$ unmasks one coordinate, and none masks one.
    Thus, by the previous step, for $\P^d$-almost every $\gamma \in \mathcal{D}$, $\gamma$ makes exactly $L$ jumps before time $1$, and
    \begin{equation*}
        k(Y_n(\gamma)) = L - n \qquad \forall n \leq L.
    \end{equation*}
    In particular, $\P^d$-almost surely, $(Y_0, \dots, Y_L, \partial)$ is a killed path on $G$ with termination time $L + 1$ that starts at $o$, as $Y_0 = o$ and $(Y_n, Y_{n+1}) \in E$ for $n < L$.
    Hence, by the definition of a killed Markov chain (\zcref{sec:background}), it remains to show that its transition kernels under $\P^d$ are given by $p^d$.
    That is, with $Y_{L+1} \coloneqq \partial$, it remains to show that, $\P^d$-almost surely,
    \begin{equation*}
        \P^d(Y_{n+1} = w \mid Y_{0:n}) = p^d(w \mid Y_n) \qquad \forall n < L,\ w \in V,
    \end{equation*}
    and that, $\P^d$-almost surely,
    \begin{equation*}
        \P^d(Y_{L+1} = \partial \mid Y_{0:L}) = p^d(\partial \mid Y_L).
    \end{equation*}

    Let $n < L$, and, for $\P^d$-almost every $\gamma \in \mathcal{D}$, let $t_{n+1}(\gamma)$ be the time of the $(n + 1)$-th jump of $\gamma$.
    Under $\P^d$, given the path $(X_s)_{s < t_{n+1}}$ before the $(n + 1)$-th jump and the time $t_{n+1}$ of that jump, the CTMC jumps from $Y_n$ to $w$ with probability $p^d_{t_{n+1}}(w \mid Y_n)$.
    Thus, $\P^d$-almost surely,
    \begin{align*}
        \P^d(Y_{n+1} = w \mid Y_{0:n})
        &= \E_{\P^d}\ab[\mathbf{1}[Y_{n+1} = w] \mid Y_{0:n}] \\
        &= \E_{\P^d}\ab[\P^d\ab(Y_{n+1} = w \mid (X_s)_{s < t_{n+1}}, t_{n+1}) \mid Y_{0:n}] \\
        &= \E_{\P^d}\ab[p^d_{t_{n+1}}(w \mid Y_n) \mid Y_{0:n}] \\
        &= \E_{\P^d}\ab[p^d(w \mid Y_n) \mid Y_{0:n}] \\
        &= p^d(w \mid Y_n) \qquad \forall w \in V.
    \end{align*}
    The second equality is the tower property, as $Y_{0:n}$ is a function of $(X_s)_{s < t_{n+1}}$.
    The third is the previous sentence, and the fourth is the first step.
    For $n = L$, $\P^d$-almost surely,
    \begin{equation*}
        \P^d(Y_{L+1} = \partial \mid Y_{0:L}) = 1 = \mathbf{1}[k(Y_L) = 0] = p^d(\partial \mid Y_L).
    \end{equation*}
    Therefore, the law of $(Y_0, \dots, Y_L, \partial)$ under $\P^d$ is the killed Markov chain with initial distribution $\delta_o$ and kernel $p^d$.
\end{proof}

\paragraph{The geodesic references coincide and are Markov.}
We show that the three geodesic conditional laws from $o$ to each $x \in [K]^L$ coincide, and that their mixture over $x \sim \tau$ is a killed Markov chain.
\begin{lemma}\label{lem:dfm_reference}
    \begin{enumerate}[label=(\roman*)]
        \item For every $x \in [K]^L$, $\Qgeo_{o, x} = \Qfwd_{o, x} = \Qbwd_{o, x}$.
        \item The mixture $\Q \coloneqq \sum_x \tau(x)\, \Qgeo_{o, x}$ is a killed Markov chain.
    \end{enumerate}
\end{lemma}
\begin{proof}
    (i)
    Let $x \in [K]^L$.
    The vertices on the geodesics from $o$ to $x$ are the $x_U$, for $U \subseteq \{1, \dots, L\}$, and
    \begin{equation*}
        (x_U, x_W) \in E \iff W = U \cup \{i\} \text{ for some } i \in \{1, \dots, L\} \setminus U \qquad \forall U, W \subseteq \{1, \dots, L\}.
    \end{equation*}
    Thus, (i) follows from \zcref{lem:any_order} with $a = o$, $S = \{1, \dots, L\}$ and $A(x_U) \coloneqq U$.

    (ii)
    With the source $o$, the only coupling of $\delta_o$ and $\tau$ is $\pi(o, x) = \tau(x)$.
    Thus, $\Q$ is the reference $\Qgeo$ of \zcref{prop:sb_limit}, which is a killed Markov chain.
\end{proof}
We denote the three equal conditional laws of \zcref{lem:dfm_reference}(i) by $\Q_{o, x}$, so that $\Q = \sum_x \tau(x)\, \Q_{o, x}$.
We denote the kernel of $\Q$ by $q$, and, with the occupation measure $\rho_\Q$ of \zcref{lem:occupation}, the set of vertices that $\Q$ visits by $V_+ \coloneqq \{v \in V : \rho_\Q(v) > 0\}$.

\paragraph{A common form of the DFM and Kill Matching losses.}
\zcref[S]{prop:dfm} relates the DFM and Kill Matching losses for any denoiser $d$ that copies the unmasked coordinates.
For the network's denoiser $d_\theta$, $p_\theta \coloneqq p^{d_\theta}$ is the kernel of the killed Markov chain defined by the network (\zcref{lem:dfm_chain}), and \zcref{prop:dfm}(i) gives the form of the DFM loss in \zcref{sec:related}.
\begin{proposition}\label{prop:dfm}
    Let
    \begin{equation*}
        \lambda_n \coloneqq (L - n) \int_0^1 \binom{L}{n} \kappa_t^n (1 - \kappa_t)^{L - n}\, dt \qquad \forall n \leq L,
    \end{equation*}
    and, for every kernel $p$ on $G$, let
    \begin{equation*}
        \cL_\lambda(p) \coloneqq \E_\Q\ab[\sum_{n < T} \lambda_n \ab(-\log p(X_{n+1} \mid X_n))].
    \end{equation*}
    \begin{enumerate}[label=(\roman*)]
        \item For every denoiser $d$ that copies the unmasked coordinates,
        \begin{equation*}
            \cL_{\mathrm{DFM}}(d) = \cL_\lambda(p^d) - \sum_{n < L} \lambda_n \log(L - n).
        \end{equation*}
        \item Over the kernels $p$ on $G$, $\cL_\lambda(p)$ is minimised exactly when $p(\cdot \mid v) = q(\cdot \mid v)$ for every $v \in V_+$.
        \item Over the denoisers $d$ that copy the unmasked coordinates, $\cL_{\mathrm{DFM}}(d)$ is minimised exactly when $p^d(\cdot \mid v) = q(\cdot \mid v)$ for every $v \in V_+$.
        For such a $d$, the law of $(Y_0, \dots, Y_L, \partial)$ under $\P^d$ is $\Q$.
    \end{enumerate}
\end{proposition}
\begin{proof}
    (i)
    Let $d$ be a denoiser that copies the unmasked coordinates.
    We relate $\cL_{\mathrm{DFM}}(d)$ and $\cL_\lambda(p^d)$ in three steps.
    First, for every $x \in [K]^L$, we write $p_t(\cdot \mid x)$ as a mixture of the laws of the $X_n$ under $\Q_{o, x}$.
    Then, we write the loss of $d$ at each $x_U$ through the loss of $p^d$ at the next step of $\Q_{o, x}$.
    Finally, we combine the two, and integrate over $t$ and $x$ to obtain $\cL_{\mathrm{DFM}}(d) = \cL_\lambda(p^d) - \sum_{n < L} \lambda_n \log(L - n)$.

    \emph{The conditional probability path $p_t(\cdot \mid x)$ is a mixture of the laws of the $X_n$ under $\Q_{o, x}$.}
    Let $x \in [K]^L$.
    By \zcref{lem:dfm_reference}(i) and \zcref{lem:any_order}, $\Q_{o, x} = \Qgeo_{o, x}$ is uniform on the $L!$ geodesics from $o$ to $x$.
    Thus,
    \begin{equation*}
        \Q_{o, x}(X_n = x_U) = \frac{n!\,(L - n)!}{L!} = \binom{L}{n}^{-1} \qquad \forall U \subseteq \{1, \dots, L\} \text{ with } |U| = n.
    \end{equation*}
    Therefore,
    \begin{align*}
        p_t(x_U \mid x)
        &= \kappa_t^n (1 - \kappa_t)^{L - n}
        = \binom{L}{n} \kappa_t^n (1 - \kappa_t)^{L - n} \binom{L}{n}^{-1} \\
        &= \binom{L}{n} \kappa_t^n (1 - \kappa_t)^{L - n}\, \Q_{o, x}(X_n = x_U) \qquad \forall U \subseteq \{1, \dots, L\} \text{ with } |U| = n.
    \end{align*}
    Moreover, $\Q_{o, x}$-almost surely, $X_m = x_W$ for some $W$ with $|W| = m$, so that $\Q_{o, x}(X_m = x_U) = 0$ for $m \neq |U|$.
    Thus, for every $U$ with $|U| = n$,
    \begin{equation*}
        \sum_{m \leq L} \binom{L}{m} \kappa_t^m (1 - \kappa_t)^{L - m}\, \Q_{o, x}(X_m = x_U) = \binom{L}{n} \kappa_t^n (1 - \kappa_t)^{L - n}\, \Q_{o, x}(X_n = x_U) = p_t(x_U \mid x).
    \end{equation*}
    Both $p_t(\cdot \mid x)$ and the laws of the $X_m$ under $\Q_{o, x}$ are supported on $\{x_U : U \subseteq \{1, \dots, L\}\}$.
    Therefore,
    \begin{equation}\label{eq:dfm_time_to_step}
        p_t(\cdot \mid x) = \sum_{n \leq L} \binom{L}{n} \kappa_t^n (1 - \kappa_t)^{L - n}\, \Q_{o, x}(X_n \in \cdot).
    \end{equation}

    \emph{The loss of $d$ at $x_U$ is given by the loss of $p^d$ at the next step of $\Q_{o, x}$ from $x_U$.}
    Let $x \in [K]^L$, and let $U \subseteq \{1, \dots, L\}$ with $|U| = n < L$.
    By \zcref{lem:dfm_reference}(i), $\Q_{o, x} = \Qfwd_{o, x}$, and $F_{o, x}(x_U) = \{x_{U \cup \{i\}} : i \notin U\}$.
    Thus,
    \begin{equation}\label{eq:dfm_forward_step}
        \Q_{o, x}(X_{n+1} = x_{U \cup \{i\}} \mid X_n = x_U) = \frac{1}{L - n} \qquad \forall i \in \{1, \dots, L\} \setminus U.
    \end{equation}
    Moreover, as $x_{U \cup \{i\}} = x_U^{i \leftarrow x^i}$ and $k(x_U) = L - n$,
    \begin{equation*}
        p^d(x_{U \cup \{i\}} \mid x_U) = \frac{d(x^i \mid x_U, i)}{L - n} \qquad \forall i \in \{1, \dots, L\} \setminus U.
    \end{equation*}
    Thus,
    \begin{align*}
        \E_{\Q_{o, x}}\ab[-\log p^d(X_{n+1} \mid X_n) \mid X_n = x_U]
        &= \sum_{i \notin U} \Q_{o, x}(X_{n+1} = x_{U \cup \{i\}} \mid X_n = x_U) \ab(-\log p^d(x_{U \cup \{i\}} \mid x_U)) \\
        &= \frac{1}{L - n} \sum_{i \notin U} -\log \frac{d(x^i \mid x_U, i)}{L - n} \\
        &= \frac{1}{L - n} \sum_{i \notin U} -\log d(x^i \mid x_U, i) + \log(L - n).
    \end{align*}
    Since $d$ copies the unmasked coordinates, $d(x^i \mid x_U, i) = 1$ for $i \in U$.
    Therefore,
    \begin{equation}\label{eq:dfm_masked_terms}
    \begin{aligned}
        \sum_{i \leq L} -\log d(x^i \mid x_U, i)
        &= \sum_{i \notin U} -\log d(x^i \mid x_U, i) \\
        &= (L - n)\, \E_{\Q_{o, x}}\ab[-\log p^d(X_{n+1} \mid X_n) \mid X_n = x_U] - (L - n) \log(L - n).
    \end{aligned}
    \end{equation}
    This also holds for $n = L$, with $0 \log 0 = 0$, as both sides then vanish.

    \emph{Integrating over $t$ and $x$ gives (i).}
    Let $x \in [K]^L$.
    By \eqref{eq:dfm_time_to_step} and \eqref{eq:dfm_masked_terms},
    \begin{equation}\label{eq:dfm_loss_at_t}
    \begin{aligned}
        \E_{v \sim p_t(\cdot \mid x)}\ab[\sum_{i \leq L} -\log d(x^i \mid v, i)]
        &= \sum_{n \leq L} \binom{L}{n} \kappa_t^n (1 - \kappa_t)^{L - n}\, \E_{\Q_{o, x}}\ab[\sum_{i \leq L} -\log d(x^i \mid X_n, i)] \\
        &= \sum_{n \leq L} \binom{L}{n} \kappa_t^n (1 - \kappa_t)^{L - n}\, (L - n) \ab(\E_{\Q_{o, x}}\ab[-\log p^d(X_{n+1} \mid X_n)] - \log(L - n)).
    \end{aligned}
    \end{equation}
    Integrating over $t$ and averaging over $x \sim \tau$,
    \begin{align*}
        \cL_{\mathrm{DFM}}(d)
        &= \int_0^1 \sum_x \tau(x) \sum_{n \leq L} \binom{L}{n} \kappa_t^n (1 - \kappa_t)^{L - n}\, (L - n) \ab(\E_{\Q_{o, x}}\ab[-\log p^d(X_{n+1} \mid X_n)] - \log(L - n))\, dt \\
        &= \sum_{n \leq L} (L - n) \int_0^1 \binom{L}{n} \kappa_t^n (1 - \kappa_t)^{L - n}\, dt \sum_x \tau(x) \ab(\E_{\Q_{o, x}}\ab[-\log p^d(X_{n+1} \mid X_n)] - \log(L - n)) \\
        &= \sum_{n \leq L} \lambda_n \sum_x \tau(x) \ab(\E_{\Q_{o, x}}\ab[-\log p^d(X_{n+1} \mid X_n)] - \log(L - n)) \\
        &= \sum_{n \leq L} \lambda_n \ab(\sum_x \tau(x)\, \E_{\Q_{o, x}}\ab[-\log p^d(X_{n+1} \mid X_n)] - \log(L - n)) \\
        &= \sum_{n \leq L} \lambda_n \ab(\E_\Q\ab[-\log p^d(X_{n+1} \mid X_n)] - \log(L - n)) \\
        &= \sum_{n \leq L} \lambda_n\, \E_\Q\ab[-\log p^d(X_{n+1} \mid X_n)] - \sum_{n < L} \lambda_n \log(L - n) \\
        &= \E_\Q\ab[\sum_{n \leq L} \lambda_n \ab(-\log p^d(X_{n+1} \mid X_n))] - \sum_{n < L} \lambda_n \log(L - n) \\
        &= \E_\Q\ab[\sum_{n < T} \lambda_n \ab(-\log p^d(X_{n+1} \mid X_n))] - \sum_{n < L} \lambda_n \log(L - n) \\
        &= \cL_\lambda(p^d) - \sum_{n < L} \lambda_n \log(L - n).
    \end{align*}
    The first equality is \eqref{eq:dfm_loss_at_t}.
    The second exchanges the integral and the sums by Tonelli's theorem, as the terms are non-negative by \eqref{eq:dfm_loss_at_t}.
    The fourth uses that $\sum_x \tau(x) = 1$, and the fifth that $\Q = \sum_x \tau(x)\, \Q_{o, x}$.
    The sixth uses that $\lambda_L = 0$ and that the last sum is finite.
    The eighth uses that, $\Q$-almost surely, $T = L + 1$.

    (ii)
    Firstly, $\Q(X_n = v) = 0$ for $n \neq L - k(v)$.
    Thus,
    \begin{equation}\label{eq:dfm_visit_step}
        \rho_\Q(v) = \sum_{m \in \N} \Q(X_m = v) = \Q(X_{L - k(v)} = v) \qquad \forall v \in V.
    \end{equation}
    Therefore, for every kernel $p$ on $G$,
    \begin{align*}
        \cL_\lambda(p)
        &= \E_\Q\ab[\sum_{n \leq L} \lambda_n \ab(-\log p(X_{n+1} \mid X_n))] \\
        &= \sum_{n \leq L} \lambda_n\, \E_\Q\ab[-\log p(X_{n+1} \mid X_n)] \\
        &= \sum_{n \leq L} \lambda_n \sum_{v \in V} \sum_{w \in V_{\partial}} \Q(X_n = v, X_{n+1} = w) \ab(-\log p(w \mid v)) \\
        &= \sum_{n \leq L} \lambda_n \sum_{v \in V} \Q(X_n = v) \sum_{w \in V_{\partial}} q(w \mid v) \ab(-\log p(w \mid v)) \\
        &= \sum_{v \in V} \sum_{n \leq L} \lambda_n\, \Q(X_n = v) \sum_{w \in V_{\partial}} q(w \mid v) \ab(-\log p(w \mid v)) \\
        &= \sum_{v \in V} \lambda_{L - k(v)}\, \Q(X_{L - k(v)} = v) \sum_{w \in V_{\partial}} q(w \mid v) \ab(-\log p(w \mid v)) \\
        &= \sum_{v \in V} \lambda_{L - k(v)}\, \rho_\Q(v) \sum_{w \in V_{\partial}} q(w \mid v) \ab(-\log p(w \mid v)) \\
        &= \sum_{v \in V_+} \lambda_{L - k(v)}\, \rho_\Q(v) \sum_{w \in V_{\partial}} q(w \mid v) \ab(-\log p(w \mid v)) \\
        &= \sum_{v \in V_+} \lambda_{L - k(v)}\, \rho_\Q(v)\, H\ab(q(\cdot \mid v), p(\cdot \mid v)) \\
        &= \sum_{v \in V_+} \lambda_{L - k(v)}\, \rho_\Q(v)\, H\ab(q(\cdot \mid v)) + \sum_{v \in V_+} \lambda_{L - k(v)}\, \rho_\Q(v) \KL{q(\cdot \mid v)}{p(\cdot \mid v)}.
    \end{align*}
    The first equality uses that, $\Q$-almost surely, $T = L + 1$.
    The fourth uses that $\Q$ is a killed Markov chain with kernel $q$ (\zcref{lem:dfm_reference}(ii)), and the fifth exchanges the sums.
    The sixth uses that $\Q(X_n = v) = 0$ for $n \neq L - k(v)$, and the seventh is \eqref{eq:dfm_visit_step}.
    The eighth drops the vertices outside $V_+$, at which $\rho_\Q$ vanishes.

    The first sum of the last line does not depend on $p$.
    It is finite, as, by \zcref{lem:occupation}(i),
    \begin{align*}
        \sum_{v \in V_+} \lambda_{L - k(v)}\, \rho_\Q(v)\, H\ab(q(\cdot \mid v))
        &\leq \sum_{v \in V_+} \lambda_{L - k(v)}\, \rho_\Q(v) \log(|V| + 1)
        \leq \max_{n \leq L} \lambda_n \log(|V| + 1) \sum_{v \in V} \rho_\Q(v) \\
        &= \max_{n \leq L} \lambda_n \log(|V| + 1)\, \E_\Q[T]
        = \max_{n \leq L} \lambda_n \log(|V| + 1)\, (L + 1) < \infty.
    \end{align*}
    Thus, $\cL_\lambda(p)$ is minimised exactly when the second sum is minimised.
    The terms of the second sum are non-negative.
    Its terms at $v$ with $k(v) = 0$ vanish for every $p$, as the only step from $v$ is to $\partial$, so that $p(\cdot \mid v) = q(\cdot \mid v) = \delta_{\partial}$.
    Its other terms have the weights $\lambda_{L - k(v)}\, \rho_\Q(v)$, with $L - k(v) < L$ and $\rho_\Q(v) > 0$.
    Since $0 < \kappa_t < 1$ for $0 < t < 1$, $\lambda_n > 0$ for every $n < L$.
    Thus, these weights are positive, and the other terms vanish exactly when $p(\cdot \mid v) = q(\cdot \mid v)$.
    Therefore, $\cL_\lambda(p)$ is minimised exactly when $p(\cdot \mid v) = q(\cdot \mid v)$ for every $v \in V_+$.

    (iii)
    First, we construct a denoiser $d^\ast$ that copies the unmasked coordinates, and show that $p^{d^\ast} = q$ on $V_+$.
    Then, we deduce the minimisers of $\cL_{\mathrm{DFM}}$ from (i) and (ii).
    Finally, we deduce the law of $(Y_0, \dots, Y_L, \partial)$ under $\P^d$ from \zcref{lem:dfm_chain,lem:decomposition}.

    \emph{There exists a denoiser $d^\ast$ that copies the unmasked coordinates, with $d^\ast(c \mid v, i) = k(v)\, q(v^{i \leftarrow c} \mid v)$ for every $v \in V_+$, $i \in M(v)$, and $c \in [K]$.}
    For every $v \in V$, $i \in \{1, \dots, L\}$, and $c \in [K]$, let
    \begin{equation}\label{eq:dfm_dstar}
        d^\ast(c \mid v, i) \coloneqq
        \begin{cases}
            \delta_{v^i}(c) & \text{if } i \notin M(v), \\
            k(v)\, q(v^{i \leftarrow c} \mid v) & \text{if } v \in V_+ \text{ and } i \in M(v), \\
            1/K & \text{if } v \notin V_+ \text{ and } i \in M(v).
        \end{cases}
    \end{equation}
    By the first case, $d^\ast$ copies the unmasked coordinates.
    It is a denoiser exactly when $d^\ast(\cdot \mid v, i)$ is a probability distribution on $[K]$ for every $v \in V$ and $i \in \{1, \dots, L\}$, that is,
    \begin{equation*}
        \sum_{c \in [K]} d^\ast(c \mid v, i) = 1 \qquad \forall v \in V,\ i \in \{1, \dots, L\}.
    \end{equation*}
    This holds directly in the first and third cases of \eqref{eq:dfm_dstar}.
    In its second case, it reads
    \begin{equation*}
        \sum_{c \in [K]} q(v^{i \leftarrow c} \mid v) = \frac{1}{k(v)} \qquad \forall v \in V_+,\ i \in M(v).
    \end{equation*}
    We show that this holds.
    Let $v \in V_+$, $i \in M(v)$, $n \coloneqq L - k(v)$, and $U \coloneqq \{1, \dots, L\} \setminus M(v)$.
    We define the set of vertices at which $\Q$ can terminate, starting from $X_n = v$,
    \begin{equation*}
        \mathcal{X}_v \coloneqq \{x \in [K]^L : \Q(X_{T-1} = x \mid X_n = v) > 0\}.
    \end{equation*}
    Note that for all $x \in \mathcal{X}_v$, $v$ agrees with $x$ on its unmasked coordinates, that is, $v = x_U$.
    Therefore,
    \begin{equation}\label{eq:dfm_q_coordinate}
    \begin{aligned}
        \sum_{c \in [K]} q(v^{i \leftarrow c} \mid v)
        &= \sum_{c \in [K]} \Q(X_{n+1} = v^{i \leftarrow c} \mid X_n = v) \\
        &= \sum_{c \in [K]} \sum_{x \in \mathcal{X}_v} \Q(X_{n+1} = v^{i \leftarrow c},\, X_{T-1} = x \mid X_n = v) \\
        &= \sum_{c \in [K]} \sum_{x \in \mathcal{X}_v} \Q(X_{T-1} = x \mid X_n = v)\, \Q(X_{n+1} = v^{i \leftarrow c} \mid X_n = v, X_{T-1} = x) \\
        &= \sum_{c \in [K]} \sum_{x \in \mathcal{X}_v} \Q(X_{T-1} = x \mid X_n = v)\, \frac{\Q(X_{n+1} = v^{i \leftarrow c}, X_n = v \mid X_{T-1} = x)}{\Q(X_n = v \mid X_{T-1} = x)} \\
        &= \sum_{c \in [K]} \sum_{x \in \mathcal{X}_v} \Q(X_{T-1} = x \mid X_n = v)\, \frac{\Q_{o, x}(X_{n+1} = v^{i \leftarrow c}, X_n = v)}{\Q_{o, x}(X_n = v)} \\
        &= \sum_{c \in [K]} \sum_{x \in \mathcal{X}_v} \Q(X_{T-1} = x \mid X_n = v)\, \Q_{o, x}(X_{n+1} = v^{i \leftarrow c} \mid X_n = v) \\
        &= \sum_{x \in \mathcal{X}_v} \Q(X_{T-1} = x \mid X_n = v) \sum_{c \in [K]} \Q_{o, x}(X_{n+1} = v^{i \leftarrow c} \mid X_n = v) \\
        &= \sum_{x \in \mathcal{X}_v} \Q(X_{T-1} = x \mid X_n = v) \sum_{c \in [K]} \Q_{o, x}(X_{n+1} = x_U^{i \leftarrow c} \mid X_n = x_U) \\
        &= \sum_{x \in \mathcal{X}_v} \Q(X_{T-1} = x \mid X_n = v)\, \Q_{o, x}(X_{n+1} = x_{U \cup \{i\}} \mid X_n = x_U) \\
        &= \sum_{x \in \mathcal{X}_v} \Q(X_{T-1} = x \mid X_n = v)\, \frac{1}{L - n} \\
        &= \frac{1}{L - n} \sum_{x \in \mathcal{X}_v} \Q(X_{T-1} = x \mid X_n = v) \\
        &= \frac{1}{L - n} \\
        &= \frac{1}{k(v)}.
    \end{aligned}
    \end{equation}

    \emph{The kernels $p^{d^\ast}$ and $q$ agree on $V_+$.}
    For $v \in V_+$ with $k(v) \geq 1$,
    \begin{equation*}
        p^{d^\ast}(v^{i \leftarrow c} \mid v) = \frac{d^\ast(c \mid v, i)}{k(v)} = \frac{k(v)\, q(v^{i \leftarrow c} \mid v)}{k(v)} = q(v^{i \leftarrow c} \mid v) \qquad \forall i \in M(v),\ c \in [K].
    \end{equation*}
    Moreover, as $q(\cdot \mid v)$ is supported on the vertices $v^{i \leftarrow c}$ and $\partial$, by \eqref{eq:dfm_q_coordinate},
    \begin{equation*}
        q(\partial \mid v) = 1 - \sum_{i \in M(v)} \sum_{c \in [K]} q(v^{i \leftarrow c} \mid v) = 1 - k(v)\, \frac{1}{k(v)} = 0 = \mathbf{1}[k(v) = 0] = p^{d^\ast}(\partial \mid v).
    \end{equation*}
    For $v \in V_+$ with $k(v) = 0$, $p^{d^\ast}(\cdot \mid v) = q(\cdot \mid v) = \delta_{\partial}$.

    \emph{$\cL_{\mathrm{DFM}}(d)$ is minimised exactly when $p^d = q$ on $V_+$.}
    Let $d$ be a denoiser that copies the unmasked coordinates.
    Then,
    \begin{equation*}
        \cL_{\mathrm{DFM}}(d) = \cL_\lambda(p^d) - \sum_{n < L} \lambda_n \log(L - n) \geq \cL_\lambda(p^{d^\ast}) - \sum_{n < L} \lambda_n \log(L - n) = \cL_{\mathrm{DFM}}(d^\ast).
    \end{equation*}
    The inequality follows by (ii), as $p^{d^\ast} = q$ on $V_+$, and it is an equality exactly when $p^d(\cdot \mid v) = q(\cdot \mid v)$ for every $v \in V_+$.
    Therefore, $\cL_{\mathrm{DFM}}(d)$ is minimised exactly when $p^d(\cdot \mid v) = q(\cdot \mid v)$ for every $v \in V_+$.

    \emph{For such a $d$, the law of $(Y_0, \dots, Y_L, \partial)$ under $\P^d$ is $\Q$.}
    As $\Q$ is a killed Markov chain with $\E_\Q[T] = L + 1 < \infty$, \zcref{cor:markov_fixed} applies to it.
    Thus, its Markov projection is $\P^\ast = \Q$, and $p^\ast = q$ on $V_+$.
    The killed Markov chain with initial distribution $\delta_o$ and kernel $p^d$ has the initial distribution of $\Q$, and its kernel satisfies $p^d = q = p^\ast$ on $V_+$.
    Hence, by \zcref{lem:decomposition}, it gives every killed path $\omega \in \Omega_G$ the weight $\P^\ast(\omega) = \Q(\omega)$.
    Therefore, by \zcref{lem:dfm_chain}, the law of $(Y_0, \dots, Y_L, \partial)$ under $\P^d$ is $\Q$.
\end{proof}

\section{Likelihood}\label{app:likelihood}
Let $G = (V, E)$ be a construction graph, and let $\P$ be a killed Markov chain on $G$ with initial distribution $\iota$, kernel $p$ and $\E_\P[T] < \infty$.
We consider how to compute the probability that $\P$ stops at an element of a set $B \subseteq V$,
\begin{equation}\label{eq:likelihood}
    \P(X_{T-1} \in B) = \sum_{v \in B} \P(X_{T-1} = v).
\end{equation}
For acyclic $G$, \zcref{rem:class_recursion} discusses how to compute $\P(X_{T-1} \in B)$ in a single pass over the set of objects from which an element of $B$ can be reached,
\begin{equation*}
    \mathcal{R}_B \coloneqq \{u \in V : d(u, v) < \infty \text{ for some } v \in B\}.
\end{equation*}
It uses \zcref{prop:class_likelihood}, which gives a formula for \eqref{eq:likelihood} in terms of the expected numbers of visits to the objects of $\mathcal{R}_B$.
Recall that $\rho_\P$ denotes the occupation measure of $\P$ from \zcref{lem:occupation}.
\begin{proposition}\label{prop:class_likelihood}
    Let $\P$ be a killed Markov chain on $G$ with initial distribution $\iota$, kernel $p$ and $\E_\P[T] < \infty$, and let $B \subseteq V$.
    \begin{enumerate}[label=(\roman*)]
        \item For $u \in V$ and $w \in \mathcal{R}_B$, if $p(w \mid u) > 0$, then $(u, w) \in E$ and $u \in \mathcal{R}_B$.
        \item $\P(X_{T-1} \in B) = \sum_{v \in B} \rho_\P(v)\, p(\partial \mid v)$.
        \item $\rho_\P(w) = \iota(w) + \sum_{u \in \mathcal{R}_B} \rho_\P(u)\, p(w \mid u)$ for every $w \in \mathcal{R}_B$.
    \end{enumerate}
\end{proposition}
\begin{proof}
    (i) As $\P$ is a killed Markov chain on $G$, $p(w \mid u) > 0$ implies $(u, w) \in E$.
    As $w \in \mathcal{R}_B$, there is $v \in B$ with $d(w, v) < \infty$, so $d(u, v) \le 1 + d(w, v) < \infty$, and hence $u \in \mathcal{R}_B$.

    (ii) By \eqref{eq:likelihood} and \zcref{lem:occupation}(iii) and (v),
    \begin{equation*}
        \P(X_{T-1} \in B)
        = \sum_{v \in B} \P(X_{T-1} = v)
        = \sum_{v \in B} \rho_\P(v, \partial)
        = \sum_{v \in B} \rho_\P(v)\, p(\partial \mid v).
    \end{equation*}

    (iii) By \zcref{lem:occupation}(iv) and (v), for $w \in \mathcal{R}_B$,
    \begin{align*}
        \rho_\P(w)
        &= \iota(w) + \sum_{u \in V} \rho_\P(u, w) \\
        &= \iota(w) + \sum_{u \in V} \rho_\P(u)\, p(w \mid u) \\
        &= \iota(w) + \sum_{u \in \mathcal{R}_B} \rho_\P(u)\, p(w \mid u),
    \end{align*}
    where the last equality uses (i).
\end{proof}
\begin{remark}\label{rem:class_recursion}
    If $G$ is acyclic, then $\P(X_{T-1} \in B)$ can be computed with one pass over $\mathcal{R}_B$.
    This is because the restriction of $G$ to $\mathcal{R}_B$ is finite and acyclic, so it has a topological order $\prec$.
    By \zcref{prop:class_likelihood}(i), $p(w \mid u) > 0$ makes $(u, w)$ a step of this restriction, so that $u \prec w$.
    Thus, for $w \in \mathcal{R}_B$, the equation of \zcref{prop:class_likelihood}(iii) reduces to
    \begin{equation}\label{eq:forward}
        \rho_\P(w) = \iota(w) + \sum_{u \in \mathcal{R}_B : u \prec w} \rho_\P(u)\, p(w \mid u),
    \end{equation}
    which gives $\rho_\P(w)$ through its values at earlier objects alone.
    Computing \eqref{eq:forward} for the objects of $\mathcal{R}_B$ in the order $\prec$ gives $\rho_\P$ on $\mathcal{R}_B$, and \zcref{prop:class_likelihood}(ii) then gives $\P(X_{T-1} \in B)$.
    This takes one evaluation of $p$ at each object of $\mathcal{R}_B$.
\end{remark}

\section{Experimental details}\label{app:experiments}

Throughout, a call is one evaluation of the network, averaged over the generated objects; where the model chooses whether to stop, the call at which it stops is included.

\subsection{Constrained graph generation}\label{app:exp_graphs}
\paragraph{Construction graph.}
A state is a pair $(m, H)$ of an edge budget $m$ and a graph $H$ to which $m$ edges can be added to give a graph of the constraint family.
A step adds an edge to $H$ and lowers $m$ by one.
For a graph $X$ and a set $B \subseteq E(X)$ of its edges, we write $H_B$ for the graph on the nodes of $X$ with edge set $B$, so that $H_\emptyset$ is the empty graph on those nodes and $H_{E(X)} = X$.

\paragraph{Reference.}
A reference path for a training graph $X$ with $m$ edges goes from $(m, H_\emptyset)$ to $(0, X)$.
The map $(m - |B|, H_B) \mapsto B$ satisfies the assumption of \zcref{lem:any_order} with $S = E(X)$, so the three geodesic references coincide on this construction graph.

\paragraph{Network.}
The network is ConStruct's graph transformer: 10 layers with node, edge and global widths of 256, 64 and 64, 8 attention heads, and feed-forward widths of 256, 64 and 2{,}048, which is 8{,}526{,}978 parameters on every dataset, against ConStruct's 8{,}526{,}915.
We keep its extra features: per node, the numbers of 3-, 4- and 5-cycles, an indicator of the nodes outside the largest component, and the first five Laplacian eigenvectors beyond the zero ones; per pair, an indicator of a walk of each length up to 10 and an Adamic--Adar index; per graph, the numbers of 3- to 6-cycles, the degree histogram, the number of components, and the nine eigenvalues after the zero ones.
We change two things: the diffusion time is replaced by the numbers of remaining and total edges, and the output is one score per pair in place of two edge-type logits.

\paragraph{Training.}
Our optimiser is ConStruct's: AdamW with AMSGrad at a learning rate of $2 \times 10^{-4}$, weight decay $10^{-12}$, no schedule and no gradient clipping, with batches of 64 training graphs, or 32 on Lobster.
Additionally, we keep an exponential moving average of the weights with decay 0.999.
The loss uses the single-transition estimator of \zcref{app:soft_targets}, with soft targets.
The softmax is always taken over the pairs of distinct nodes not yet joined by an edge.
On Tree and Lobster it is restricted further, to the pairs the constraint allows, which we call masking: on Tree, pairs in different components; on Lobster, pairs whose union is still a lobster.
On Planar the mask is applied only when sampling.
We train for 200,000 steps, ConStruct's budget; the batch sizes agree, so this matches it in optimiser steps, network calls and states seen alike.

\paragraph{Generation.}
A generated path starts at $(m, H_\emptyset)$, where $H_\emptyset$ is the empty graph on $n$ nodes and the pair $(n, m)$ of the numbers of nodes and edges is drawn from its empirical joint distribution in the training set.
On Tree and Lobster, whose graphs are trees, $m = n - 1$.
The baselines draw $n$ only, from its empirical distribution.
On Tree and Lobster, the mask is computed for every candidate pair at every step, so the softmax is over the same set as in training and no edge is rejected.
On Planar, the softmax is renormalised over the pairs whose addition keeps the graph planar; planarity is tested only for the drawn edge, and only when that edge lies within one component, since an edge joining two components keeps a planar graph planar.
A rejected edge is redrawn from the renormalised scores without another network call and stays excluded, so the law is exactly the renormalised one.
On Planar, once the number of remaining edges equals the number of components minus one, the softmax is renormalised over the edges joining two components, which makes the final graph connected.

\paragraph{Validation and checkpoint selection.}
Checkpoints are selected by the lowest mean ratio over 10 sets of 100 graphs drawn from the model, each scored against ConStruct's validation split, which it holds out from its training set.
We select over every saved checkpoint.
ConStruct selects over six checkpoints, its five best by validation likelihood and its last, on one set of 100 graphs rather than ten.
Moreover, at test time, one of the 20 sets of graphs drawn from ConStruct's model is the set its own selection used, which that selection scored against the validation split.
For our own models, we draw the selection and test sets from disjoint seeds.

\paragraph{Evaluation.}
Every row of \zcref{tab:exp_graphs} that we computed uses 20 sets of 100 graphs drawn from the model, each scored against the test split, with the scores averaged.
The ratio of \zcref{tab:exp_graphs} is the maximum mean discrepancy to the test set of the degree, clustering, orbit-count, spectral and wavelet statistics, divided by that of the training set and averaged over the statistics.
The population ratio is the same against 2,000 fresh graphs from the data generator, divided by that of an exact sampler (Exact).
As in DeFoG's code, the ratio rounds the training set's discrepancies to four decimals and averages over the statistics whose rounded discrepancy is non-zero, which leaves out clustering and orbit counts on Tree and Lobster. The population ratio leaves out clustering on Tree and Lobster, whose graphs have no triangles, and orbit counts on Tree, whose discrepancy for the exact sampler is below $10^{-5}$.
The Gaussian total-variation kernel of the evaluation code that ConStruct and DeFoG both use is not positive definite, which lets a model's discrepancy fall below that of exact samples, as ours does on Tree.
In \zcref{tab:exp_graphs}, our rows give the mean $\pm$ standard error over 3 trained models, or 5 on Planar, and so do the rows of ConStruct (retrained).
The exact sampler and DeFoG (released checkpoint) are our evaluation of one model, $\pm$ over its 20 sets.
The published rows give $\pm$ over 5 sets of 100 graphs, as those papers report. For DeFoG and trajectory matching, $\pm$ is a standard deviation over 5 sets of 40 graphs, and their ratios, which we take as printed, use DeFoG's denominators.

\paragraph{Baselines.}
We retrained ConStruct with its published configuration and kept the six candidates its own saving rule retains.
Its paper takes the best performing of those six without saying by which measure, so we took the highest validation V.U.N.\ first and the lowest validation ratio second, interpreting constraint satisfaction as the primary focus of ConStruct.
Selecting its checkpoint by the lowest validation ratio alone, as we do for our own models, changes each entry of its rows by less than the entry's standard error in \zcref{tab:exp_graphs} (\zcref{tab:construct_selection}).
The DeFoG$^{*}$ rows use its released checkpoints, which its README describes as retrained models, sampled with its own configuration.
The published rows of \zcref{tab:exp_graphs} are from \citet[Table 1]{madeira2024construct}, \citet[Table 1]{qin2025defog}, \citet[Table 2]{zhang2026hard} and, for trajectory matching with its tree-growing actions, \citet[Table 7]{kemper2026trajectory}.
We recomputed the ratios of ConStruct and NSPSG from the printed discrepancies with our denominators, whose rounding allows $\pm 0.08$ (Planar), $\pm 0.18$ (Tree) and $\pm 0.09$ (Lobster).
NSPSG (best) in \zcref{tab:exp_graphs} is its SMT variant, the better by ratio on all three datasets; \zcref[S]{tab:exp_graphs_extra} gives its autoregressive variant.
Our calls equal the number of edges of the generated graph, given in \zcref{tab:exp_graphs} as its mean over the training graphs, from which that number is drawn.
DeFoG's calls are the 1000 sampling steps its paper gives for synthetic graphs, which its released configuration also uses.

\begin{table}[t]
    \centering
    \small
    \setlength{\tabcolsep}{4pt}
    \caption{Checkpoint selection for ConStruct$^{*}$ on constrained graph generation. Rows give the checkpoint chosen among the six candidates its saving rule retains: by the highest validation V.U.N., then the lowest validation ratio, as in \zcref{tab:exp_graphs}, or by the lowest validation ratio alone. Columns and values are as in \zcref{tab:exp_graphs}. Best values in bold. On Planar, every candidate of every seed reaches a V.U.N.\ of $100$, so the two rules select the same checkpoints.}
    \label{tab:construct_selection}
    \begin{tabular}{@{}lccc@{}}
        \toprule
        Selection rule & Ratio\,$\downarrow$ & Pop.\ ratio\,$\downarrow$ & V.U.N.\,$\uparrow$ \\
        \midrule
        \multicolumn{4}{@{}l}{\emph{Planar}} \\
        V.U.N., then ratio & $\mathbf{1.49 \pm 0.42}$ & $\mathbf{6.34 \pm 2.07}$ & \textbf{100.0} \\
        Ratio alone & $\mathbf{1.49 \pm 0.42}$ & $\mathbf{6.34 \pm 2.07}$ & \textbf{100.0} \\
        \midrule
        \multicolumn{4}{@{}l}{\emph{Tree}} \\
        V.U.N., then ratio & $\mathbf{2.05 \pm 0.37}$ & $1.47 \pm 0.18$ & $\mathbf{76.2 \pm 2.9}$ \\
        Ratio alone & $2.11 \pm 0.34$ & $\mathbf{1.39 \pm 0.22}$ & $74.1 \pm 3.8$ \\
        \midrule
        \multicolumn{4}{@{}l}{\emph{Lobster}} \\
        V.U.N., then ratio & $1.13 \pm 0.20$ & $4.23 \pm 1.11$ & $\mathbf{76.8 \pm 3.4}$ \\
        Ratio alone & $\mathbf{1.02 \pm 0.08}$ & $\mathbf{3.57 \pm 0.56}$ & $76.1 \pm 3.0$ \\
        \bottomrule
    \end{tabular}
\end{table}

\paragraph{Additional results.}
\zcref[S]{tab:exp_graphs_extra} gives \zcref{tab:exp_graphs} in full, with the percentages of valid, unique and novel graphs and one further method.
On Planar, one of the five seeds of ConStruct (retrained) raises its means, with a ratio of $3.15$ and a population ratio of $14.49$.
The median ratio over the seeds is $1.08$ for ConStruct and $1.70$ for Kill Matching.
The median population ratio is $4.37$ for ConStruct and $3.83$ for Kill Matching.
\begin{table}[t]
    \centering
    \small
    \setlength{\tabcolsep}{1.8pt}
    \caption{\zcref[S]{tab:exp_graphs} extended with NSPSG's autoregressive variant (AR), which also calls a projector network, so its calls count is a lower bound.}
    \label{tab:exp_graphs_extra}
    \begin{tabular}{@{}lccccccc@{}}
        \toprule
        Method & Ratio\,$\downarrow$ & Pop.\ ratio\,$\downarrow$ & Valid\,$\uparrow$ & Unique\,$\uparrow$ & Novel\,$\uparrow$ & V.U.N.\,$\uparrow$ & Calls\,$\downarrow$ \\
        \midrule
        \multicolumn{8}{@{}l}{\emph{Planar} (train 128, test 40, 64 nodes)} \\
        Exact & $1.05 \pm 0.06$ & 1 & 100.0 & 100.0 & 100.0 & 100.0 & --- \\
        ConStruct & 1.15$^{\dagger}$ & --- & $\mathbf{100.0} \pm 0.0$ & $\mathbf{100.0} \pm 0.0$ & $\mathbf{100.0} \pm 0.0$ & $\mathbf{100.0} \pm 0.0$ & 500 \\
        ConStruct$^{*}$ & $1.49 \pm 0.42$ & $6.34 \pm 2.07$ & \textbf{100.0} & \textbf{100.0} & \textbf{100.0} & \textbf{100.0} & 500 \\
        DeFoG & $1.6 \pm 0.4^{\S}$ & --- & --- & --- & --- & $99.5 \pm 1.0$ & 1000 \\
        DeFoG$^{*}$ & $1.91 \pm 0.14$ & 4.03 & $99.6 \pm 0.1$ & \textbf{100.0} & \textbf{100.0} & $99.6 \pm 0.1$ & 1000 \\
        NSPSG (SMT) & \textbf{1.12}$^{\dagger}$ & --- & $\mathbf{100.0} \pm 0.0$ & $\mathbf{100.0} \pm 0.0$ & $\mathbf{100.0} \pm 0.0$ & $\mathbf{100.0} \pm 0.0$ & 600 \\
        NSPSG (AR) & 1.26$^{\dagger}$ & --- & $\mathbf{100.0} \pm 0.0$ & $\mathbf{100.0} \pm 0.0$ & $\mathbf{100.0} \pm 0.0$ & $\mathbf{100.0} \pm 0.0$ & $\geq$600 \\
        Kill Matching & $1.76 \pm 0.07$ & $\mathbf{3.51} \pm 0.18$ & \textbf{100.0} & \textbf{100.0} & \textbf{100.0} & \textbf{100.0} & \textbf{178} \\
        \midrule
        \multicolumn{8}{@{}l}{\emph{Tree} (train 128, test 40, 64 nodes)} \\
        Exact & $1.51 \pm 0.11$ & 1 & 100.0 & 100.0 & 100.0 & 100.0 & --- \\
        ConStruct & 1.71$^{\dagger}$ & --- & $83.0 \pm 1.8$ & $\mathbf{100.0} \pm 0.0$ & $\mathbf{100.0} \pm 0.0$ & $83.0 \pm 1.8$ & 500 \\
        ConStruct$^{*}$ & $2.05 \pm 0.37$ & $1.47 \pm 0.18$ & $76.2 \pm 2.9$ & \textbf{100.0} & \textbf{100.0} & $76.2 \pm 2.9$ & 500 \\
        DeFoG & $1.6 \pm 0.4^{\S}$ & --- & --- & --- & --- & $96.5 \pm 2.6$ & 1000 \\
        DeFoG$^{*}$ & $\mathbf{1.34} \pm 0.12$ & 1.08 & $94.8 \pm 0.6$ & \textbf{100.0} & \textbf{100.0} & $94.8 \pm 0.6$ & 1000 \\
        NSPSG (SMT) & 1.38$^{\dagger}$ & --- & $\mathbf{100.0} \pm 0.0$ & $\mathbf{100.0} \pm 0.0$ & $\mathbf{100.0} \pm 0.0$ & $\mathbf{100.0} \pm 0.0$ & 600 \\
        NSPSG (AR) & 1.39$^{\dagger}$ & --- & $\mathbf{100.0} \pm 0.0$ & $\mathbf{100.0} \pm 0.0$ & $\mathbf{100.0} \pm 0.0$ & $\mathbf{100.0} \pm 0.0$ & $\geq$600 \\
        TM & $2.5 \pm 0.6^{\S}$ & --- & $\mathbf{100.0} \pm 0.0$ & $\mathbf{100.0} \pm 0.0$ & $\mathbf{100.0} \pm 0.0$ & $\mathbf{100.0} \pm 0.0$ & 1000 \\
        Kill Matching & $1.90 \pm 0.04$ & $\mathbf{0.85} \pm 0.03$ & \textbf{100.0} & \textbf{100.0} & \textbf{100.0} & \textbf{100.0} & \textbf{63} \\
        \midrule
        \multicolumn{8}{@{}l}{\emph{Lobster} (train 64, test 20, up to 100 nodes)} \\
        Exact & $0.81 \pm 0.03$ & 1 & 100.0 & $99.8 \pm 0.1$ & $99.9 \pm 0.1$ & 99.7 & --- \\
        ConStruct & 1.30$^{\dagger}$ & --- & $86.8 \pm 2.4$ & $98.8 \pm 0.6$ & $97.0 \pm 0.9$ & $83.2 \pm 2.3$ & 500 \\
        ConStruct$^{*}$ & $1.13 \pm 0.20$ & $4.23 \pm 1.11$ & $81.1 \pm 3.0$ & $98.3 \pm 0.3$ & $96.0 \pm 0.5$ & $76.8 \pm 3.4$ & 500 \\
        NSPSG (SMT) & 2.09$^{\dagger}$ & --- & $\mathbf{100.0} \pm 0.0$ & $99.9 \pm 0.0$ & $98.3 \pm 0.2$ & $96.9 \pm 0.0$ & 600 \\
        NSPSG (AR) & 2.15$^{\dagger}$ & --- & $\mathbf{100.0} \pm 0.0$ & $\mathbf{100.0} \pm 0.0$ & $\mathbf{100.0} \pm 0.0$ & $\mathbf{100.0} \pm 0.0$ & $\geq$600 \\
        Kill Matching & $\mathbf{0.94} \pm 0.01$ & $\mathbf{1.86} \pm 0.09$ & \textbf{100.0} & $98.83 \pm 0.04$ & $97.72 \pm 0.10$ & $97.40 \pm 0.09$ & \textbf{48} \\
        \bottomrule
    \end{tabular}
\end{table}

\subsection{Molecule generation}\label{app:exp_molecules}
\paragraph{Construction graphs.}
A state is a connected molecule within the valences seen in the training data, the valence cap of each atom type being the largest valence it has in the training molecules.
We bound the number of atoms by a constant that no molecule we train on or generate reaches, so that each construction graph is finite.
An atom step places a first atom, attaches a new atom by a single bond, or raises the order of a bond between two present atoms by one.
A motif step instead inserts a whole motif from a fixed vocabulary, attached by one bond to an atom of the molecule.
The two sets of steps give two construction graphs: one with the atom steps alone, and one with both.
Each dataset has its own motif vocabulary, extracted from its training set as in MoLeR \citep{maziarz2022learning}: breaking every acyclic bond with an endpoint on a ring leaves ring systems and acyclic pieces, and of those that do not duplicate an atom step, we keep the 128 most common.

\paragraph{References.}
The atom model is trained on the forward local reference on the atom steps.
The fixed-motif model fixes MoLeR's decomposition of each molecule and is trained on the forward local reference on the states reachable by adding the pieces of that decomposition in any order, a subgraph that depends on the molecule.
The motif model is trained on the forward local reference on the full graph of motif steps.
The last of these needs the geodesics of each molecule, which we sample exactly from a cache built for each training molecule.
Building it takes 0.53 CPU-hours for the QM9 training set, and 17 milliseconds per molecule on average.
On GuacaMol the same construction does not finish within 10 seconds for 75\% of a sample of 5{,}000 training molecules, so we train no motif model there.
On MOSES, the cache of the motif model holds ten independently drawn paths for each molecule, and training uses one of them in each epoch.

\paragraph{Data.}
We take the splits of DiGress and DeFoG.
On QM9 we train on 97,253 of the 97,734 molecules they train on: we leave out the 479 whose stored structure gives a carbon atom five bonds, which RDKit rejects, and the two with no bond between heavy atoms, methane and ammonia.
Our validation uses 19,951 of the 20,042 validation molecules, and our test reference and exact likelihoods 12,987 of the 13,055 test molecules, without the same rejects, 91 and 67, and without water.
On MOSES we train on 1,564,663 of the 1,584,663 training molecules, holding out 20,000 for validation, and filter nothing.
On GuacaMol we train on 1,118,368 of the 1,118,633 molecules the benchmark's filter keeps, leaving out 249 radicals, 14 with a hydrogenated iodine and 2 with an aromatic triple bond.
Our training graphs are the molecules as stored, where DiGress's decoder alters $5.13\%$ of the graphs it trains on.

\paragraph{Network.}
The network is the graph transformer of DiGress and DeFoG, at the size they use on each dataset: 9 layers and 8.19M parameters on QM9, and 12 layers and about 16.3M parameters on MOSES and GuacaMol.

\paragraph{Training.}
Our optimiser is that of DiGress and DeFoG, which use the same one: AdamW with AMSGrad at a learning rate of $2 \times 10^{-4}$, weight decay $10^{-12}$, no schedule and no gradient clipping.
We use batches of 64 molecules, where they use 1{,}024 on QM9 and 256 on MOSES, and, on GuacaMol, 32 for DiGress and 64 for DeFoG.
Additionally, we keep an exponential moving average of the weights with decay 0.999.
The loss uses the whole-path estimator of \zcref{app:soft_targets}, with soft targets.\footnote{We fixed this choice before finding that soft targets need not lower the variance of the whole-path estimator (\zcref{rem:whole_path}) and before comparing it with the single-transition estimator (\zcref{tab:qm9_estimators}). However, as the single-transition estimator does not yield a better likelihood on QM9, we did not retrain the MOSES and GuacaMol models with it, avoiding the higher computation costs of these datasets.}
On QM9 we train 3 seeds on the forward local reference, to a cap of 200,000 steps, and 3 seeds on each of the other two references of the comparison over geodesics.
DiGress and DeFoG each train for 1,000 epochs on the 97,734 QM9 molecules, which is 128,026 of our steps in network calls.
We select the checkpoints at 97,280, 103,360 and 97,280 steps by the lowest validation path cross-entropy over every saved checkpoint, so restricting the choice to the matched budget would select the same three.
The models we report therefore train within the budget of DiGress and DeFoG, to at most $0.81$ of it.
On MOSES, the budget of DiGress and DeFoG, 300 epochs, is 241,653 of our steps.
We select among the checkpoints up to 100,000 steps, 0.41 of that budget in network calls, and up to 241,653 steps.
On GuacaMol, we match in network calls the released checkpoints of DeFoG and DiGress, at 26,516 and 64,866 steps, and also train to our cap of 100,000 steps.

\paragraph{Validation and checkpoint selection.}
We save a checkpoint every 5,000 steps on MOSES and GuacaMol.
On QM9, we validate every 1,520 steps at full size, which is one epoch of the training set, and every 304 and 16 steps for the training sets of 10,000 and 1,000 molecules, which are about two epochs and one epoch.
Validation estimates the path cross-entropy on 19{,}951 molecules of the QM9 validation split, and on 20,000 of the MOSES and GuacaMol validation splits, with one path per molecule drawn from the model's own training reference.
The paths are drawn once and are the same at every checkpoint, and we score them with the moving average of the weights.
We select the checkpoint with the lowest path cross-entropy.
On QM9, the runs on the training sets of 10,000 and of 1,000 molecules have caps of 40,000 and 6,208 steps and stop early, at the first validation at which the quantity we select by has failed to improve on its minimum for 20 consecutive validations, lies at least a tenth of that minimum above it, and has had at least as many steps since the minimum as it took to reach it.
All 24 stopped before their cap.

\paragraph{Evaluation.}
Our QM9 data keep ConStruct's representation.
For the comparison with DeFoG, we map our samples to its element-only representation before computing the FCD, against its reference.
Samples that fail after the mapping are dropped before the FCD, as DeFoG's own code does, and are counted in no other column.
For every model, at least $99.97\%$ of our mapped samples survive in the mean over its sampling runs, and at least $99.96\%$ in every run.
The FCD of held-out molecules at 10,000 samples is $0.0654$ in DeFoG's representation; in our own representation, with formal charges, our FCD is $0.0687$ against $0.0627$ for held-out molecules.
MOSES provides a standard test set, drawn like the training set, and a scaffold test set, whose molecules have Bemis--Murcko scaffolds absent from the training set.
The Scaf column of \zcref{tab:exp_molecules_full,tab:moses_both} is the overlap of Bemis--Murcko scaffolds between the samples and the test set, one of the standard MOSES metrics, which the baselines report.
On MOSES, Unique is the fraction of the first 10,000 valid molecules of a set that are distinct, and Novel is the fraction of the distinct valid molecules among all 30,000 that are not in MOSES's training set of 1,584,663 molecules.
The baselines draw 25,000 MOSES samples, against our 3 sets of 30,000, and real molecules, 5 disjoint sets of 30,000 from our training split, have an FCD of $0.518$ against the scaffold test set (\zcref{tab:moses_both}).

\paragraph{Likelihood.}
The atoms of an object of our construction graphs are labelled $1, 2, \dots$ in the order a walk adds them, so a molecule is represented by a set $B$ of objects, which differ from one another only in these labels.
Our construction graphs are acyclic, since every step increases the number of atoms plus the sum of the bond orders.
Thus \zcref{prop:class_likelihood,rem:class_recursion} give the exact likelihood of a molecule by one pass over the labelled partial molecules from which it can be reached.

On QM9 we compute exact negative log-likelihoods this way, on a fixed set of 100 test molecules shared by all models.
Our construction graph gives every bond an explicit order, so an aromatic ring is represented by one assignment of alternating single and double bonds, a Kekul\'e structure, and a molecule with such a ring has more than one representation.
Each negative log-likelihood we report is that of the Kekul\'e structure of the molecule as stored.
The probability of the molecule itself is the sum over its Kekul\'e structures up to isomorphism.
Only one of the 100 molecules has a second structure that is not isomorphic to the first.
Summing over the two lowers the mean negative log-likelihood of the atom model of the path-design study over the 100 molecules by about $0.006$ nats.
For the atom model, the computation for a molecule with 9 heavy atoms takes up to 5.5 million network evaluations, and the computation on the 100 molecules takes about 3 GPU-hours per checkpoint.
On MOSES and GuacaMol the recursion does not close for the larger molecules, so we report no likelihood for them.

\paragraph{Baselines.}
The published rows of \zcref{tab:exp_molecules,tab:exp_molecules_full} are from \citet[Tables 2--4]{vignac2023digress} and \citet[Tables 2, 8]{qin2025defog}.
DiGress's QM9 novelty is taken from Appendix F of \citet{vignac2023digress}.
The trajectory matching rows are from \citet[Tables 2, 8]{kemper2026trajectory}, in all four of its action spaces, with 500 integration steps.
TM (best) in \zcref{tab:exp_molecules} is the action space with the lowest FCD: bond edits on QM9 and atom growth on MOSES.
Cometh takes 500 sampling steps plus corrector steps, each of which also evaluates the network.
DisCo chooses among 50, 100 and 500 steps and does not say which it uses on these datasets.
DeFoG's README states that its released checkpoints are retrained models, not the ones behind its published numbers.

\paragraph{Additional results.}
\zcref[S]{tab:exp_molecules_full} gives the full results, with each action space of TM, DeFoG with 50 steps, our MOSES model at 0.41 of the budget and our GuacaMol model at the budgets of DeFoG's and DiGress's released checkpoints.
Our two MOSES budget rows are one trained model after 100,000 training steps, which is 0.41 of DiGress's and DeFoG's budget in network calls, and after the full budget, as are the motif rows.
The raw-weights row is that 100,000-step model evaluated without the exponential moving average, as DiGress and DeFoG evaluate theirs.
The published GuacaMol percentages of valid, unique and novel molecules are cumulative, as in \zcref{tab:exp_molecules}, so we give instead the percentage of valid molecules that are unique and the percentage of valid unique molecules that are novel.

\zcref[S]{tab:moses_both} reports our MOSES metrics against both of its test sets.

\zcref[S]{tab:qm9_estimators} compares the whole-path, the single-transition and the length-weighted estimator of \zcref{app:soft_targets} with the forward local reference, trained on all 97,253 training molecules.
At each optimiser step, the single-transition estimator draws 827 transitions independently and with replacement, the number of network calls that the whole-path estimator makes on average on a batch of 64 molecules.
The length-weighted estimator also draws 827 transitions, but draws the molecule of each uniformly, whereas the single-transition estimator draws it with probability proportional to the length of its path.
It multiplies the loss of each transition by $T / \E_\Q[T]$, where $T$ is the length of the path.
Models of the same seed share the seed of the initialisation, the training molecules and their order, except that the single-transition and length-weighted estimators draw their own transitions.
Calls are over five sets of 10,000 samples per model.

\zcref[S]{tab:qm9_laws} compares models trained with our three geodesic references on all 97,253 training molecules of QM9.
The models agree in likelihood to within their standard errors.
Counting the step that stops, the mean length of the geodesics from the empty molecule to the training molecules is $\E_\Q[T] = 12.928$.

We also compare against references whose conditional laws are point masses on a single geodesic.
For the fixed-random-geodesic reference, this geodesic is chosen uniformly at random at the beginning of training, for each molecule and anew for each seed.
For the RDKit-SMILES-geodesic reference, this geodesic adds the atoms in the order in which RDKit \citep{schneider2015atoms} outputs them when it writes the SMILES string \citep{weininger1988smiles} of the stored Kekul\'e structure.
An atom enters by a single bond to its earliest neighbour already present, then raises its bonds to its other neighbours already present, one after another, each to its final order, and last raises the bond to its earliest neighbour.
Each of these two references has one path per molecule, so its hard and soft targets coincide.
\zcref[S]{tab:qm9_size} compares these two references and the backward local and uniform-geodesic references with the forward local reference, trained on all 97,253 training molecules and on fewer.
The training sets of 10,000 and 1,000 molecules are drawn once from the full set, the smaller from the larger, and the validation and test molecules are those of the full set.
The backward local reference has a lower NLL than the forward local reference at 1,000 molecules, by $0.12 \pm 0.01$ nats, and is not separated from it at 10,000 molecules and on the full set.
The uniform-geodesic reference is not separated from the forward local reference at any size.
Against the forward local reference, paired by seed, the RDKit-SMILES-geodesic reference is significantly worse on the full set, and the fixed-random-geodesic reference is worse by 2.5 standard errors.
Both fall further behind as the training set shrinks.
The fixed-random-geodesic reference is better than the RDKit-SMILES-geodesic reference at 10,000 molecules and on the full set, but the two are not separated at 1,000.

We also examined whether one network call can carry the walk forward by several steps.
At each call we first draw whether to kill the walk.
If we do not, we draw $k$ distinct steps without replacement from $p_\theta$ at the current state and apply them in the drawn order, skipping any that an earlier one has made illegal, so that $k = 1$ is the exact sampler.
On QM9 each row is one trained model over 5 sets of 10,000 molecules, and on MOSES one trained model over 3 sets of 30,000 molecules, with uniqueness among 10,000.
On MOSES, the $k = 1$ row is a new sampling of the 0.41-budget model of \zcref{tab:exp_molecules_full}, so it agrees with that row within sampling noise.
The FCD of held-out molecules is $0.0627$ on QM9, and on MOSES it is as in \zcref{tab:moses_both}.
Thus every sample and every intermediate state is valid, but at $k > 1$ the distribution of molecules is harmed (\zcref{tab:parallel_moves}).
One likely reason is that killing is decided once per call, so molecules grow past their size; from $k = 4$ on, every QM9 sample reaches the 9-atom cap.
\begin{table}[t]
    \centering
    \small
    \caption{Kill Matching on QM9 with the forward local reference and three estimators of the training objective, trained on the full training set. NLL is the exact negative log-likelihood in nats per molecule, over 100 test molecules, and Calls are network evaluations per molecule. Values are means over three trained models, with their standard errors.}
    \label{tab:qm9_estimators}
    \begin{tabular}{@{}lcc@{}}
        \toprule
        Estimator & NLL\,$\downarrow$ & Calls\,$\downarrow$ \\
        \midrule
        Whole-path & $12.09 \pm 0.03$ & $12.958 \pm 0.002$ \\
        Single-transition & $12.17 \pm 0.00$ & $12.965 \pm 0.002$ \\
        Length-weighted & $12.19 \pm 0.01$ & $12.963 \pm 0.005$ \\
        \bottomrule
    \end{tabular}
\end{table}
\begin{table}[t]
    \centering
    \small
    \caption{Kill Matching on QM9 with the three geodesic references, trained on the full training set. NLL is the exact negative log-likelihood in nats per molecule, over 100 test molecules, and Calls are network evaluations per molecule. Values are means over three trained models, with their standard errors.}
    \label{tab:qm9_laws}
    \begin{tabular}{@{}lcc@{}}
        \toprule
        Reference & NLL\,$\downarrow$ & Calls\,$\downarrow$ \\
        \midrule
        Forward local $\Qfwd$ & $12.09 \pm 0.03$ & $12.958 \pm 0.002$ \\
        Backward local $\Qbwd$ & $12.12 \pm 0.02$ & $12.968 \pm 0.003$ \\
        Uniform-geodesic $\Qgeo$ & $12.13 \pm 0.03$ & $12.959 \pm 0.011$ \\
        \bottomrule
    \end{tabular}
\end{table}
\begin{table}[t]
    \centering
    \small
    \setlength{\tabcolsep}{4pt}
    \caption{Likelihood on QM9 against the number of training molecules. NLL is the exact negative log-likelihood in nats per molecule, over 100 test molecules. Values are means over three trained models, with their standard errors, and differences are taken between models of the same seed. The forward local, backward local and uniform-geodesic rows of the largest training set are those of \zcref{tab:qm9_laws}.}
    \label{tab:qm9_size}
    \begin{tabular}{@{}lccc@{}}
        \toprule
        & \multicolumn{3}{c}{Training molecules} \\
        \cmidrule(lr){2-4}
        & 1,000 & 10,000 & 97,253 \\
        \midrule
        \multicolumn{4}{@{}l}{NLL\,$\downarrow$} \\
        Forward local $\Qfwd$ & $13.50 \pm 0.02$ & $12.37 \pm 0.01$ & $12.09 \pm 0.03$ \\
        Backward local $\Qbwd$ & $13.37 \pm 0.01$ & $12.37 \pm 0.01$ & $12.12 \pm 0.02$ \\
        Uniform-geodesic $\Qgeo$ & $13.46 \pm 0.01$ & $12.38 \pm 0.02$ & $12.13 \pm 0.03$ \\
        Fixed-random-geodesic & $15.67 \pm 0.10$ & $12.80 \pm 0.02$ & $12.22 \pm 0.02$ \\
        RDKit-SMILES-geodesic & $15.83 \pm 0.17$ & $13.38 \pm 0.04$ & $12.67 \pm 0.02$ \\
        \midrule
        \multicolumn{4}{@{}l}{Difference in NLL from forward local $\Qfwd$} \\
        Backward local $\Qbwd$ & $-0.12 \pm 0.01$ & $0.01 \pm 0.01$ & $0.03 \pm 0.02$ \\
        Uniform-geodesic $\Qgeo$ & $-0.04 \pm 0.02$ & $0.01 \pm 0.01$ & $0.03 \pm 0.06$ \\
        Fixed-random-geodesic & $2.18 \pm 0.12$ & $0.43 \pm 0.02$ & $0.13 \pm 0.05$ \\
        RDKit-SMILES-geodesic & $2.34 \pm 0.16$ & $1.01 \pm 0.03$ & $0.58 \pm 0.02$ \\
        \midrule
        \multicolumn{4}{@{}l}{Difference in NLL between the fixed-geodesic references} \\
        Fixed-random-geodesic $-$ RDKit-SMILES-geodesic & $-0.16 \pm 0.27$ & $-0.58 \pm 0.02$ & $-0.45 \pm 0.04$ \\
        \bottomrule
    \end{tabular}
\end{table}
\begin{table*}[tp]
    \centering
    \small
    \setlength{\tabcolsep}{4pt}
    \caption{Full molecule results, extending \zcref{tab:exp_molecules}. Valid, Unique and Novel are percentages, Calls are network evaluations per molecule, and NLL is the exact negative log-likelihood in nats per molecule, over 100 test molecules. TM is trajectory matching. On QM9, the FCD is in DeFoG's representation. On MOSES, the FCD, SNN and Scaf are against the scaffold test set, and the baselines marked $^{\ddagger}$ do not state their test set. On GuacaMol, FCD and KL are the benchmark's scores, in percent and higher is better, Unique is the percentage of valid molecules that are unique, and Novel the percentage of valid unique molecules that are novel. Best values are in bold. Values are mean $\pm$ error. For TM, it is a standard deviation over 5 sampling runs of 10,000 molecules on QM9. For our QM9 atom row, it is a standard error over 3 trained models. Our other rows are one trained model each, with the standard error over its sampling runs, 5 sets of 10,000 molecules on QM9 and GuacaMol and 3 sets of 30,000 on MOSES, except that the NLL of our QM9 motif rows has its standard error over the 100 test molecules. Other errors are as published. Real molecules are scored like samples: they are held-out molecules on QM9 and GuacaMol, and on MOSES 5 disjoint sets of 30,000 molecules from our training split, with the standard error over the sets.}
    \label{tab:exp_molecules_full}
    \emph{QM9}\par\smallskip
    \begin{tabular}{@{}lcccccc@{}}
        \toprule
        Method & Valid\,$\uparrow$ & Unique\,$\uparrow$ & Novel\,$\uparrow$ & FCD\,$\downarrow$ & NLL\,$\downarrow$ & Calls\,$\downarrow$ \\
        \midrule
        Real molecules & --- & --- & --- & $0.0654$ & --- & --- \\
        \midrule
        DiGress & $99.0 \pm 0.1$ & $96.2 \pm 0.1$ & \textbf{33.4} & --- & --- & 500 \\
        DeFoG & $99.3 \pm 0.0$ & $96.3 \pm 0.3$ & --- & $0.12 \pm 0.00$ & --- & 500 \\
        TM, bond edits & $99.0 \pm 0.0$ & $96.6 \pm 0.0$ & --- & $0.085 \pm 0.00$ & --- & 500 \\
        TM, molecule edits & $98.8 \pm 0.1$ & $96.0 \pm 0.1$ & --- & $0.17 \pm 0.01$ & --- & 500 \\
        TM, atom growth & $98.8 \pm 0.0$ & $\mathbf{97.0} \pm 0.0$ & --- & $0.096 \pm 0.00$ & --- & 500 \\
        TM, fragment growth & $99.3 \pm 0.0$ & $96.3 \pm 0.0$ & --- & $0.14 \pm 0.01$ & --- & 500 \\
        Kill Matching, atoms & \textbf{100.0} & $96.53 \pm 0.05$ & $29.91 \pm 0.12$ & $0.0695 \pm 0.0004$ & $\mathbf{12.09} \pm 0.03$ & 12.96 \\
        Kill Matching, fixed motifs & \textbf{100.0} & $96.43 \pm 0.03$ & $27.95 \pm 0.17$ & $0.0701 \pm 0.0014$ & $12.19 \pm 0.14$ & 8.45 \\
        Kill Matching, motifs & \textbf{100.0} & $96.36 \pm 0.08$ & $29.85 \pm 0.08$ & $\mathbf{0.0685} \pm 0.0012$ & $12.16 \pm 0.08$ & \textbf{4.64} \\
        \bottomrule
    \end{tabular}

    \medskip
    \emph{MOSES}\par\smallskip
    \begin{tabular}{@{}lcccccccc@{}}
        \toprule
        Method & Valid\,$\uparrow$ & Unique\,$\uparrow$ & Novel\,$\uparrow$ & Filters\,$\uparrow$ & FCD\,$\downarrow$ & SNN\,$\uparrow$ & Scaf\,$\uparrow$ & Calls\,$\downarrow$ \\
        \midrule
        Real molecules & --- & --- & --- & --- & $0.518 \pm 0.004$ & 0.59 & 0.0 & --- \\
        \midrule
        DiGress & 85.7 & \textbf{100.0} & 95.0 & 97.1 & 1.19 & 0.52 & 14.8 & 500 \\
        DisCo & 88.3 & \textbf{100.0} & 97.7 & 95.6 & 1.44$^{\ddagger}$ & 0.50$^{\ddagger}$ & 15.1$^{\ddagger}$ & $\geq$50 \\
        Cometh & 90.5 & 99.9 & 92.6 & 99.1 & 1.27$^{\ddagger}$ & 0.54$^{\ddagger}$ & 16.0$^{\ddagger}$ & $\geq$500 \\
        DeFoG & 92.8 & 99.9 & 92.1 & 98.9 & 1.95$^{\ddagger}$ & 0.55$^{\ddagger}$ & 14.4$^{\ddagger}$ & 500 \\
        DeFoG, 50 steps & 83.9 & 99.9 & 96.9 & 96.5 & 1.87$^{\ddagger}$ & 0.50$^{\ddagger}$ & \textbf{23.5}$^{\ddagger}$ & 50 \\
        TM, bond edits & 84.9 & \textbf{100.0} & 97.0 & 96.6 & 1.38$^{\ddagger}$ & 0.50$^{\ddagger}$ & 14.8$^{\ddagger}$ & 500 \\
        TM, molecule edits & 76.7 & \textbf{100.0} & \textbf{99.3} & 93.1 & 2.09$^{\ddagger}$ & 0.48$^{\ddagger}$ & 7.7$^{\ddagger}$ & 500 \\
        TM, atom growth & 82.0 & \textbf{100.0} & 94.6 & 98.1 & 0.94$^{\ddagger}$ & 0.53$^{\ddagger}$ & 13.0$^{\ddagger}$ & 500 \\
        TM, fragment growth & 99.2 & 99.9 & 90.7 & 99.3 & 1.21$^{\ddagger}$ & 0.55$^{\ddagger}$ & 13.7$^{\ddagger}$ & 500 \\
        Kill Matching, 0.41 budget & \textbf{100.0} & 99.95 & 89.9 & 98.9 & $0.570 \pm 0.011$ & 0.54 & 12.7 & 32.15 \\
        Kill Matching, full budget & \textbf{100.0} & 99.97 & 87.3 & 99.2 & $0.547 \pm 0.003$ & 0.55 & 11.8 & 32.11 \\
        Kill Matching, raw weights & \textbf{100.0} & 99.98 & 91.5 & 98.67 & $0.703 \pm 0.006$ & 0.53 & 13.7 & 32.31 \\
        Kill Matching, fixed motifs & \textbf{100.0} & 99.97 & 82.7 & 99.3 & $0.556 \pm 0.004$ & 0.56 & 8.2 & 12.66 \\
        Kill Matching, motifs & \textbf{100.0} & 99.95 & 81.7 & \textbf{99.4} & $\mathbf{0.530} \pm 0.012$ & \textbf{0.57} & 9.2 & \textbf{7.13} \\
        \bottomrule
    \end{tabular}

    \medskip
    \emph{GuacaMol}\par\smallskip
    \begin{tabular}{@{}lcccccc@{}}
        \toprule
        Method & Valid\,$\uparrow$ & Unique\,$\uparrow$ & Novel\,$\uparrow$ & FCD\,$\uparrow$ & KL\,$\uparrow$ & Calls\,$\downarrow$ \\
        \midrule
        Real molecules & --- & --- & --- & 88.2 & 99.8 & --- \\
        \midrule
        DiGress & 85.2 & \textbf{100.0} & \textbf{99.9} & 68.0 & 92.9 & 500 \\
        DisCo & 86.6 & \textbf{100.0} & \textbf{99.9} & 59.7 & 92.6 & $\geq$50 \\
        Cometh & 98.9 & \textbf{100.0} & 98.7 & 72.7 & 96.7 & $\geq$500 \\
        DeFoG & 99.0 & \textbf{100.0} & 98.9 & 73.8 & \textbf{97.7} & 500 \\
        DeFoG, 50 steps & 91.7 & \textbf{100.0} & 99.5 & 57.9 & 92.3 & 50 \\
        Kill Matching, atoms, DeFoG's budget & \textbf{100.0} & \textbf{100.0} & 99.3 & $79.7 \pm 0.1$ & $95.1 \pm 0.5$ & 42.7 \\
        Kill Matching, atoms, DiGress's budget & \textbf{100.0} & \textbf{100.0} & 98.9 & $82.68 \pm 0.08$ & $96.45 \pm 0.07$ & 42.4 \\
        Kill Matching, fixed motifs, DeFoG's budget & \textbf{100.0} & \textbf{100.0} & 99.0 & $80.90 \pm 0.05$ & $96.0 \pm 0.1$ & \textbf{20.1} \\
        Kill Matching, fixed motifs, DiGress's budget & \textbf{100.0} & \textbf{100.0} & 98.6 & $\mathbf{83.77} \pm 0.09$ & $96.8 \pm 0.2$ & \textbf{20.1} \\
        \bottomrule
    \end{tabular}
\end{table*}
\begin{table}[t]
    \centering
    \small
    \setlength{\tabcolsep}{3.5pt}
    \caption{Kill Matching with different move sets on MOSES scored against the standard and the scaffold test set. FCD, SNN and Scaf are as in \zcref{tab:exp_molecules_full}. Real molecules are 5 disjoint sets of 30,000 molecules from our training split. Values are means, and $\pm$ is the standard error over 3 sampling runs, or over the 5 sets for real molecules. Best values among the models are in bold.}
    \label{tab:moses_both}
    \begin{tabular}{@{}lcccccc@{}}
        \toprule
        & \multicolumn{2}{c}{FCD\,$\downarrow$} & \multicolumn{2}{c}{SNN\,$\uparrow$} & \multicolumn{2}{c}{Scaf\,$\uparrow$} \\
        Model & Standard & Scaffold & Standard & Scaffold & Standard & Scaffold \\
        \midrule
        Kill Matching, 0.41 budget & $0.117 \pm 0.003$ & $0.570 \pm 0.011$ & 0.57 & 0.54 & 91.9 & \textbf{12.7} \\
        Kill Matching, full budget & $0.096 \pm 0.002$ & $0.547 \pm 0.003$ & 0.59 & 0.55 & 92.5 & 11.8 \\
        Kill Matching, fixed motifs & $0.079 \pm 0.001$ & $0.556 \pm 0.004$ & 0.60 & 0.56 & \textbf{93.6} & 8.2 \\
        Kill Matching, motifs & $\mathbf{0.068} \pm 0.002$ & $\mathbf{0.530} \pm 0.012$ & \textbf{0.61} & \textbf{0.57} & 93.5 & 9.2 \\
        Real molecules & $0.0489 \pm 0.0008$ & $0.5179 \pm 0.0043$ & 0.6420 & 0.5858 & 94.72 & 0.00 \\
        \bottomrule
    \end{tabular}
\end{table}

\begin{table}[t]
    \centering
    \small
    \caption{Kill Matching on QM9 and MOSES with parallel steps. Each network call draws $k$ steps instead of one, so $k = 1$ is the exact sampler. Calls are network evaluations per molecule, and Unique and Novel are fractions. Values are means over the sampling runs, and $\pm$ is their standard error.}
    \label{tab:parallel_moves}
    \emph{QM9}\par\smallskip
    \begin{tabular}{@{}lcccc@{}}
        \toprule
        $k$ & Calls\,$\downarrow$ & Unique\,$\uparrow$ & Novel & FCD\,$\downarrow$ \\
        \midrule
        1 & 12.96 & 0.966 & 0.301 & $0.0694 \pm 0.0022$ \\
        2 & 8.23 & 0.966 & 0.666 & $2.189 \pm 0.005$ \\
        3 & 6.61 & 0.881 & 0.869 & $6.333 \pm 0.026$ \\
        4 & 5.53 & 0.465 & 1.000 & $11.412 \pm 0.023$ \\
        6 & 5.19 & 0.303 & 1.000 & $13.472 \pm 0.018$ \\
        8 & 5.13 & 0.248 & 1.000 & $14.280 \pm 0.018$ \\
        \bottomrule
    \end{tabular}

    \medskip
    \emph{MOSES}\par\smallskip
    \begin{tabular}{@{}lccccc@{}}
        \toprule
        $k$ & Calls\,$\downarrow$ & Unique\,$\uparrow$ & Novel & FCD, test\,$\downarrow$ & FCD, scaffold test\,$\downarrow$ \\
        \midrule
        1 & 32.14 & 0.9997 & 0.9009 & $0.1176 \pm 0.0012$ & $0.5625 \pm 0.0053$ \\
        2 & 18.86 & 0.9997 & 0.9818 & $5.050 \pm 0.036$ & $5.463 \pm 0.044$ \\
        3 & 14.14 & 0.9999 & 0.9953 & $11.032 \pm 0.004$ & $11.395 \pm 0.009$ \\
        4 & 11.63 & 1.0000 & 0.9998 & $25.004 \pm 0.013$ & $25.479 \pm 0.012$ \\
        6 & 9.13 & 1.0000 & 1.0000 & $33.258 \pm 0.019$ & $33.727 \pm 0.018$ \\
        8 & 8.05 & 0.9999 & 1.0000 & $38.971 \pm 0.026$ & $39.477 \pm 0.026$ \\
        \bottomrule
    \end{tabular}
\end{table}

\subsection{Maximum independent set search}\label{app:exp_mis}
\paragraph{Construction graph.}
A state is an independent set of the input graph.
We call a node chosen if it is in the set, blocked if it is adjacent to a chosen node, and free otherwise.
A step adds a free node.
The walk is killed when no node is free, so every output is maximal.

\paragraph{Reference.}
A reference path goes from the empty set to the labelled set $x$ of the input graph, and the identity map satisfies the assumption of \zcref{lem:any_order} with $S = x$, so the three geodesic references coincide on this construction graph.

\paragraph{Data.}
On ER we take DIFUSCO's distribution, Erd\H{o}s--R\'enyi graphs on 700 to 800 nodes with edge probability $0.15$, and its test set, the 128 graphs of DIMES \citep{qiu2022dimes}.
Its generator is unseeded and its graphs are not released, so we draw our own 163,840 training graphs and 256 validation graphs, from the recorded seeds 20261025 and 20261026.
We label every training and validation graph with one maximum independent set by KaMIS \citep{lamm2017finding} with a time limit of 60 seconds, which is DIFUSCO's setting on this dataset.
On SATLIB \citep{hoos2000satlib} we take DIMES's split, as DIFUSCO does, with 39,500 training and 500 test instances, and hold out 500 of the training instances for validation.
DIFUSCO labels these with Gurobi, through a script of DIMES that neither repository contains, so we label them with KaMIS at the same 60 seconds.
Every SATLIB instance is satisfiable, so the largest independent set of its graph has exactly as many nodes as the instance has clauses, which lets us check each label against the optimum.
111 of the 39,000 SATLIB training labels fall one node short of it.
Raising the limit to 600 seconds leaves KaMIS at the same sets, so we drop those 111 instances from training.

\paragraph{Network.}
The network is DIFUSCO's anisotropic graph network.
It has 12 layers of width 256.
We remove its time embedding, and change its input to an embedding of the node states, free, chosen or blocked.
We make its output one logit per node, with a softmax over the free nodes, so that it is a distribution over the steps available at the current state.
We also compute its group normalisation over each graph separately.
DIFUSCO's pools over the graphs of a batch, which makes a graph's output depend on which graphs it is batched with.

\paragraph{Training.}
We match DIFUSCO's configuration, with AdamW at weight decay $10^{-4}$, a cosine learning rate from $2 \times 10^{-4}$ to zero and batches of 32 graphs.
On ER we train for 50 epochs, DIFUSCO's budget.
On SATLIB we match the budget of DIFUSCO's released checkpoint, which stopped at epoch 30 of its 50: 37,020 steps, 30 epochs of its 39,500 training instances at batch 32.
The loss uses the single-transition estimator of \zcref{app:soft_targets}, with soft targets.

\paragraph{Validation and checkpoint selection.}
Checkpoints are selected by the mean greedy independent set size on the validation graphs.
For each DIFUSCO setting, we select, among greedy decoding and the top-$k$ decodings, the one whose mean number of calls per validation graph is largest while still at most the calls per graph of that DIFUSCO setting.

\paragraph{Generation.}
Greedy decoding takes the most probable step at each call.
Top-$k$ decoding takes the $k$ most probable, applied in turn and skipped when an earlier one blocks them.
Both rules are deterministic, so each of our rows is a single run with no sampling spread.

\paragraph{Evaluation.}
DIFUSCO's rows rerun its released checkpoints unchanged, with 5 sampling seeds.
In \zcref{tab:exp_mis,tab:exp_mis_extra}, $\pm$ is the standard error of the difference over the test graphs.

\paragraph{Additional results.}
\zcref[S]{tab:exp_mis_extra} gives \zcref{tab:exp_mis} in full, with one further ER row: top-8 decoding, which our rule does not select because greedy decoding stays within DIFUSCO's calls and uses more of them.
\begin{table}[t]
    \centering
    \small
    \setlength{\tabcolsep}{4.5pt}
    \caption{\zcref[S]{tab:exp_mis} in full, with its columns and its conventions, and one further ER row.}
    \label{tab:exp_mis_extra}
    \begin{tabular}{@{}llll@{}}
        \toprule
        DIFUSCO & Kill Matching & Difference\,$\uparrow$ & W / T / L \\
        \midrule
        \multicolumn{4}{@{}l}{\emph{ER} (train 163,840, test 128, up to 800 nodes)} \\
        $20 \times 8$ (160) & greedy (43.3) & $+2.256 \pm 0.076$ & 127 / 1 / 0 \\
        $50 \times 1$ (50) & greedy (43.3) & $+4.925 \pm 0.138$ & 128 / 0 / 0 \\
        $20 \times 8$ (160) & top-8 (6.0) & $+1.225 \pm 0.104$ & 105 / 5 / 18 \\
        \midrule
        \multicolumn{4}{@{}l}{\emph{SATLIB} (train 39,500, test 500, up to 1,347 nodes)} \\
        $50 \times 4$ (200) & top-3 (142.4) & $+0.166 \pm 0.033$ & 181 / 234 / 85 \\
        $50 \times 1$ (50) & top-12 (36.2) & $+0.437 \pm 0.041$ & 287 / 139 / 74 \\
        \bottomrule
    \end{tabular}
\end{table}

\section{Samples and construction paths}\label{app:samples}
\begin{figure}[p]
    \centering
    \input{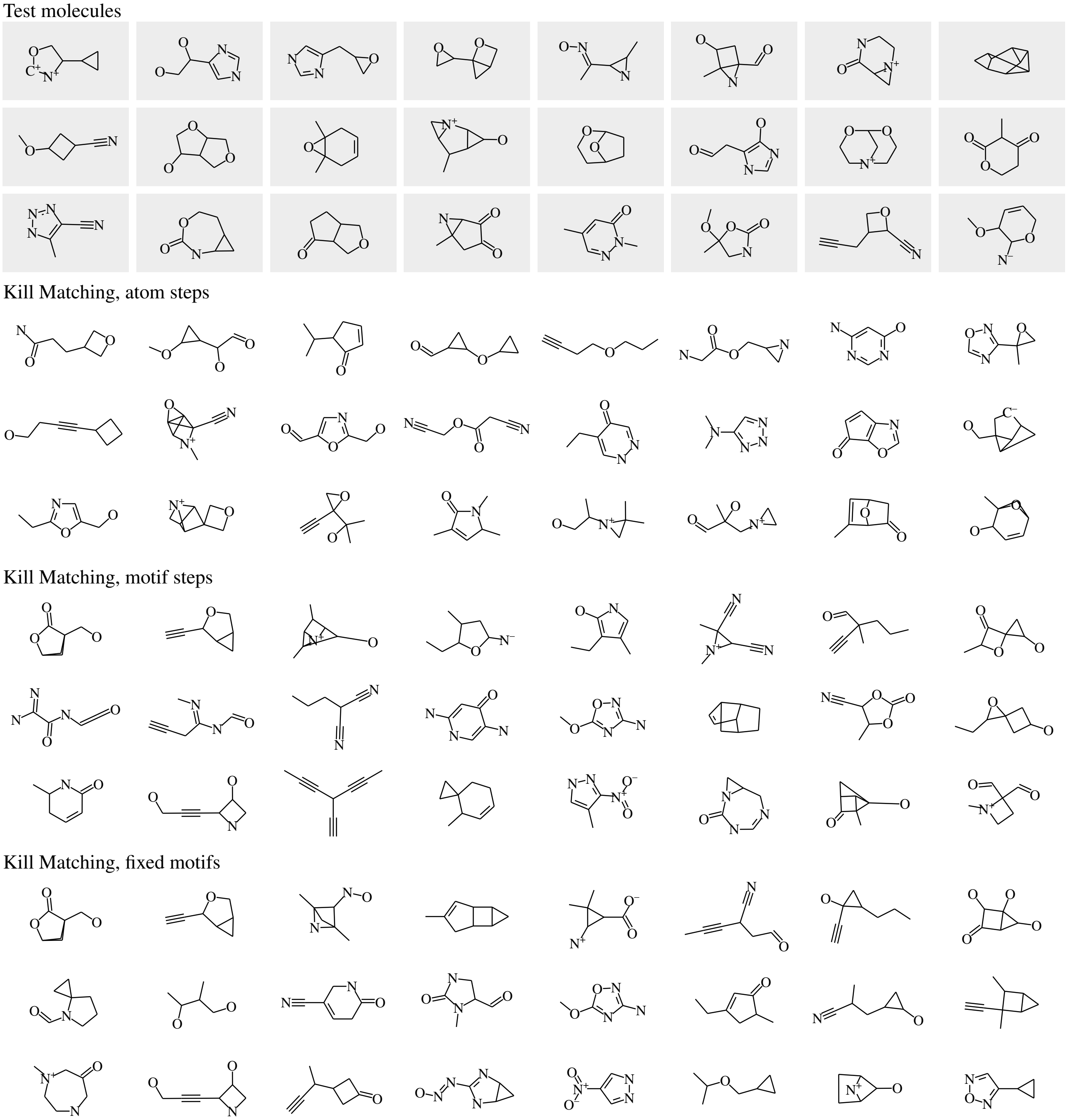}
    \caption{QM9, uncurated: 24 test molecules (shaded) and 24 molecules generated by Kill Matching with each set of steps, from the rows of \zcref{tab:exp_molecules}. Hydrogens are implicit.}
    \label{fig:appf_mols_qm9}
\end{figure}

We supply uncurated samples from our models, beside samples from the test set, and sample construction paths.
\zcref[S]{fig:appf_graphs_tree,fig:appf_graphs_planar,fig:appf_graphs_lobster,fig:appf_paths_graphs} show graphs with structural constraints, and \zcref{fig:appf_mols_qm9,fig:appf_mols_moses,fig:appf_mols_guacamol,fig:appf_paths_qm9,fig:appf_paths_moses,fig:appf_paths_guacamol} molecules.
Samples from the maximum independent set experiment are not illustrated here, as its graphs have too many nodes and edges to draw.

\begin{figure}[p]
    \centering
    \input{figures/fig_appf_graphs_tree.tex}
    \caption{Tree, uncurated: 24 test graphs (shaded), 24 graphs generated by Kill Matching and 24 graphs of the exact sampler.}
    \label{fig:appf_graphs_tree}
\end{figure}
\clearpage

\begin{figure}[p]
    \centering
    \input{figures/fig_appf_graphs_planar.tex}
    \caption{Planar, uncurated: 24 test graphs (shaded), 24 graphs generated by Kill Matching and 24 graphs of the exact sampler.}
    \label{fig:appf_graphs_planar}
\end{figure}
\clearpage

\begin{figure}[p]
    \centering
    \input{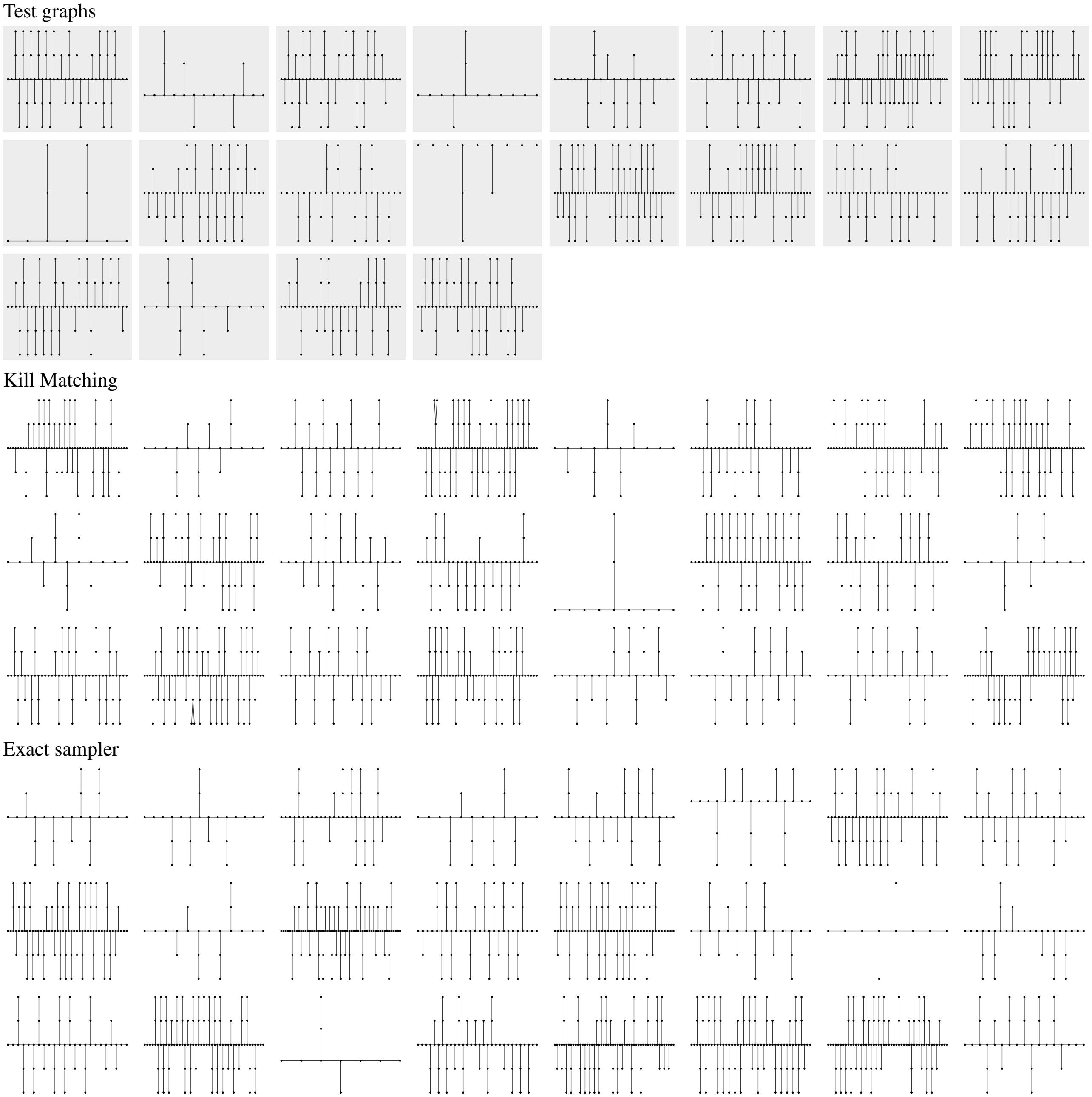}
    \caption{Lobster, uncurated: 20 test graphs (shaded), 24 graphs generated by Kill Matching and 24 graphs of the exact sampler. The test split has 20 graphs, so all of them are shown.}
    \label{fig:appf_graphs_lobster}
\end{figure}
\clearpage

\begin{figure}[p]
    \centering
    \input{figures/fig_appf_paths_graphs.tex}
    \caption{Three construction paths of Kill Matching on Tree, Planar and Lobster, each shown after a quarter, a half, three quarters and all of its steps, with the edges added since the previous panel in blue.}
    \label{fig:appf_paths_graphs}
\end{figure}
\clearpage

\clearpage

\begin{figure}[p]
    \centering
    \input{figures/fig_appf_mols_moses.tex}
    \caption{MOSES, uncurated: 24 test molecules (shaded) and 24 molecules generated by Kill Matching with each set of steps, from the rows of \zcref{tab:exp_molecules}. Hydrogens are implicit. The test molecules are from the scaffold test set, against which \zcref{tab:exp_molecules} computes the FCD.}
    \label{fig:appf_mols_moses}
\end{figure}
\clearpage

\begin{figure}[p]
    \centering
    \input{figures/fig_appf_mols_guacamol.tex}
    \caption{GuacaMol, uncurated: 24 test molecules (shaded) and 24 molecules generated by Kill Matching with each set of steps, from the rows of \zcref{tab:exp_molecules}. Hydrogens are implicit. The test molecules are from the test split after DiGress's filter.}
    \label{fig:appf_mols_guacamol}
\end{figure}
\clearpage

\clearpage

\begin{figure}[p]
    \centering
    \input{figures/fig_appf_paths_qm9.tex}
    \caption{Three uncurated construction paths of each Kill Matching model of \zcref{tab:exp_molecules} on QM9. Every intermediate state is shown, with what each step adds in blue.}
    \label{fig:appf_paths_qm9}
\end{figure}
\clearpage

\begin{figure}[p]
    \centering
    \input{figures/fig_appf_paths_moses.tex}
    \caption{Uncurated construction paths of each Kill Matching model of \zcref{tab:exp_molecules} on MOSES. Every intermediate state is shown, with what each step adds in blue. A path longer than a row continues on the next.}
    \label{fig:appf_paths_moses}
\end{figure}
\clearpage

\begin{figure}[p]
    \centering
    \input{figures/fig_appf_paths_guacamol.tex}
    \caption{An uncurated construction path of each Kill Matching model of \zcref{tab:exp_molecules} on GuacaMol. Every intermediate state is shown, with what each step adds in blue. A path longer than a row continues on the next.}
    \label{fig:appf_paths_guacamol}
\end{figure}

\end{document}